\documentclass{article}

\usepackage[numbers]{natbib}
\usepackage[final]{neurips_2024}
\usepackage{amsmath,amssymb}
\usepackage{mathpazo}
\usepackage{bm}
\usepackage[T1]{fontenc}
\usepackage{tgpagella}
\usepackage{microtype}
\usepackage{pifont}
\usepackage{xspace}
\usepackage{graphicx}
\usepackage{wrapfig}
\usepackage{needspace}
\usepackage{booktabs,array}
\usepackage{multirow}
\usepackage{xcolor}
\usepackage{enumitem}
\setlist[itemize]{leftmargin=1.5em}
\usepackage{caption}
\usepackage{hyperref}
\usepackage{tablefootnote}
\definecolor{linkblue}{HTML}{1266B5}
\definecolor{citeteal}{HTML}{007A82}
\definecolor{urlrose}{HTML}{A63A5B}
\hypersetup{colorlinks=true,linkcolor=linkblue,citecolor=citeteal,urlcolor=urlrose}
\usepackage[capitalize,noabbrev]{cleveref}
\newcommand{\eg}{\emph{e.g.}\xspace}

\usepackage{tcolorbox}
\tcbuselibrary{skins,breakable}

\definecolor{findingframe}{HTML}{1907B0}
\definecolor{findingback}{HTML}{F2F1FF}
\newtcolorbox[auto counter]{findingbox}{
  enhanced,colframe=findingframe,colback=findingback,boxrule=0.7pt,arc=5pt,
  shadow={2.5pt}{-2.5pt}{0pt}{black!13},
  boxsep=0pt,left=7pt,right=7pt,top=6pt,bottom=6pt,
  before skip=8pt,after skip=8pt,
  before upper={{\sffamily\bfseries Finding~\thetcbcounter:}\enspace\ignorespaces}
}

\newtcolorbox{questionboxframe}{
  enhanced,colframe=findingframe,colback=findingback,boxrule=0.7pt,arc=5pt,
  shadow={2.5pt}{-2.5pt}{0pt}{black!13},
  boxsep=0pt,left=7pt,right=7pt,top=5pt,bottom=5pt,
  before skip=6pt,after skip=6pt
}
\newenvironment{questionbox}{%
  \begin{questionboxframe}%
  \begin{description}[%
    font=\sffamily\bfseries,
    style=sameline,widest={Q3:},leftmargin=*,labelsep=0.5em,
    topsep=0pt,partopsep=0pt,parsep=0pt,itemsep=2pt]%
}{%
  \end{description}%
  \end{questionboxframe}%
}

\definecolor{promptaccent}{HTML}{2E6DB4}
\definecolor{promptframe}{HTML}{A9CBEB}
\definecolor{prompttitle}{HTML}{D3E6F7}
\definecolor{promptback}{HTML}{F5F9FE}
\definecolor{promptchip}{HTML}{DDEBF8}
\definecolor{promptcodecolor}{HTML}{1F4E85}
\newcommand{\promptmono}{\fontencoding{T1}\fontfamily{zi4}\selectfont}

\newcommand{\promptemph}[1]{\textbf{#1}}
\newtcbox{\promptvarbox}{on line,enhanced,
  colback=promptchip,colframe=promptchip,boxrule=0pt,arc=2pt,boxsep=0pt,
  left=2pt,right=2pt,top=1.2pt,bottom=1.2pt,
  fontupper=\promptmono\color{promptaccent}}

\newtcolorbox[auto counter]{promptbox}[2][]{%
  enhanced,breakable,
  colback=promptback,colframe=promptframe,boxrule=0.6pt,arc=3pt,
  colbacktitle=prompttitle,coltitle=promptcodecolor,
  fonttitle=\sffamily\bfseries\small,
  title={\faTerminal\enspace Prompt~\thetcbcounter: #2},
  title after break={\faTerminal\enspace Prompt~\thetcbcounter: #2 (continued)},
  toptitle=1.5mm,bottomtitle=1.5mm,lefttitle=3mm,
  left=3mm,right=3mm,top=2.5mm,bottom=2.5mm,
  fontupper=\small\sffamily,
  before upper={\raggedright\frenchspacing\setlength{\parskip}{5pt}%
    \let\emph\promptemph
    \setlist[itemize]{leftmargin=1.5em,labelsep=0.5em,topsep=2pt,
      itemsep=1.5pt,parsep=0pt,
      label={\color{promptaccent}\footnotesize\faCaretRight}}},
  before skip=8pt plus 2pt minus 2pt,
  after skip=8pt plus 2pt minus 2pt,
  #1
}

\newcommand{\ourmethod}{Code2Object\xspace}
\newcommand{\ourbench}{\ourmethod-Bench\xspace}

\AtEndPreamble{%
  \crefname{figure}{Figure}{Figures}
  \Crefname{figure}{Figure}{Figures}
  \crefname{table}{Table}{Tables}
  \Crefname{table}{Table}{Tables}
  \crefname{section}{Section}{Sections}
  \Crefname{section}{Section}{Sections}
  \crefname{subsection}{Section}{Sections}
  \Crefname{subsection}{Section}{Sections}
  \crefname{subsubsection}{Section}{Sections}
  \Crefname{subsubsection}{Section}{Sections}
  \crefname{equation}{Equation}{Equations}
  \Crefname{equation}{Equation}{Equations}
  \crefname{appendix}{Appendix}{Appendices}
  \Crefname{appendix}{Appendix}{Appendices}
  \crefname{tcb@cnt@promptbox}{Prompt}{Prompts}
  \Crefname{tcb@cnt@promptbox}{Prompt}{Prompts}
  
}

\usepackage{tikz}
\usepackage{fontawesome5}

\usepackage{colortbl}
\definecolor{bvbgroupfg}{HTML}{172B43}
\definecolor{bvbcream}{HTML}{FFF5E4}
\definecolor{bvbpeach}{HTML}{FAEDE3}
\definecolor{bvbmint}{HTML}{E8F5E4}
\definecolor{bvbseafoam}{HTML}{E3F3EC}
\definecolor{bvbblue}{HTML}{E5F3FE}
\definecolor{bvbsteel}{HTML}{E2EBF8}
\definecolor{bvbrose}{HTML}{F7E5EB}
\definecolor{bvblavender}{HTML}{F5ECFD}
\definecolor{bvbteal}{HTML}{E2F2F5}
\definecolor{bvbpurple}{HTML}{6932A1}

\definecolor{taskefficiency}{HTML}{C46200}
\definecolor{taskoverall}{HTML}{007A82}
\definecolor{taskfidelity}{HTML}{21850E}
\definecolor{taskmesh}{HTML}{6932A1}
\definecolor{taskcode}{HTML}{1266B5}
\newcommand{\hleff}[1]{\textcolor{taskefficiency}{\textbf{#1}}}
\newcommand{\hloverall}[1]{\textcolor{taskoverall}{\textbf{#1}}}
\newcommand{\hlfid}[1]{\textcolor{taskfidelity}{\textbf{#1}}}
\newcommand{\hlmesh}[1]{\textcolor{taskmesh}{\textbf{#1}}}
\newcommand{\hlcode}[1]{\textcolor{taskcode}{\textbf{#1}}}
\definecolor{frontiermediumbg}{HTML}{EDF6EB}
\definecolor{frontiermediumfg}{HTML}{217A3C}
\definecolor{frontiermediumborder}{HTML}{C9E2C2}
\definecolor{frontierhighbg}{HTML}{DAEBD6}
\definecolor{frontierhighfg}{HTML}{1B6330}
\definecolor{frontierhighborder}{HTML}{A8CFA0}
\definecolor{frontierxhighbg}{HTML}{C9E2C2}
\definecolor{frontierxhighfg}{HTML}{144D24}
\definecolor{frontierxhighborder}{HTML}{88BC7E}
\newcommand{\frontiereffort}[1]{%
  \hspace{0.25em}\raisebox{0.45ex}{%
    \tikz[baseline=(effort.base)]\node[
      fill=frontier#1bg,draw=frontier#1border,text=frontier#1fg,
      rounded corners=1pt,line width=0.25pt,
      inner xsep=1.8pt,inner ysep=0.6pt,
      font=\sffamily\fontsize{5.5}{6}\selectfont](effort){#1};}%
}
\newcommand{\frontiermedium}{\frontiereffort{medium}}
\newcommand{\frontierhigh}{\frontiereffort{high}}
\newcommand{\frontierxhigh}{\frontiereffort{xhigh}}
\newcommand{\frontiermodel}[3][pdf]{%
  \makebox[1.3em][c]{\raisebox{-0.2\height}{%
    \includegraphics[width=1em,height=1em,keepaspectratio]{assets/frontier_vision/#2.#1}}}%
  \hspace{0.25em}#3%
}
\newcommand{\frontierkimimodel}[1]{%
  \makebox[1.3em][c]{\raisebox{-0.2\height}{%
    \tikz\node[fill=black,rounded corners=0.7pt,inner sep=0.7pt]{%
      \includegraphics[height=0.85em]{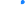}};}}%
  \hspace{0.25em}#1%
}
\newcommand{\tasknotapplicable}{--}
\newcommand{\tasktablesetup}{%
  \small
  \setlength{\tabcolsep}{2pt}%
  \renewcommand{\arraystretch}{0.9}%
}
\newcommand{\taskheadcell}[2]{%
  \multicolumn{1}{c}{\textcolor{#1}{\textbf{#2}}}}
\definecolor{taskproprietarybg}{HTML}{EFE9FA}
\definecolor{taskrankbase}{HTML}{3B7DD8}
\colorlet{taskrankbg}{bvbblue}
\colorlet{taskrank}{taskrankbase!55!white}
\colorlet{taskranktext}{promptaccent}
\colorlet{tasktablemeshbg}{bvbrose}
\definecolor{tasktablemeshtext}{HTML}{A63A5B}
\newcommand{\taskrankcell}[1]{%
  \pgfmathsetmacro{\taskrankshade}{62-42*(#1-1)/max(\taskrankcount-1,1)}%
  \edef\taskrankfill{\noexpand\cellcolor{taskrank!\taskrankshade!white}}%
  \taskrankfill #1%
}

\newlength{\suppcontentwidth}
\definecolor{suppgroupbg}{HTML}{EEF3F8}
\definecolor{suppsubtotalbg}{HTML}{F0F4F8}
\definecolor{supptotalbg}{HTML}{DFE8F3}
\newcommand{\supptablesetup}{%
  \small
  \setlength{\tabcolsep}{3pt}%
  \renewcommand{\arraystretch}{1.06}%
}
\newcommand{\supptablegroup}[4]{%
  \rowcolor{#2}[0pt][0pt]%
  \multicolumn{#1}{@{}l@{}}{\strut\textcolor{#3}{\textit{#4}}} \\
}

\newcommand{\fullresultstable}[3]{%
  \par\smallskip
  \begingroup
  \def\taskfullcolumns{#1}%
  \fontsize{8}{10}\selectfont
  \setlength{\tabcolsep}{1.6pt}%
  \setlength{\aboverulesep}{0pt}%
  \setlength{\belowrulesep}{0pt}%
  \renewcommand{\arraystretch}{1.16}%
  \resizebox{\linewidth}{!}{%
    \begin{tabular}{#2}
      \toprule
      #3%
      \bottomrule
    \end{tabular}}%
  \endgroup}
\newcommand{\taskfullgroup}[2]{%
  \rowcolor{#1}[0pt][0pt]\multicolumn{\taskfullcolumns}{@{}l@{}}{%
    \strut\textcolor{bvbgroupfg}{\textit{#2}}} \\}
\newcommand{\taskfullmetric}[2]{%
  \makebox[1.8em]{\rotatebox{70}{%
    \fontsize{7.5}{9}\selectfont\strut #1\,\ensuremath{#2}}}}
\newcommand{\taskfullfidelityheads}{%
  \taskfullmetric{CD}{\downarrow} & \taskfullmetric{$F@0.01$}{\uparrow} &
  \taskfullmetric{HD}{\downarrow} & \taskfullmetric{VIOU}{\uparrow} &
  \taskfullmetric{SIOU}{\uparrow} & \taskfullmetric{NC}{\uparrow} &
  \taskfullmetric{SigLIP}{\uparrow}}
\newcommand{\taskfullmeshheads}{%
  \taskfullmetric{TS}{\uparrow} & \taskfullmetric{$\Delta$CC}{\downarrow} &
  \taskfullmetric{Wiring}{\uparrow} & \taskfullmetric{Structure}{\uparrow} &
  \taskfullmetric{Inward}{\downarrow}}
\newcommand{\taskfullresults}[1]{%
  \fullresultstable{18}{@{}l*{7}{c}*{5}{c}*{5}{c}@{}}{%
    & \multicolumn{7}{c}{\hlfid{Fidelity}}
    & \multicolumn{5}{c}{\hlmesh{Mesh quality}}
    & \multicolumn{5}{c@{}}{\hlcode{Code quality}} \\
    \cmidrule(lr){2-8}\cmidrule(lr){9-13}\cmidrule(l){14-18}
    \textbf{Model} & \taskfullfidelityheads & \taskfullmeshheads &
    \taskfullmetric{Source}{\uparrow} & \taskfullmetric{Build}{\uparrow} &
    \taskfullmetric{Edits}{\uparrow} & \taskfullmetric{Tasks}{\uparrow} &
    \taskfullmetric{Judge}{\uparrow} \\
    \midrule
    #1}}
\usepackage{placeins}

\usepackage{titletoc}

\newcommand{\reporttitle}[1]{Code2Object#1: Benchmarking and Harnessing \mbox{Agentic 3D Code Generation}}
\newcommand{\reporttitlewithicon}{\reporttitle{\,\raisebox{-0.28em}{\includegraphics[height=1.35em]{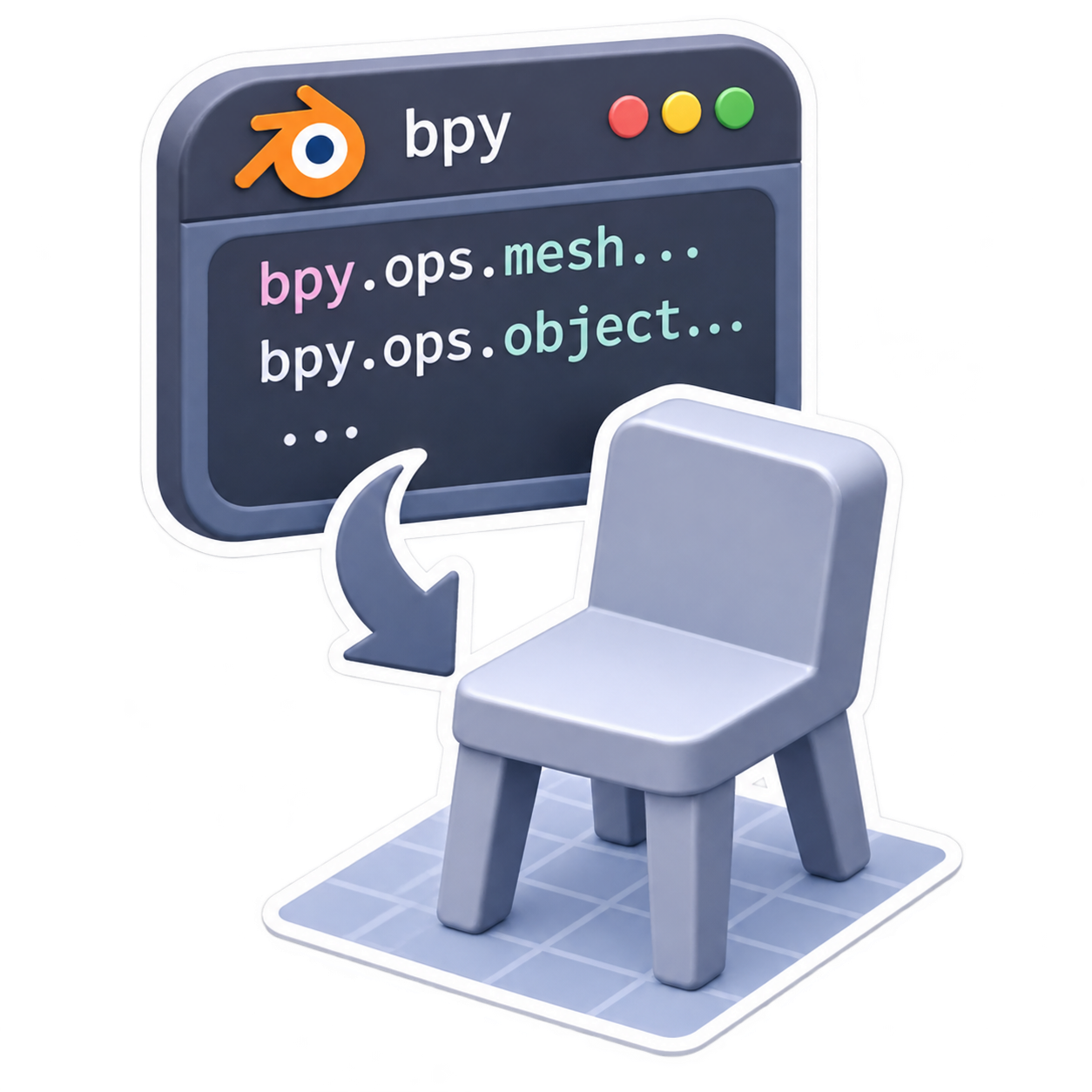}}}}
\title{\reporttitlewithicon}
\author{%
  \textbf{Qinfeng Xiao}$^{1,2,*}$\quad
  \textbf{Chenhan Jiang}$^{2,*,\ddagger}$\quad
  \textbf{Wenyi Li}$^{4}$\quad \textbf{Xinyuan Zhang}$^{2}$\\
  \textbf{Bo Yang}$^{1,\dagger}$\quad
  \textbf{Kit-lun Yick}$^{1,\dagger}$\quad
  \textbf{Yirui Guan}$^{2}$\quad \textbf{Lifu Wang}$^{2}$\\
  \textbf{Xiaoxue Chen}$^{2}$\quad \textbf{Song Tang}$^{2}$\quad \textbf{Jiaxin Lin}$^{2}$\quad \textbf{Rui Chen}$^{2}$\\[4pt]
  {\small $^{1}$Hong Kong Polytechnic University\quad
    $^{2}$Tencent Hunyuan Team}\\
  {$^{4}$Tsinghua University\quad \small $^{5}$University of Chinese Academy of Sciences}\\[2pt]
  {\small\ttfamily qin-feng.xiao@connect.polyu.hk, jchcyan@gmail.com}\\[2pt]
  {\footnotesize $^{*}$Equal contribution\quad $^{\dagger}$Corresponding authors\quad
    $^{\ddagger}$Project leader}\\[4pt]
  {\small\faGithub\hspace{0.6em}\url{https://github.com/larryshaw0079/code2object}}%
}

\hypersetup{
  pdftitle={\reporttitle{}},
  pdfauthor={Qinfeng Xiao, Chenhan Jiang, Yirui Guan, Wenyi Li, Xinyuan Zhang, Bo Yang, Kit-lun Yick, Lifu Wang, Xiaoxue Chen, Song Tang, Jiaxin Lin, Rui Chen}
}

\begin{document}
\maketitle
\begin{abstract}

Frontier MLLMs excel at structured mechanical CAD modeling, yet how well they transcribe arbitrary, in-the-wild 3D objects into artist-grade procedural code remains unclear.
To bridge this gap, we introduce \textbf{\ourmethod} across three core contributions.
First, we construct \textbf{\ourbench} for \emph{wild-to-procedural 3D coding} over 368 artist-authored assets across 11 categories, 40 subcategories, and diverse modeling styles, totaling 1,104 tasks with paired 3D ground truth under Multi-view-to-3D (MV-to-3D), Single-view-to-3D (SV-to-3D), and Clay-to-3D.
Second, whereas existing metrics offer limited signals restricted to VLM judges or surface distances, we propose a \textbf{multi-level evaluation suite} (17 quality and 3 efficiency metrics) that cuts 3D coding into three capability levels---\emph{geometric fidelity}, \emph{mesh quality}, and \emph{execution-grounded code quality}---providing fine-grained supervision and evaluation signals to guide frontier MLLMs and 3D coding research, and revealing that high fidelity ensures neither clean topology nor reliable semantic edits.
%
Third, we develop \textbf{\ourmethod-Harness}, an agentic workflow pairing MLLM modeling with critic-free geometric optimization, polygon-guided code repair, and an optional skill memory that distills modeling experience into reusable rules.
%
On MV-to-3D with GPT-6.1~Sol and Claude~Opus~5.5, it improves geometric fidelity by \hlfid{1.32--2.87} points and mesh quality by \hlmesh{1.56--4.15} points over their native agents, using \hleff{41.86--64.00\%} fewer tokens.

\medskip
\noindent\textbf{Project Page: \renewcommand{\ttdefault}{lmtt}\url{https://larryshaw0079.github.io/code2object/}}

\end{abstract}

\begin{figure}[htbp]
  \centering
  \includegraphics[width=0.95\linewidth]{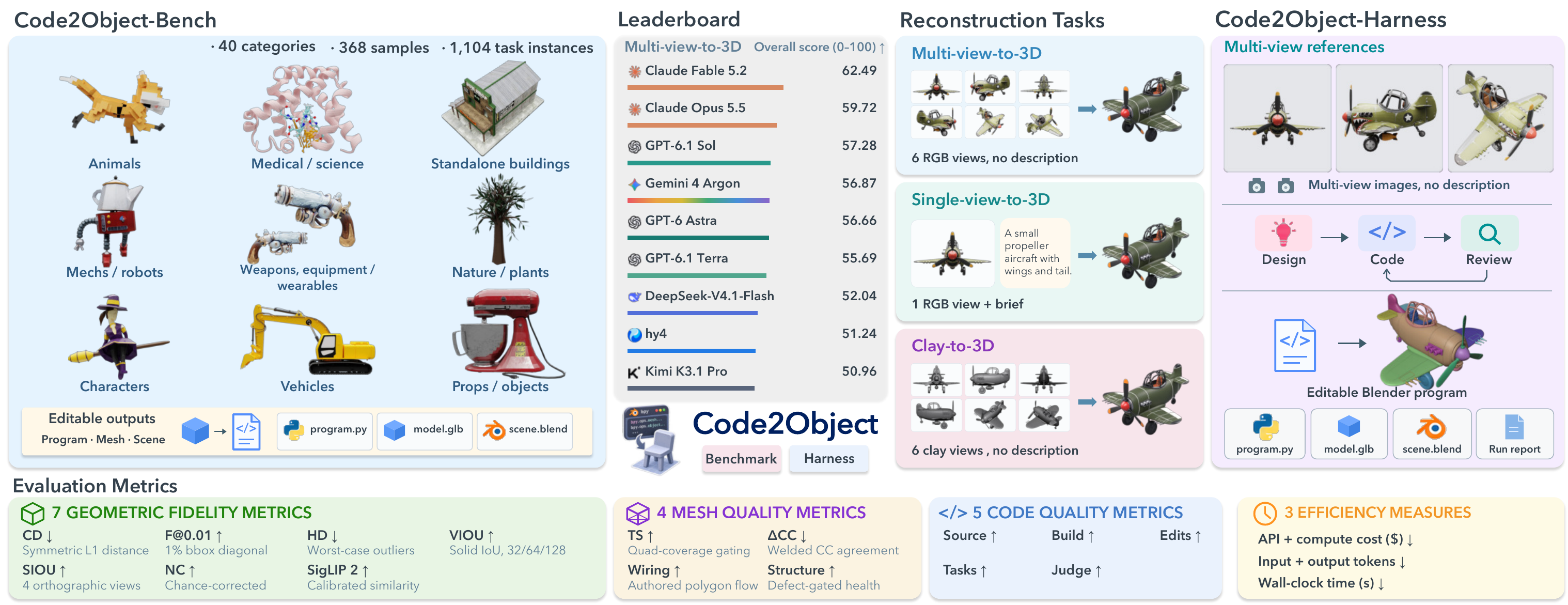}
  \caption{\textbf{Overview of the \ourmethod ecosystem.}}
  \label{fig:teaser}
\end{figure}

\clearpage
\setcounter{tocdepth}{2}
\tableofcontents
\clearpage

\section{Introduction}
\label{sec:intro}

Automated 3D asset generation is essential for scaling content creation across gaming~\cite{lei2025hunyuan3dstudio}, film~\cite{liu2026advances,gu2025blendergym}, industrial design~\cite{dong2025histcad,zhang2026benchcad}, and embodied simulation~\cite{zhou2026articraft,lyu2026rfwa}, where manual modeling remains slow and labor-intensive.
Although native 3D generators~\cite{yang2024hunyuan3d,hunyuan3d21,lai2025hunyuan3d25highfidelity3d,xiang2026native,wu2026direct3d,sam3dteam2025sam3d3dfyimages} rapidly synthesize detailed shapes from images, the resulting meshes lack part structure and clean topology, making them cumbersome to post-process and difficult to edit~\cite{lei2025hunyuan3dstudio,liu2025meshrft,lin2026procedura}.
To overcome these limitations, \emph{3D coding} represents 3D assets as executable procedural programs~\cite{he20263dcoding,liu2026advances,wang2026adsl,lin2026procedura,zhou2026articraft}, enabling structured part hierarchies, procedural geometry, and parametric editability (\cref{fig:teaser}).
Beyond standalone asset creation, such executable 3D representations increasingly serve as programmable, geometry-grounded foundations for world models~\cite{huang2026programmable,lin2026memorenderer}, interactive gaming~\cite{zhangmatrix}, embodied intelligence~\cite{bwm2026bwm,liu2026agentic}, and controllable video generation~\cite{wang2026code}.
Within this paradigm, frontier MLLMs equipped with iterative agentic loops~\cite{lu2025ll3m,zhang2026shapecraft,zhou2026articraft,wang2026adsl,lin2026procedura,gao20263dcodeverse,lyu2026rfwa,wang20263dcodefactory} already excel on structured mechanical CAD benchmarks~\cite{dong2025histcad,zhang2026benchcad,doris2026cadbench,yang2026p3d}, yet advancing agentic 3D coding to general production requires answering three core questions:

\begin{questionbox}
  \item[Q1:] How well can frontier models act like experienced artists to transcribe arbitrary, in-the-wild 3D objects into compact procedural code?
  \item[Q2:] Beyond visual and surface fidelity, how sound are their mesh topology and 3D code, and how does 3D coding compare with native 3D generation?
  \item[Q3:] How can we harness frontier LLMs for higher-quality 3D coding with fewer tokens?
\end{questionbox}

Existing 3D-code benchmarks leave the first two questions open (\cref{tab:benchmark-summary}): programmatic CAD suites (\eg, BenchCAD~\cite{zhang2026benchcad,doris2026cadbench,dong2025histcad,yang2026p3d}) target constrained CSG/sketch-extrude mechanical parts, synthetic Blender suites (3DCodeBench~\cite{gao20263dcodebench}, 3DHarnessBench~\cite{liu20263dharnessbench}) rely on narrow Infinigen factories, and wild-brief suites (BlenderWorld~\cite{fang2026blenderworld}) lack canonical 3D ground truth (\emph{GT-3D}).
We therefore introduce \textbf{\ourbench} (\cref{sec:bench}) for \emph{wild-to-procedural 3D code generation} across 368 artist-authored 3D assets spanning 11 top-level categories, 40 subcategories (\cref{fig:taxonomy}), and diverse modeling styles---hard-surface, organic, voxel, hybrid, procedural, and scanned, plus multi-object compositions (\cref{fig:benchmark-metadata})---yielding 1,104 task instances with full paired \emph{GT-3D} under \emph{Multi-view-to-3D} (MV-to-3D), \emph{Single-view-to-3D} (SV-to-3D), and \emph{Clay-to-3D} tasks.

Equally critical are principled evaluation metrics, since reliable evaluation and supervision signals are essential to guide frontier MLLM post-training~\cite{wang20263dcodefactory,liu2025meshrft} and 3D coding research~\cite{he20263dcoding,liu2026advances}.
Yet existing metrics provide limited signals restricted largely to 2D VLM judges or coarse fidelity distances~\cite{fang2026blenderworld,yin2026viga,noor2026nova3d,gu2025blendergym,lin2026frontier3dbench,wang20263dcodeedit}, overlooking polygon topology, normal orientation, and behavioral editability.
We therefore design a \textbf{multi-level evaluation suite} (\cref{sec:bench-metrics}) of 17 quality and 3 efficiency metrics that cuts 3D coding into three capability levels: (1)~\emph{geometric fidelity} across surfaces, volumes, silhouettes, normals, and renders; (2)~\emph{mesh quality}, introducing quad edge-flow grading (\emph{Wiring}), defect-gated health (\emph{Structure}), and visible normal orientation (\emph{Inward}); and (3)~\emph{execution-grounded code quality}, auditing AST hygiene, build determinism, perturbation integrity, and semantic edits.

Evaluating 11 frontier MLLMs on \ourbench (\cref{sec:exp-frontier}, \cref{tab:task-results})---where proprietary models lead open-source counterparts yet peak at 61.25--65.58 overall---reveals three takeaways:
(1)~fidelity, mesh quality, and editability decouple (\cref{fig:rank-transition})---Claude~Fable~5.2 leads overall and in fidelity across all three tasks as well as MV-to-3D mesh quality, GPT-6~Astra leads SV-to-3D and Clay-to-3D mesh quality, and Claude~Opus~5.5 leads MV-to-3D code quality, while Gemini~4~Argon ranks second in fidelity yet drops to fourth in mesh quality due to inverted visible normals and ranks last in code quality, alongside an open-source fidelity gap;
(2)~on SV-to-3D, leading coding agents match or surpass native 3D generators~\cite{xiang2026native,hunyuan3d21,sam3dteam2025sam3d3dfyimages} in fidelity with cleaner quad wiring, higher aggregate mesh quality, and editable hierarchies; and
(3)~even the strongest frontier models suffer from distinct, serious failure modes (\cref{sec:insight-failure-modes}): Gemini~4~Argon frequently emits inverted face normals, GPT-6~Astra extrudes 2D textures into spurious 3D geometry, and Claude~Opus~5.5 over-coarsens assemblies by omitting fine and internal details.

These quality requirements also motivate our approach to generation: frontier MLLMs can decompose objects and synthesize executable programs, yet accurate proportions and clean polygon topology require explicit geometric feedback.
We propose \textbf{\ourmethod-Harness} (\cref{sec:method}; \cref{fig:framework}), a harness framework~\cite{liu2026advances} built around \emph{measure instead of ask}.
The model plans and drafts layered part code, while the host calibrates cameras~\cite{hernandez2007silhouette} and fits declared parameters~\cite{kodnongbua2023reparamcad} without LLM calls.
Polygon scores guide local code repairs, gated by quality improvement, structural checks, and bounded silhouette drift.
An optional \emph{skill memory} distills measured construction and repair experience into frozen rules for subsequent coding.
On both tested backends, our harness leads the compared systems in fidelity and mesh quality (\cref{tab:harness}), improving over native agents by 1.32--2.87 and 1.56--4.15 points, respectively, with \mbox{42--64\%} fewer tokens.

\begin{table}[tbp]
  \centering
  \newcommand{\summaryyes}{\textcolor[HTML]{22863A}{\ding{51}}}
  \newcommand{\summaryno}{\textcolor[HTML]{C43C39}{\ding{55}}}
  \newcommand{\summarylock}{\raisebox{0.05ex}{\scalebox{0.78}{\tikz[x=1em,y=1em,baseline=-0.08em]{%
    \draw[line width=0.09em] (0.18,0.42) -- (0.18,0.65)
      arc[start angle=180,end angle=0,radius=0.20] -- (0.58,0.42);
    \fill[rounded corners=0.04em] (0.08,0) rectangle (0.68,0.46);}}}}
  \newcommand{\asseticon}[2]{\raisebox{-0.15em}{%
    \includegraphics[height=1em,width=1.4em,keepaspectratio,
      trim={#2},clip]{assets/asset_types/#1.png}}}
  \newcommand{\assetblender}{\asseticon{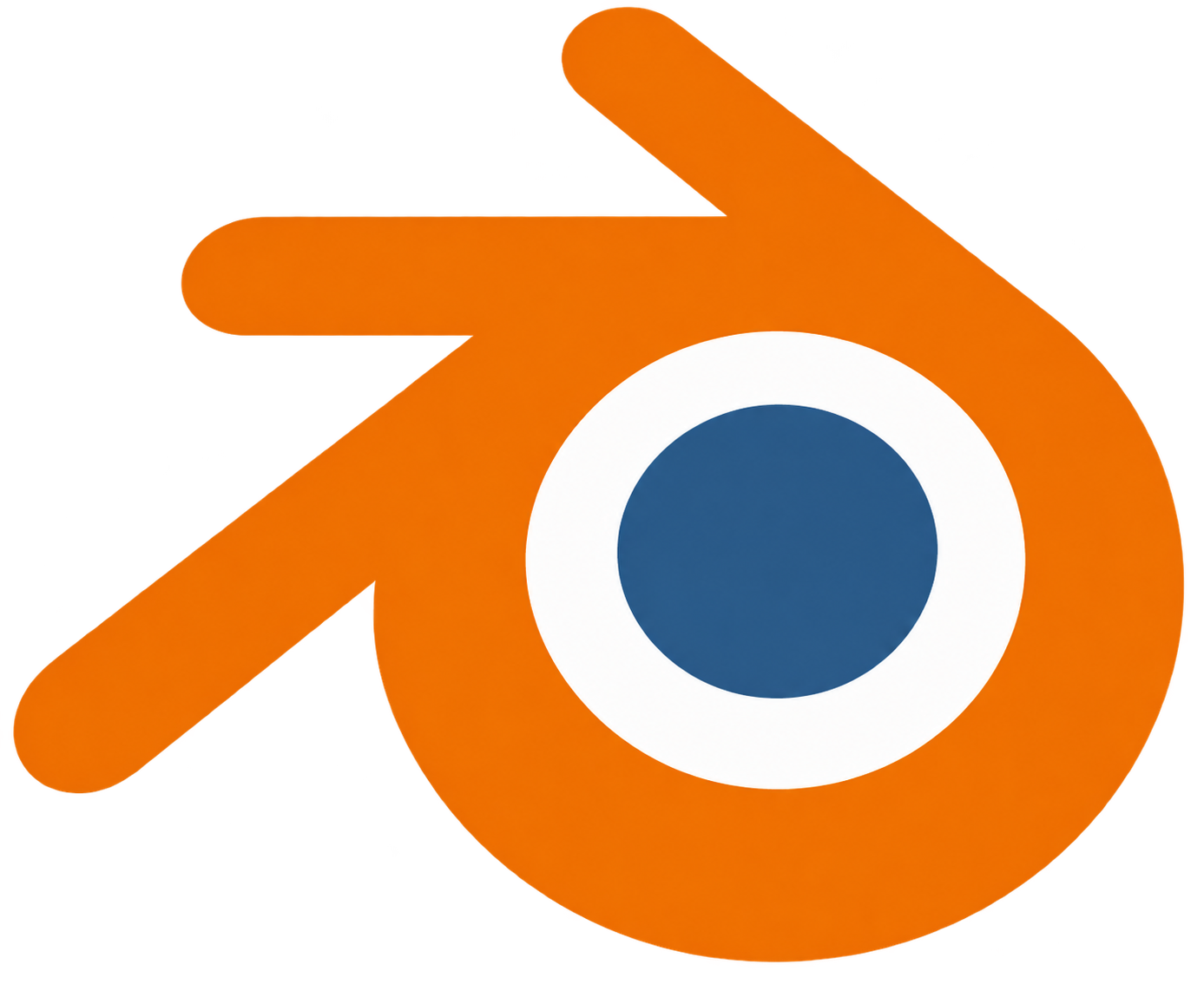}{0 16 16 0}}
  \newcommand{\assetcad}{\asseticon{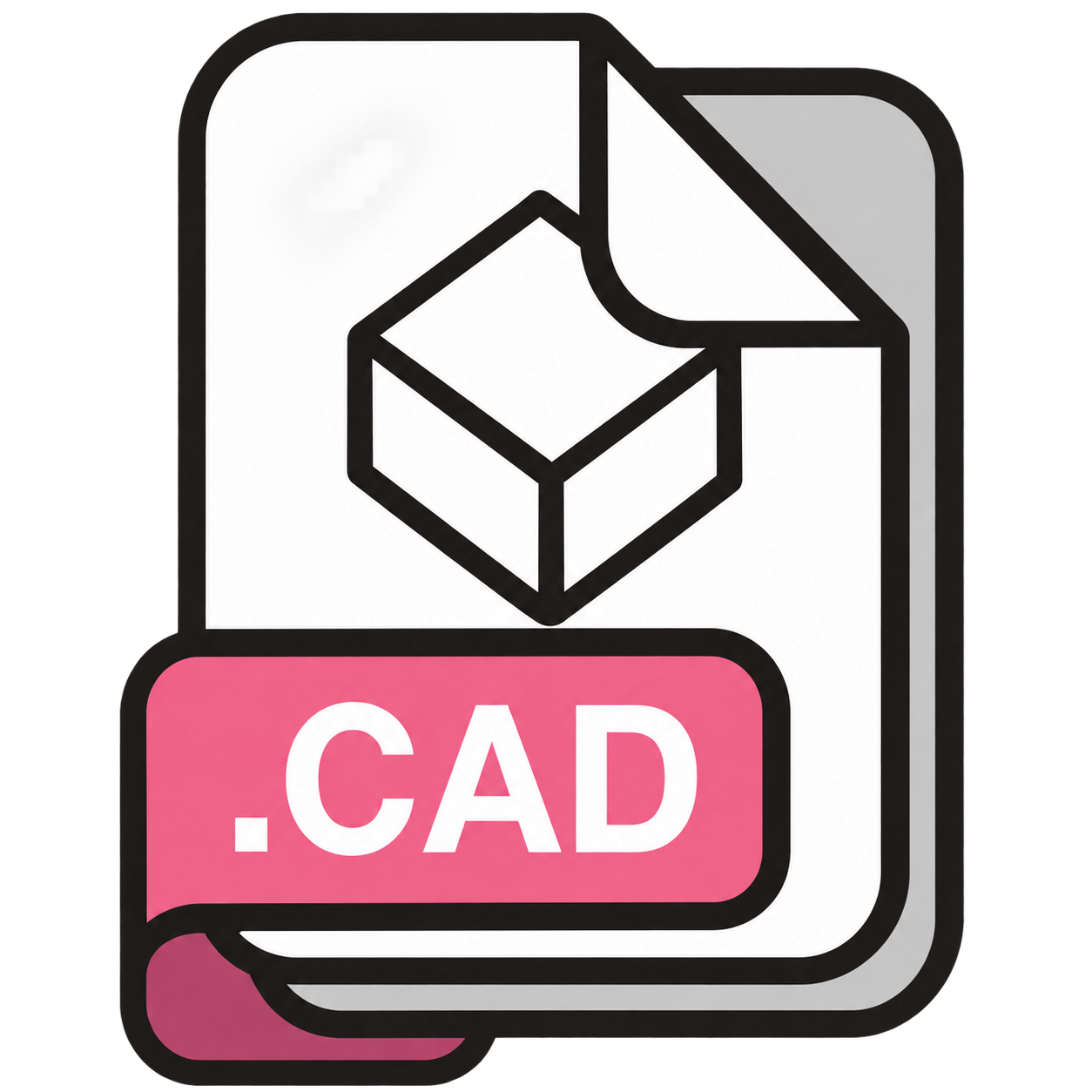}{132 0 141 12}}
  \newcommand{\assetthreejs}{\asseticon{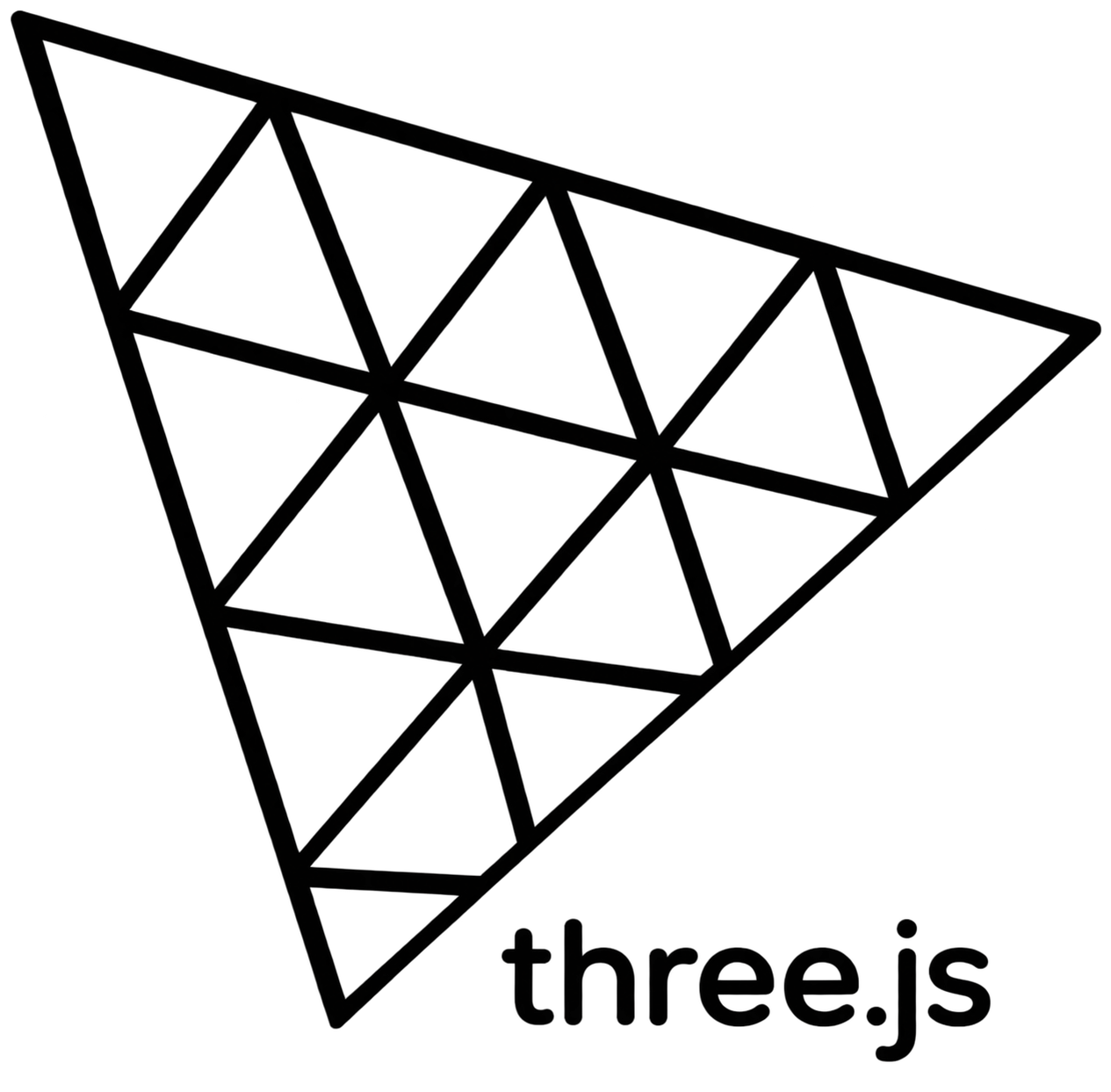}{10 32 8 9}}
  \newcommand{\assetunreal}{\asseticon{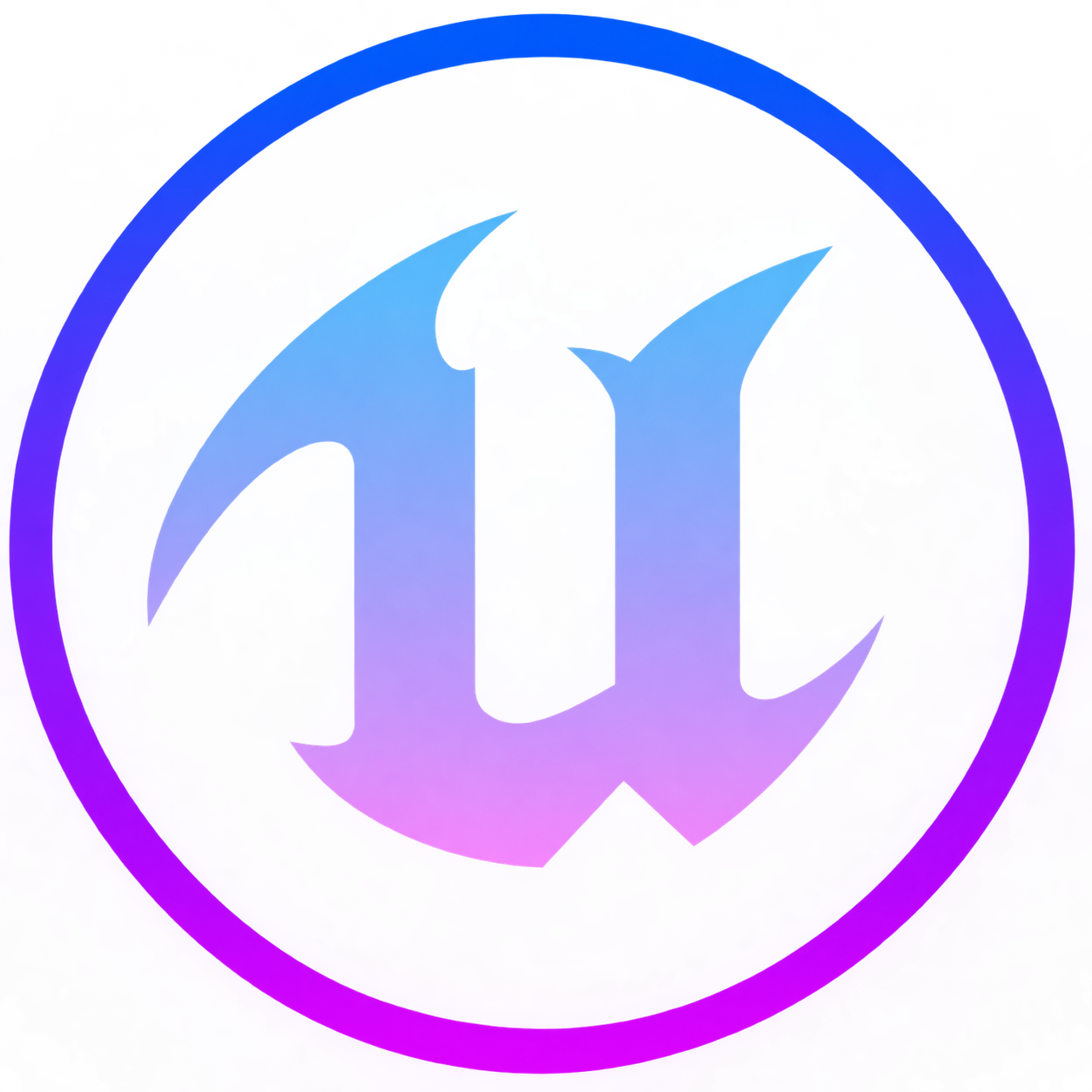}{0 0 0 0}}
  \newcommand{\assetmujoco}{\asseticon{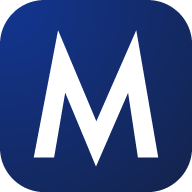}{0 0 0 0}}
  \caption{\textbf{Comparison of code-based 3D benchmarks.}
    Among general 3D-code suites, \ourbench leads in scale, category coverage, and evaluation breadth.
    Icons denote \mbox{\protect\assetblender~Blender},
    \mbox{\protect\assetcad~CAD}, \mbox{\protect\assetthreejs~Three.js},
    \mbox{\protect\assetunreal~Unreal}, and \mbox{\protect\assetmujoco~MuJoCo}.
    \emph{\# Assets} counts paired 3D targets (including scene pairs and rooms),
    \emph{\# Cats.}\ lists top-/fine-level categories, and
    \emph{\# Metrics} counts quality metrics (excluding execution checks and efficiency).
    For evaluation, \protect\summaryyes/\protect\summaryno\ indicate reported or unreported metrics,
    \protect\summarylock\ marks unreported counts (``--'': N/A), and bold highlights the highest counts among general 3D-code benchmarks.}
  \label{tab:benchmark-summary}
  \begingroup
  \definecolor{summarytask}{HTML}{59338A}
  \definecolor{summaryeval}{HTML}{1266B5}
  \definecolor{summarycadbg}{HTML}{E8ECEF}
  \fontsize{8}{9.5}\selectfont
  \setlength{\tabcolsep}{1.4pt}
  \setlength{\aboverulesep}{0pt}
  \setlength{\belowrulesep}{0pt}
  \newcommand{\summarysource}[1]{#1}
  \renewcommand{\arraystretch}{1.12}
  \resizebox{\linewidth}{!}{%
  \begin{tabular}{@{}lccccccccccc@{}}
    \toprule
    \rule[-0.7ex]{0pt}{2.6ex}
    & \multicolumn{5}{c}{\textcolor{summarytask}{\textbf{Scale \& coverage}}}
    & \multicolumn{6}{c@{}}{\textcolor{summaryeval}{\textbf{Evaluation}}} \\
    \cmidrule(lr){2-6}\cmidrule(l){7-12}
    \textbf{Benchmark}
    & \textbf{Asset type}
    & \textbf{Source}
    & \textbf{\# Assets}
    & \textbf{\# Tasks}
    & \textbf{\# Cats.}
    & \textbf{\# Metrics}
    & \textbf{Visual}
    & \textbf{Geom.}
    & \textbf{Mesh}
    & \textbf{Code}
    & \multicolumn{1}{c@{}}{\textbf{Eff.}} \\
    \midrule
    \rowcolor{summarycadbg}[0pt][0pt]
    \multicolumn{12}{@{}l@{}}{\strut\textcolor{bvbgroupfg}{\textit{CAD-Code Benchmarks}}} \\
    HistCAD~\cite{dong2025histcad}
      & \assetcad & \summarysource{CAD sets/industry} & 1{,}000 & 1{,}000 & \summarylock & 5
      & \summaryno & \summaryyes & \summaryno & \summaryyes & \summaryno \\
    BenchCAD~\cite{zhang2026benchcad}
      & \assetcad & \summarysource{Expert generators} & 17{,}900 & 23{,}448 & 7/106 & 7
      & \summaryno & \summaryyes & \summaryno & \summaryyes & \summaryno \\
    CADBench~\cite{doris2026cadbench}
      & \assetcad & \summarysource{5 public datasets} & 18{,}000 & 90{,}000 & 6/${\geq}72$ & 5
      & \summaryno & \summaryyes & \summaryno & \summaryyes & \summaryyes \\
    P3D-Bench~\cite{yang2026p3d}
      & \assetcad\hspace{0.15em}\assetthreejs & \summarysource{Text2CAD/F360} & 800 & 1{,}003 & --/19 & 14
      & \summaryyes & \summaryyes & \summaryyes & \summaryno & \summaryyes \\
    \midrule
    \rowcolor{bvbseafoam}[0pt][0pt]
    \multicolumn{12}{@{}l@{}}{\strut\textcolor{bvbgroupfg}{\textit{General 3D-Code Benchmarks}}} \\
    3DCodeBench~\cite{gao20263dcodebench}
      & \assetblender & \summarysource{Infinigen} & 212 & 424 & 6/17 & 6
      & \summaryyes & \summaryyes & \summaryno & \summaryno & \summaryyes \\
    3DHarnessBench~\cite{liu20263dharnessbench}
      & \assetblender & \summarysource{3DCodeBench} & 100 & 400 & 6/14 & 13
      & \summaryyes & \summaryyes & \summaryyes & \summaryno & \summaryyes \\
    BlenderGym~\cite{gu2025blendergym}
      & \assetblender & \summarysource{Mixed/manual} & 245 & 245 & \summarylock & 3
      & \summaryyes & \summaryyes & \summaryno & \summaryno & \summaryyes \\
    BlenderBench~\cite{yin2026viga}
      & \assetblender & \summarysource{Blender Studio} & 27 & 27 & \summarylock & 3
      & \summaryyes & \summaryno & \summaryno & \summaryno & \summaryno \\
    VoxelCodeBench~\cite{zheng2026voxelcodebench}
      & \assetunreal & \summarysource{Text prompts} & -- & 220 & 3/14 & 5
      & \summaryyes & \summaryno & \summaryno & \summaryno & \summaryno \\
    Frontier3DBench~\cite{lin2026frontier3dbench}
      & \assetblender\hspace{0.15em}\assetunreal & \summarysource{3D/imagery} & \summarylock & 145 & \summarylock & 11
      & \summaryyes & \summaryyes & \summaryno & \summaryno & \summaryyes \\
    BlenderWorld~\cite{fang2026blenderworld}
      & \assetblender & \summarysource{References/briefs} & -- & 223 & 9/22 & 10
      & \summaryyes & \summaryno & \summaryno & \summaryno & \summaryyes \\
    3DSceneBench~\cite{zhang20263dscenebench}
      & \assetmujoco & \summarysource{Agent-built rooms} & 49 & 471 & 7/-- & 15
      & \summaryyes & \summaryyes & \summaryno & \summaryno & \summaryyes \\
    \midrule
    \rowcolor{bvbblue}
    \multicolumn{1}{@{}>{\columncolor{bvbblue}[0pt][\tabcolsep]}l}{\textbf{\ourbench (Ours)}}
      & \assetblender & \summarysource{Online 3D assets} & \textbf{368} & \textbf{1{,}104} & \textbf{11/40} & \textbf{16}
      & \summaryyes & \summaryyes & \summaryyes & \summaryyes
      & \multicolumn{1}{>{\columncolor{bvbblue}[\tabcolsep][0pt]}c@{}}{\summaryyes} \\
    \bottomrule
  \end{tabular}}
  \endgroup
\end{table}

In summary, our main contributions are:
\begin{itemize}[topsep=2pt,itemsep=1pt,parsep=0pt]
    \item \emph{\textbf{\ourbench.}} A wild-to-procedural 3D code generation benchmark of 368 artist-authored assets across 11 categories, 40 subcategories, and six modeling styles, yielding 1,104 paired-GT tasks under MV-to-3D, SV-to-3D, and Clay-to-3D.
    \item \emph{\textbf{Multi-level 3D-coding evaluation metrics.}} A 20-metric evaluation suite that moves beyond narrow VLM judges and fidelity distances to decompose 3D coding into three capability levels---\emph{geometric fidelity}, \emph{mesh quality}, and \emph{execution-grounded code quality} (plus efficiency)---providing fine-grained diagnostic and supervision signals to guide frontier MLLMs and 3D coding research.
    \item \emph{\textbf{\ourmethod-Harness.}} A critic-free agentic harness combining MLLM planning and coding with numerical camera calibration, parameter fitting, gated polygon repair, and optional skill memory, improving fidelity and mesh quality with fewer tokens on both backends.
    \item \emph{\textbf{Comprehensive empirical study.}} A systematic evaluation spanning three procedural tasks, 11 proprietary and open-source frontier MLLMs, native 3D generators, and agentic harnesses, uncovering capability decoupling, model-specific failure modes, and quality--editability--cost trade-offs.
\end{itemize}

\section{Related Work}
\label{sec:related_work}

\paragraph{Agentic 3D-code generation.}
Unlike feed-forward native 3D generators that emit dense, uneditable triangle meshes~\cite{yang2024hunyuan3d,hunyuan3d22025tencent,hunyuan3d21,lai2025hunyuan3d25highfidelity3d,xiang2026native,wu2026direct3d,sam3dteam2025sam3d3dfyimages,jia2025ultrashape,lei2025hunyuan3dstudio,liu2025meshrft}, agentic 3D-code systems synthesize executable programs with explicit part hierarchies and parameters~\cite{liu2026advances,dou2026frontier3drobotics,jones2021shapemod,jones2023shapecoder}.
Prior frameworks pair multi-agent plan--execute--critique loops with structured shape graphs or CSG/CAD DSLs (ShapeCraft~\cite{zhang2026shapecraft}, aDSL~\cite{wang2026adsl}, Procedura~\cite{lin2026procedura}, CADForge~\cite{lu2026cadforge}), articulated-part SDKs and category generators (Articraft~\cite{zhou2026articraft}, RFW-A~\cite{lyu2026rfwa}), or general Blender execution and rendered feedback (LL3M~\cite{lu2025ll3m}, Nova3D~\cite{noor2026nova3d}, 3D-CoS~\cite{wang20263d}, VIGA~\cite{yin2026viga}, BlenderMCP~\cite{siddharth2025blendermcp}, Sand3D~\cite{sand3d2026}, 3DCodeVerse~\cite{gao20263dcodeverse}), while recent data-synthesis pipelines such as 3DCodeFactory~\cite{wang20263dcodefactory} scale multi-turn agentic trajectories across Blender and Three.js via reference-guided task synthesis and rubric-based filtering to fine-tune stronger 3D code agents.
Orthogonal efforts strengthen procedural synthesis and agent reliability via program re-parameterization~\cite{kodnongbua2023reparamcad}, silhouette-based multi-view calibration~\cite{hernandez2007silhouette}, transactional rollbacks~\cite{lin2026procedura}, physical 3D probes~\cite{zhou2026articraft}, reusable skill libraries~\cite{gao20263dcodeverse}, and recursive harness self-improvement~\cite{lee2026rhi,wu2026modularrsi,xu2026harness2,shah2026selfimproving}.
However, existing harnesses still spend millions of VLM tokens on viewpoint alignment, numeric tuning, and visual critique while missing wireframe defects; \ourmethod-Harness instead delegates camera calibration, bounded parameter fitting, and polygon diagnosis to zero-LLM host operators, paired with gated repair and host-distilled skill memory.

\paragraph{3D-code benchmarks and evaluation metrics.}
Existing code-based 3D suites (\cref{tab:benchmark-summary}) span programmatic CAD modeling (HistCAD~\cite{dong2025histcad}, BenchCAD~\cite{zhang2026benchcad}, CADBench~\cite{doris2026cadbench}, P3D-Bench~\cite{yang2026p3d}), synthetic or multi-domain object/shader generation (3DCodeBench~\cite{gao20263dcodebench}, 3DHarnessBench~\cite{liu20263dharnessbench}, 3DCodeVerse~\cite{gao20263dcodeverse}, Nova3D-Bench~\cite{noor2026nova3d}), program and scene editing (3DCodeEdit~\cite{wang20263dcodeedit}, BlenderGym~\cite{gu2025blendergym}, BlenderBench~\cite{yin2026viga}), and open-ended scene or world creation (Frontier3DBench~\cite{lin2026frontier3dbench}, BlenderWorld~\cite{fang2026blenderworld}, 3DSceneBench~\cite{zhang20263dscenebench}, and room/voxel/physics suites~\cite{yang2026codeasroom,zheng2026voxelcodebench,zhao2026sceneactbench,liu2026simworlds,xie2026physcodebench,lu2026worldcoderbench}).
Yet CAD suites restrict modeling to CSG/sketch-extrude parts, factory suites~\cite{gao20263dcodebench,liu20263dharnessbench} rely on synthetic Infinigen generators with narrow taxonomy coverage, and wild-brief suites~\cite{fang2026blenderworld} lack paired 3D ground truth.
Equally limiting, existing evaluation protocols rely primarily on 2D VLM judges or coarse surface distances, providing sparse diagnostic and supervision signals that miss quad edge flow, face-normal orientation, and execution-grounded editability.
\ourmethod addresses both fronts by pairing \ourbench---368 wild artist-authored GT-3D assets across 1,104 multi-regime instances---with a 20-metric evaluation suite that decomposes 3D coding into geometric fidelity, mesh quality, and code quality alongside efficiency.

\section{\ourbench}
\label{sec:bench}

\begin{figure}[!htbp]
  \centering
  \includegraphics[width=0.98\textwidth]{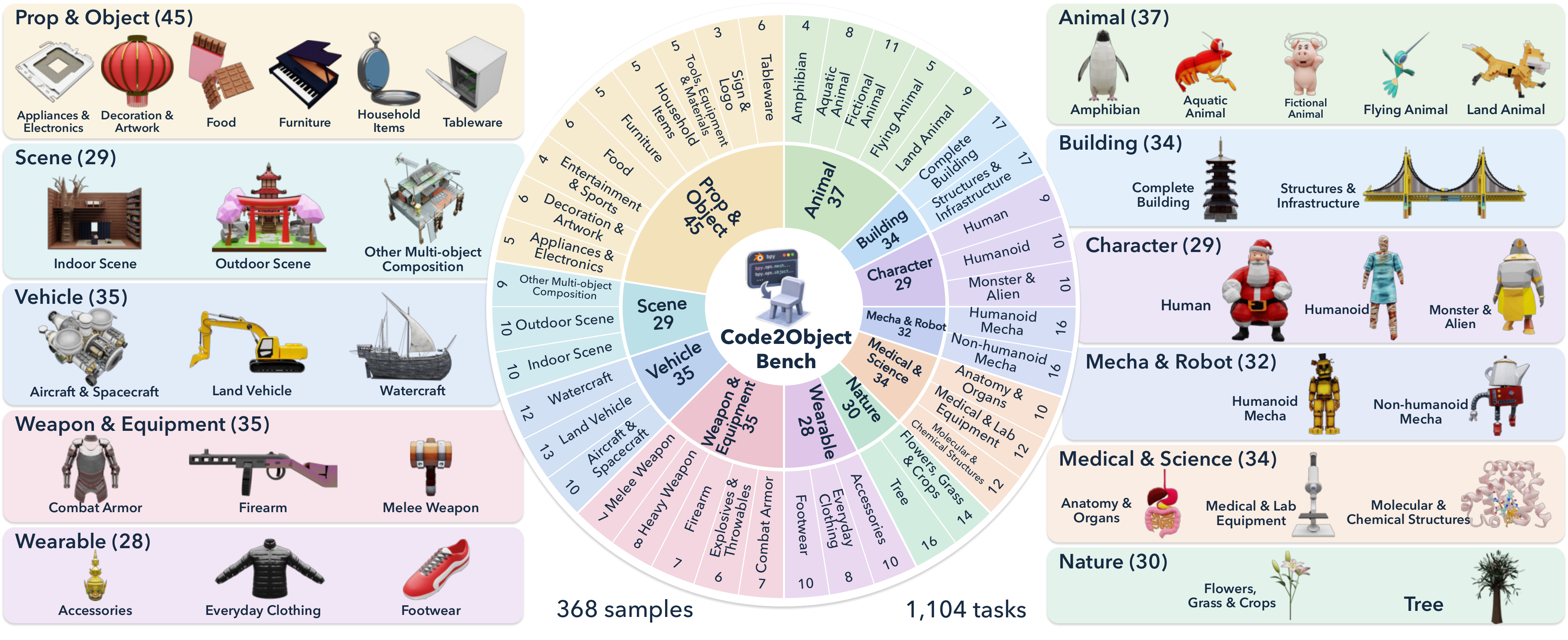}
  \caption{\textbf{Taxonomy and diversity of \ourbench.}
    The inner and outer rings show category and subcategory counts, respectively.
    The side panels show representative assets.}
  \label{fig:taxonomy}
\end{figure}

\begin{figure}[!htbp]
  \centering
  \includegraphics[width=\textwidth]{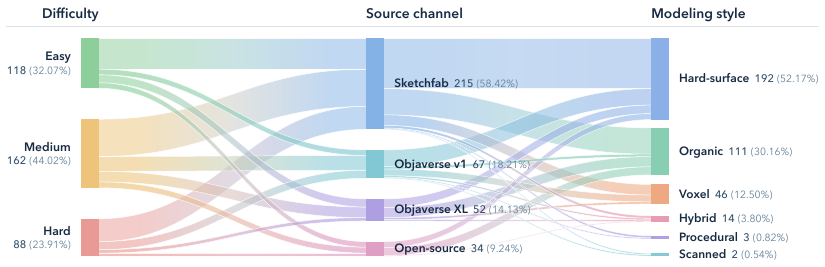}
  \caption{\textbf{Asset distribution of \ourbench.}
    Left-to-right flows trace how all 368 assets (1,104 tasks) distribute across
    difficulty tiers, source channels---Sketchfab (\url{https://sketchfab.com/}),
    Objaverse~v1~\cite{deitke2023objaverse},
    Objaverse~XL~\cite{deitke2023objaversexl}, and open-source websites---and
    modeling styles, with node bars and labels reporting counts and shares (\%).}
  \label{fig:benchmark-metadata}
\end{figure}

\subsection{Problem and Task Formulation}
\label{sec:formulation}
\label{sec:bench-tasks}

\paragraph{Agentic 3D code generation.}
We formulate 3D coding as transcribing visual and textual specifications of arbitrary, in-the-wild 3D objects into executable procedural programs in a modeling engine (\eg, headless Blender Python)~\cite{gao20263dcodeverse,fang2026blenderworld,lin2026frontier3dbench}.
The agent receives a user instruction and $V$ uncalibrated reference images $I_1,\ldots,I_V$; camera parameters and the ground-truth mesh $M_{\mathrm{gt}}$ are withheld.
It generates a standalone program $f$ with editable parameters $\theta$.
Executing $f(\theta)$ produces the mesh $M$ and its scene hierarchy, or records an execution failure.
Throughout the paper, $f$ denotes the program, $\theta$ its controls, $M$ the generated mesh, and the subscript $\mathrm{gt}$ a ground-truth quantity.
The program constructs named parts through modular builders and joint-aligned parent--child transforms~\cite{lin2026procedura,wang2026adsl,zhou2026articraft}, making structure and editability intrinsic to the output.

\paragraph{Task design.}
Across all 368 assets (1,104 task instances), \ourbench probes complementary visual 3D reasoning capabilities under three settings:
(1) \textbf{Multi-view-to-3D (MV-to-3D)} ($V=6$ RGB views: four at $0^{\circ}$ elevation and azimuths $0^{\circ},90^{\circ},180^{\circ},270^{\circ}$, plus two at $45^{\circ}$ elevation and azimuths $45^{\circ},135^{\circ}$; no object description in the prompt), testing \emph{pure visual 3D understanding and cross-view spatial transcription} without text hints;
(2) \textbf{Single-view-to-3D (SV-to-3D)} ($V=1$ canonical front RGB view plus a concise first-sentence description), testing \emph{amodal 3D completion} against full $M_{\mathrm{gt}}$ and enabling direct comparison with diffusion-/flow-based native 3D generators~\cite{xiang2026native,hunyuan3d21,sam3dteam2025sam3d3dfyimages}; and
(3) \textbf{Clay-to-3D} ($V=6$ uniform clay views plus first-sentence description), stripping albedo textures to test \emph{shape-from-shading transcription} from silhouettes, creases, and curvature gradients alone.

\subsection{Benchmark Curation and Diversity}
\label{sec:bench-const}
\label{sec:bench-stats}
\label{sec:bench-overview}
\label{sec:detailed-benchmark-statistics}

\paragraph{Data curation.}
Unlike CAD suites restricted to hard-surface CSG or sketch-extrude parts~\cite{dong2025histcad,zhang2026benchcad,doris2026cadbench,yang2026p3d}, synthetic Infinigen suites~\cite{gao20263dcodebench,liu20263dharnessbench}, or wild-brief suites lacking paired 3D references~\cite{fang2026blenderworld}, \ourbench curates artist-authored 3D assets from Sketchfab ($215$ assets, $58.42\%$), Objaverse~v1~\cite{deitke2023objaverse} ($67$, $18.21\%$), Objaverse~XL~\cite{deitke2023objaversexl} ($52$, $14.13\%$), and open-source websites ($34$, $9.24\%$; \cref{fig:benchmark-metadata}) while retaining exact ground truth $M_{\mathrm{gt}}$.
A central principle of our data selection is to deliberately prioritize challenging, geometrically complex samples spanning diverse modeling styles: whereas existing benchmarks such as 3DCodeVerse~\cite{gao20263dcodeverse} largely cover simple 3D models and CAD benchmarks focus exclusively on hard-surface geometry, we explicitly favor intricate multi-part, organic, voxel, and hybrid assets that push 3D-code agents beyond elementary shapes and mechanical parts.
To enforce this standard, automated geometry audits and manual screening remove low-face ($<100$), non-finite, or isotropically decimated/remeshed meshes before semantic and structural deduplication.
We then score candidates on geometric complexity (Willmore bending energy, convex-hull ratios, and dihedral variation) and tessellation difficulty, applying stratified sampling across categories, styles, and difficulty tiers (118 Easy, 162 Medium, and 88 Hard) to select \textbf{368} unique assets.

\paragraph{Taxonomy and modeling styles.}
The manifest spans \textbf{11} balanced top-level categories ($28$--$45$ assets each) and \textbf{40} subcategories (\cref{fig:taxonomy}), covering articulated beings (\emph{Animal}, \emph{Character}, \emph{Mecha \& Robot}), engineered and everyday artifacts (\emph{Prop \& Object}, \emph{Vehicle}, \emph{Weapon \& Equipment}, \emph{Wearable}, \emph{Medical \& Science}), and architectural, natural, or scene environments (\emph{Building}, \emph{Nature}, \emph{Scene}).
Crucially, \ourbench spans six modeling styles (\cref{fig:benchmark-metadata})---\emph{hard-surface} ($192$, $52.17\%$), \emph{organic} ($111$, $30.16\%$), \emph{voxel} ($46$, $12.50\%$), \emph{hybrid} ($14$, $3.80\%$), \emph{procedural} ($3$, $0.82\%$), and \emph{scanned} ($2$, $0.54\%$)---alongside both standalone objects and multi-object compositions (\eg, dioramas and paired sets).
These regimes demand distinct procedural idioms: sharp booleans, bevels, and profile extrusions on mechanical parts; smooth curve lofts and subdivision surfaces on anatomical or botanical forms; loop-based grid instancing on voxel models; and coordinated parent--child hierarchies across coupled or irregular assemblies.

\section{Evaluation Metrics and Protocol}
\label{sec:evaluation-metrics}
\label{sec:bench-metrics}

Proper evaluation metrics are foundational to advancing frontier MLLMs and agentic 3D coding research, as granular evaluation and supervision signals directly steer model benchmarking, data curation, reward design, and iterative refinement~\cite{wang20263dcodefactory,liu2025meshrft,he20263dcoding}.
Yet existing 3D-code benchmarks rely on narrow metric systems that provide limited signals---largely restricted to 2D VLM judges or coarse fidelity distances (\cref{tab:benchmark-summary}).
Specifically, programmatic CAD suites (\eg, HistCAD~\cite{dong2025histcad}, BenchCAD~\cite{zhang2026benchcad}, CADBench~\cite{doris2026cadbench}) focus on point or solid distances and static command proxies while omitting visual fidelity, polygon topology, and often inference cost, whereas render-centric suites (\eg, BlenderBench~\cite{yin2026viga}, VoxelCodeBench~\cite{zheng2026voxelcodebench}, BlenderWorld~\cite{fang2026blenderworld}) rely solely on rendered similarity or VLM judging without 3D geometric verification.
Even broader procedural and scene benchmarks---including P3D-Bench~\cite{yang2026p3d}, 3DCodeBench~\cite{gao20263dcodebench}, 3DHarnessBench~\cite{liu20263dharnessbench}, BlenderGym~\cite{gu2025blendergym}, Frontier3DBench~\cite{lin2026frontier3dbench}, and 3DSceneBench~\cite{zhang20263dscenebench}---score final renders or surface overlap while neglecting artist-grade mesh wiring and execution-grounded editability~\cite{gao20263dcodeverse,noor2026nova3d,wang20263dcodeedit}.
Under such coarse supervision and evaluation signals, a visually plausible output can still hide disorganized polygon soups, inverted face normals, topological defects, or brittle hard-coded scripts that break when edited.

To provide actionable diagnostic and supervision signals, we design a dedicated evaluation suite of \textbf{17} quality metrics---alongside \textbf{3} trajectory \emph{efficiency} metrics (API cost, token usage, and wall-clock time; \cref{tab:metric-overview})---that cuts 3D coding into \textbf{three capability levels}:
(1)~\emph{geometric fidelity} (7 metrics; \cref{sec:metric-fidelity}), pairing 3D surface, volumetric, silhouette, and normal agreement with calibrated perceptual similarity to verify accurate shape and appearance recovery;
(2)~\emph{mesh quality} (5 metrics; \cref{sec:metric-mesh}), grading quad topology regularity, welded component agreement, authored polygon edge flow, defect-gated structural health, and visible normal orientation to assess production-grade topology; and
(3)~\emph{code quality} (5 metrics; \cref{sec:metric-code}), auditing Blender scripts both statically and behaviorally through AST hygiene, build determinism, contact-preserving parameter perturbations, object-specific edit tasks, and a structured LLM judge to verify programmatic modularity and editability.
All raw quality metrics map via fixed, run-independent anchors into $[0,100]$ capability-level and Overall scores (\cref{sec:metric-implementation}), with full per-metric benchmark results reported in \cref{sec:full-results}.

\begin{table}[!htbp]
  \centering
  \caption{\textbf{Overview of the 17 quality evaluation metrics in \ourbench.}
    The table summarizes the metrics across the Fidelity, Mesh quality, and Code quality categories, including each metric's optimization direction ($\uparrow$/$\downarrow$), description, raw range, and category weight $w_j$.}
  \label{tab:metric-overview}
  \begingroup
  \supptablesetup
  \setlength{\tabcolsep}{4pt}
  \setlength{\aboverulesep}{0pt}
  \setlength{\belowrulesep}{0pt}
  \setlength{\suppcontentwidth}{\dimexpr\textwidth-6\tabcolsep\relax}
  \begin{tabular}{@{}>{\raggedright\arraybackslash}p{0.125\suppcontentwidth}>{\raggedright\arraybackslash}p{0.715\suppcontentwidth}>{\centering\arraybackslash}p{0.108\suppcontentwidth}>{\centering\arraybackslash}p{0.052\suppcontentwidth}@{}}
    \toprule
    \rule[-0.8ex]{0pt}{2.9ex}\textbf{Metric}
      & \textcolor{taskcode}{\textbf{Description}}
      & \textcolor{taskoverall}{\textbf{Range}}
      & \multicolumn{1}{>{\centering\arraybackslash}p{0.052\suppcontentwidth}@{}}{\textcolor{taskefficiency}{\boldmath$w_j$}} \\
    \midrule
    \supptablegroup{4}{bvbmint}{taskfidelity}{Fidelity}
    $\mathrm{CD}\!\downarrow$ & Symmetric unsquared ($L_1$) Chamfer distance of sampled surfaces
      & $[0,\infty)$ & $1/3$ \\
    $F@0.01\!\uparrow$ & Surface precision--recall F-score within $1\%$ bbox diagonal
      & $[0,1]$ & $1/3$ \\
    $\mathrm{HD}\!\downarrow$ & Symmetric Hausdorff distance for worst-case surface outliers
      & $[0,\infty)$ & $1/3$ \\
    $\mathrm{VIOU}\!\uparrow$ & Solid-volume voxel IoU averaged across $32^3$, $64^3$, and $128^3$ grids
      & $[0,1]$ & $1$ \\
    $\mathrm{SIOU}\!\uparrow$ & Four-view orthographic silhouette IoU (front, side, top, oblique)
      & $[0,1]$ & $1$ \\
    $\mathrm{NC}\!\uparrow$ & Mean unsigned dot product of aligned matched surface normals
      & $[0,1]$ & $1$ \\
    $\mathrm{SigLIP}\!\uparrow$ & Mean SigLIP~2 cosine similarity of rendered vs.\ reference views
      & $[-1,1]$ & $1$ \\
    \midrule
    \supptablegroup{4}{tasktablemeshbg}{tasktablemeshtext}{Mesh quality}
    $\mathrm{TS}\!\uparrow$ & Coverage-gated quad topology via ILP triangle-to-quad pairing
      & $[0,1]$ & $0.1$ \\
    $\Delta\mathrm{CC}\!\downarrow$ & Welded connected-component count difference ($|n-n_{\mathrm{gt}}|$)
      & $\{0,1,\ldots\}$ & $0.2$ \\
    $\mathrm{Wiring}\!\uparrow$ & Expected grade of authored polygon edge flow, poles, and loops
      & $[1,4]$ & $0.2$ \\
    $\mathrm{Structure}\!\uparrow$ & Defect-gated modeling grade over shape, defects, and complexity
      & $[1,3]$ & $0.5$ \\
    $\mathrm{Inward}\!\downarrow$ & Share of visible surface whose face normals point inward
      & $[0,1]$ & $0.2$ \\
    \midrule
    \supptablegroup{4}{bvbblue}{taskcode}{Code quality}
    $\mathrm{Source}\!\uparrow$ & Static AST audit of parameterization, dead code, clones, and rules
      & $[0,1]$ & $1$ \\
    $\mathrm{Build}\!\uparrow$ & Execution audit of part parenting, origins, and seed determinism
      & $[0,1]$ & $0.5$ \\
    $\mathrm{Edits}\!\uparrow$ & $0.9\times$/$1.1\times$ edit probes checking effect, contacts, and joints
      & $[0,1]$ & $1$ \\
    $\mathrm{Tasks}\!\uparrow$ & Share of five object-specific edit tasks passing in both directions
      & $[0,1]$ & $1.5$ \\
    $\mathrm{Judge}\!\uparrow$ & Four-stage LLM rubric rating of code structure and semantics
      & $[1,10]$ & $1$ \\
    \bottomrule
  \end{tabular}
  \endgroup
\end{table}

\subsection{Geometric Fidelity}
\label{sec:metric-fidelity}

Prior Blender benchmarks rely primarily on 2D renders that can miss occluded or hollow geometry~\cite{fang2026blenderworld,yin2026viga,noor2026nova3d}, whereas programmatic CAD benchmarks omit visual appearance~\cite{dong2025histcad,zhang2026benchcad,doris2026cadbench}.
After aligning the predicted mesh $M$ to the reference mesh $M_{\mathrm{gt}}$ in the normalized reference frame (\cref{sec:metric-implementation}), we evaluate geometric fidelity across seven complementary metrics spanning surface accuracy, volumetric and silhouette overlap, surface orientation, and rendered appearance:
\begin{itemize}
  \item \textbf{Surface distances ($\mathrm{CD}$, $F@0.01$, $\mathrm{HD}$):} Following standard 3D reconstruction benchmarks~\cite{yang2026p3d,zhang2026benchcad,gao20263dcodeverse,liu20263dharnessbench}, we evaluate aligned meshes on $N=100{,}000$ area-uniform surface samples per mesh: symmetric unsquared ($L_1$) Chamfer Distance ($\mathrm{CD}$), precision--recall F-score at threshold $\tau=0.01\,D_{\mathrm{bbox}}$ ($F@0.01$, where $D_{\mathrm{bbox}}$ is the reference bounding-box diagonal), and symmetric Hausdorff Distance ($\mathrm{HD}$) to capture worst-case surface outliers.
  \item \textbf{Volumetric IoU ($\mathrm{VIOU}$):} Following P3D-Bench~\cite{yang2026p3d}, BenchCAD~\cite{zhang2026benchcad}, and 3DCodeVerse~\cite{gao20263dcodeverse}, we compute solid-volume voxel IoU on a shared grid covering both meshes by subdividing triangles below half a voxel pitch and filling enclosed interior cavities, requiring neither watertightness nor consistent winding. Averaging across resolutions $\rho\in\{32,64,128\}$ balances coarse crack sealing against fine thin-part fidelity.
  \item \textbf{Silhouette IoU ($\mathrm{SIOU}$):} Mean 2D silhouette IoU across four $384\times384$ orthographic views---front ($-Z$), side ($-X$), top ($-Y$), and oblique ($45^{\circ}$ yaw about $+Y$)---rasterized over a shared $[-0.75,0.75]^2$ window in the normalized reference frame, with out-of-window geometry clipped rather than rescaled.
  \item \textbf{Normal Consistency ($\mathrm{NC}$):} Mean unsigned dot product $|\mathbf{n}_k\cdot\mathbf{m}_k|$ across all $2N$ bidirectional nearest-neighbor surface normals (ignoring face winding), chance-corrected via $\operatorname{clip}(2\,\mathrm{NC}-1,0,1)$ during aggregation since random isotropic normals average $0.5$.
  \item \textbf{Perceptual Similarity ($\mathrm{SigLIP}$):} Mean cosine similarity between unit-normalized SigLIP~2 So400m/14~\cite{tschannen2025siglip2} image embeddings of the reference views and aligned Blender Cycles renders: six RGB views with predicted materials for MV-to-3D, the single canonical RGB view for SV-to-3D, and six clay views with a shared clay material for Clay-to-3D. Each paired reference and render is cropped to a common square around their union silhouette with $10\%$ padding on white, and raw cosines are calibrated against frozen negative baselines during aggregation (\cref{sec:metric-implementation}).
\end{itemize}

\subsection{Mesh Quality}
\label{sec:metric-mesh}

Whereas prior suites largely omit topology or check only basic watertightness~\cite{yang2026p3d,liu20263dharnessbench,noor2026nova3d}, our mesh suite pairs scale-free welded component agreement ($\Delta\mathrm{CC}$) with four artist-grade evaluators: quad-coverage-gated topology regularity ($\mathrm{TS}$), authored polygon edge-flow grading ($\mathrm{Wiring}$), defect-gated modeling health ($\mathrm{Structure}$), and visible face-normal orientation ($\mathrm{Inward}$).

\paragraph{Topology Score ($\mathrm{TS}$).}
Following \cite{liu2025meshrft}, $\mathrm{TS}$ measures proximity to clean quad topology.
An integer linear program pairs triangles sharing a manifold interior edge $e$ into candidate quads ($x_e\in\{0,1\}$, with at most one merge per triangle), maximizing $\sum_e w_e x_e + \alpha\sum_v L_v$:
here $w_e$ scores each candidate quad via a weighted geometric mean of corner-angle proximity to $90^{\circ}$, diagonal balance, planarity, aspect ratio, opposite-side parallelism, and convexity 
, and $L_v$ rewards smooth edge flow at vertex $v$.
With $n_q$ paired quads and $n_t$ leftover triangles, the topology score is
\begin{equation}
  \begin{aligned}
  \mathrm{TS}&=s_{\mathrm{cov}}\big(0.4+0.2\,s_{\mathrm{angle}}
    +0.3\,s_{\mathrm{edge}}+0.1\,s_{\mathrm{flow}}\big),\\
  s_{\mathrm{cov}}&=\frac{2n_q}{2n_q+n_t},
  \end{aligned}
  \label{eq:metric-ts}
\end{equation}
where $s_{\mathrm{cov}}$ is quad coverage, and the shape-quality terms reward right angles, regular edges, and smooth flow:
\[
  s_{\mathrm{angle}}=1-\frac{\overline{\sum_{j=1}^{4}|\alpha_{q,j}-90^{\circ}|}}{360^{\circ}},\qquad
  s_{\mathrm{edge}}=\frac{1/\overline{r_q}+\overline{e_q}}{2},\qquad
  s_{\mathrm{flow}}=\overline{\frac{1}{1+d_q}}.
\]
For each paired quad $q$, $\alpha_{q,j}$ are its corner angles, $r_q$ is the larger opposite-edge length ratio, $e_q$ is the mean edge length divided by the longest, and $d_q$ averages $|r_q-r_{q'}|$ over edge-sharing neighbors $q'$.
A mesh with no paired quads scores $0$.
Gating by $s_{\mathrm{cov}}$ prevents a triangle soup containing only a handful of clean quads from scoring high (\eg, one perfect quad among $20{,}000$ triangles scores $10^{-4}$ rather than $0.60$).

\paragraph{Connected Components ($\Delta\mathrm{CC}$).}
Let $n$ and $n_{\mathrm{gt}}$ be the numbers of connected triangle components in the welded prediction and reference meshes.
The raw metric is $\Delta\mathrm{CC}=|n-n_{\mathrm{gt}}|$, where touching or intersecting parts remain separate unless they share vertices (while welding rejoins exporter seams).
During category aggregation, we normalize via relative agreement $\min(n,n_{\mathrm{gt}})/\max(n,n_{\mathrm{gt}})$ ($1$ if both are zero, $0$ if only one is zero) with weight $0.2$, since component counts cannot verify attachments or distinguish legitimately separate parts.

\begin{figure}[tbp]
  \centering
  \includegraphics[width=\textwidth]{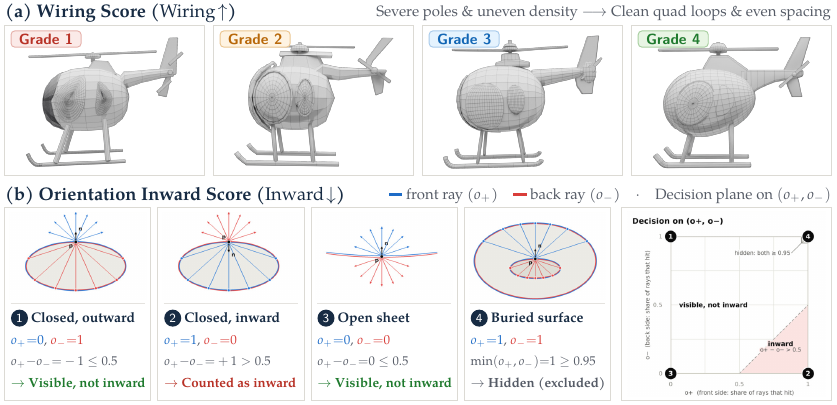}
  \caption{\textbf{Illustration of the $\mathrm{Wiring}$ and $\mathrm{Inward}$ mesh-quality metrics.}
    \textbf{(a)}~Example authored wireframes spanning $\mathrm{Wiring}$ Grades~$1$--$4$ on the same helicopter asset, progressing from severe poles and uneven density (Grade~$1$) to clean quad loops and uniform spacing (Grade~$4$).
    \textbf{(b)}~Hemisphere ray-cast occlusion for $\mathrm{Inward}$: four canonical surface cases (left) and the corresponding decision regions on $(o_+,o_-)$ (right), separating visible outward/open surfaces, visible inward surfaces ($o_+-o_->0.5$), and hidden buried geometry ($\min(o_+,o_-)\ge 0.95$).}
  \label{fig:mesh-metrics-illustration}
\end{figure}

\paragraph{Wiring score.}
$\mathrm{Wiring}$ evaluates the polygon layout and edge flow of \emph{authored meshes}, operating directly on native quads and $n$-gons from the Blender scene (or exported triangles for native 3D generators).
Grades span a $1$--$4$ scale, ranging from disorganized decimation and severe poles ($1$) to clean quad organization with well-placed poles, even spacing, and coherent edge loops ($4$; \cref{fig:mesh-metrics-illustration}(a)).
Each mesh is normalized to a centered bounding box of longest side $2$, with vertices welded within $10^{-6}$ and degenerate or duplicate faces removed.
We then extract $65$ scale-free features spanning polygon composition and regularity, vertex valence and pole clustering, local spacing, edge-loop and tangent-plane flow, and quad warpage.
Implemented as an offline-trained operator, $\mathrm{Wiring}$ uses a gradient-boosted tree regressor (XGBoost~\cite{chen2016xgboost}) trained on an expert-labeled dataset to predict a continuous score $\mathrm{Wiring}\in[1,4]$.

\paragraph{Structure score.}
$\mathrm{Structure}$ assesses overall modeling health on a $1$--$3$ scale following the priority order of human annotators---macro-shape first, topological and assembly defects second, and detail complexity third---so a defective mesh gains no credit from geometric complexity alone.
From $20{,}000$ seeded surface samples of the welded mesh in its normalized $y$-up frame, we compute dimensionless geometric features across three complementary groups:
(i)~\emph{shape} (\eg, symmetry, axis alignment, surface smoothness, proportions, and ground support),
(ii)~\emph{defects} (\eg, non-manifold geometry, open boundaries, inverted closed shells, floating fragments, coplanar overlaps, and self-intersections), and
(iii)~\emph{complexity} (\eg, part and polygon counts, crease chains, curvature, and cross-part resolution consistency).
Like $\mathrm{Wiring}$, $\mathrm{Structure}$ is an offline-trained operator powered by an XGBoost tree regressor~\cite{chen2016xgboost} fitted on an expert-labeled dataset, mapping these features to a continuous score $\mathrm{Structure}\in[1,3]$.

\paragraph{Inward (Orientation Inward Score).}
Because $\mathrm{NC}$ compares unsigned normal dot products $|\mathbf{n}_k\cdot\mathbf{m}_k|$ and $\mathrm{Structure}$'s orientation features cover closed shells only, inside-out open shells and inverted visible faces would otherwise escape penalty despite breaking back-face culling, shading, booleans, and 3D printing.
$\mathrm{Inward}$ measures the share of a prediction's visible surface whose face normals (from triangle winding, with mirroring transforms reversing winding back) point inward into the solid or an enclosed cavity.
We normalize the world-space prediction to unit longest side, draw $8{,}000$ area-uniform surface samples with face normal $\mathbf{n}$, and cast $32$ hemisphere ambient-occlusion rays per side (offset by $10^{-4}$) to measure the occluded ray share on the front side ($o_+$ around $\mathbf{n}$) and back side ($o_-$ around $-\mathbf{n}$).
A sample is \emph{visible} if $\min(o_+,o_-)<0.95$ (excluding surface buried inside other parts) and \emph{inward} if visible and $o_+-o_->0.5$, yielding $\mathrm{Inward}=\text{inward samples}/\text{visible samples}\in[0,1]$ (lower is better; \cref{fig:mesh-metrics-illustration}(b) illustrates the four ray-cast cases and decision plane, and \cref{fig:inward-normals} shows qualitative examples of detected inward surfaces).
During aggregation, $\mathrm{Inward}$ enters Mesh quality with weight $0.2$ (total Mesh weight $1.2$) via $0.05/(0.05+x)$: $0\%$ inverted maps to $1$, $5\%$ to $0.5$, and $20\%$ to $0.2$, penalizing visible inside-out parts while keeping clean-mesh sampling noise ($\lesssim 0.3\%$) under $1.5$ points.

\subsection{Code Quality}
\label{sec:metric-code}

Unlike suites that treat Blender scripts as black boxes~\cite{gao20263dcodebench,liu20263dharnessbench,gao20263dcodeverse,lin2026frontier3dbench}, rely on static CAD proxies~\cite{dong2025histcad,zhang2026benchcad,doris2026cadbench}, or judge edits only from renders~\cite{wang20263dcodeedit}, we audit the generated Blender script both statically and behaviorally.
Code quality combines five components---three measured static/execution layers ($\mathrm{Source}$, $\mathrm{Build}$, $\mathrm{Edits}$), direct task-level edit coverage ($\mathrm{Tasks}$), and a structured LLM judge ($\mathrm{Judge}$)---with category weights $1:0.5:1:1.5:1$ ($20\%,10\%,20\%,30\%,20\%$), preventing simple structural proxies (\eg, parenting alone, $2.5\%$ of Code quality) from outweighing functional editability.

\paragraph{Static and behavioral layers ($\mathrm{Source}$, $\mathrm{Build}$, $\mathrm{Edits}$).}
Each layer score in $[0,1]$ is the weighted mean of its normalized sub-components, where bounded shares remain $x$ (or $1-x$ when lower is better) and unbounded counts $x$ map to $h/(h+x)$ with anchor $h$.
If a script fails to build, $\mathrm{Build}$, $\mathrm{Edits}$, and $\mathrm{Tasks}$ score $0$, while $\mathrm{Source}$ retains its full weight denominator ($8$) and assigns $0$ to the unavailable $\mathrm{Lit/part}$ term so build failures can never inflate $\mathrm{Source}$:
\begin{itemize}
  \item \textbf{Source (weight $1$):} Static AST audit of geometry-constructing code (excluding rendering, camera, lighting, material, and I/O setup), combining six sub-components with weights $2:2:1:1:1:1$: named-parameter coverage $\mathrm{ParamCov}$ (share of named-constant references among named constants and magic numbers, where magic numbers exclude $0,1,2,0.5,90,180,360$, subscript indices, and tessellation counts), magic-number density per evaluated mesh part $\mathrm{Lit/part}$ ($h=3$; $0$ on build failure), dead-code count $\mathrm{Dead}$ (unused imports, functions, constants, local variables, and unassigned materials; $h=1$), prompt rule compliance $\mathrm{Comply}$ (share of $7$ rules covering bundled imports, no external loading, scene reset, entry point, top-level constants, and modularity), code duplication $\mathrm{Dup}$ (share of lines in cloned runs of $\ge 3$ statements and $\ge 50$ AST nodes equal up to literals), and largest hard-coded coordinate list $\mathrm{MaxPts}$ ($h=6$).
  \item \textbf{Build (weight $0.5$):} Executes the unedited script in an isolated workspace and re-executes it under a second random seed. Evaluated geometry objects are treated as parts, and two parts \emph{touch} if they intersect or lie within $\epsilon=0.005\,D_{\mathrm{bbox}}$. Combining three sub-components with weights $1:1:2$ rewards proper hierarchy, joint origins, and deterministic builds: $\mathrm{Parented}$ (share of visible geometry parts with a parent object), $\mathrm{Origin}$ (share of parts whose origin lies in/on its $\epsilon$-grown local bounding box or within $\epsilon$ of a touching part), and $\mathrm{Determ}$ (identical geometry across seeds).
  \item \textbf{Edits (weight $1$):} Runs isolated perturbation probes scaling each module-level numeric constant by $0.9\times$ and $1.1\times$ (with rendering stubbed out while preserving mesh exports) and classifies its primary effect as \emph{geometry}, \emph{appearance}, \emph{scene}, \emph{metadata}, or \emph{none}. It combines four sub-components with weights $2:2:1:1$: $\mathrm{Effective}$ (share of non-appearance/scene/metadata constants whose edits change geometry; $0$ if none), $\mathrm{Integrity}$ (share of both perturbation directions across all geometry controls, including failed probes, that change geometry while preserving all part/ground contacts without adding piercing), $\mathrm{Joints}$ (share of attached parented joints maintaining a contact point within $\epsilon$ under $\pm10^{\circ}$ local-axis turns; omitted if $0$ joints), and $\mathrm{Changed}$ (lower-is-better mean share of objects whose local mesh, parent-relative transform, or parent changes per effective edit). The weighted layer mean is multiplied by the perturbation execution success rate, and scripts with no geometry controls score $0$ even if joint checks pass.
\end{itemize}

\paragraph{Tasks (weight $1.5$).}
To verify that exposed parameters support meaningful user-level edits rather than arbitrary geometric changes, $\mathrm{Tasks}$ contributes $30\%$ of Code quality.
For each benchmark object, five natural editing tasks (\eg, ``make the legs longer'') are generated once from the object's category and description and shared across all methods and tasks.
A task passes only when \emph{both} perturbation directions ($0.9\times$ and $1.1\times$) of the single constant mapped to that task modify the expected target part(s) while preserving all assembly contacts.

\paragraph{Judge (weight $1$).}
$\mathrm{Judge}$ is a $1$--$10$ rubric rating produced by Claude Haiku~5.5 (high reasoning effort, no tool access), with schema-validated JSON responses cached for deterministic re-scoring.
Evaluation proceeds in four stages:
(1) \emph{tasks}: generates the five object-specific edit tasks from category and description alone;
(2) \emph{source}: inspects the line-numbered script, part hierarchy, editable constants, and edit tasks (requiring line-grounded evidence quotes) to rate part--code correspondence ($1$--$5$), procedural reuse ($1$--$5$), and authenticity (compliance with four anti-shortcut rules prohibiting recorded surface data, SDF/voxel/marching-cubes conversion, reference-derived geometry, and uncomputed claims), and maps each edit task to its constant and target parts;
(3) \emph{params}: rates parameter semantics across geometry constants by comparing each constant's name, comment, and value against its measured perturbation effect ($1$ match, $0.5$ partial, $0$ mismatch); and
(4) \emph{overall}: synthesizes the final $1$--$10$ score strictly from these structured findings without access to the raw script or numeric metric scores.

\subsection{Implementation Details}
\label{sec:metric-implementation}
\label{sec:metric-preprocessing}
\label{sec:metric-category-scores}
\label{sec:metric-efficiency}

\paragraph{Normalization, alignment, and welding.}
Both reference and predicted meshes are loaded as world-space triangles in a $y$-up coordinate system (applying scene-graph transforms, reversing winding under negative-determinant mirroring, and dropping non-finite or zero-area faces) and normalized by centering their axis-aligned bounding box at the origin with unit longest side.
Because predictions may be authored at arbitrary pose or scale, we align $M$ to $M_{\mathrm{gt}}$ via coarse-to-fine symmetric similarity ICP: $48$ candidate initializations ($24$ axis-aligned cube rotations, each with and without a $45^{\circ}$ yaw about $+Y$) are evaluated with short ICP on $2{,}000$ points per side, and the top $5$ candidates are refined on $10{,}000$ points for up to $100$ iterations.
Each ICP step solves closed-form Umeyama least-squares similarity~\cite{umeyama1991least} jointly over bidirectional correspondences ($M\!\to\!M_{\mathrm{gt}}$ and $M_{\mathrm{gt}}\!\to\!M$), preventing uniform scale from collapsing onto a single sub-part.
For $\mathrm{SigLIP}$ rendering, the aligned prediction is placed in the reference camera frame (scaled so the reference's farthest vertex lies at radius $0.575$).
Surface sampling ($N=100{,}000$) uses deterministic per-asset seeds so scores are invariant to batch composition, yielding an empirical finite-sample reference floor of $\mathrm{CD}\in[0.0016,0.0024]$, $F@0.01=1$, and $\mathrm{NC}\ge 0.951$.
To rejoin UV and normal seams introduced during mesh export, mesh-quality metrics ($\mathrm{TS}$, $\Delta\mathrm{CC}$, $\mathrm{Structure}$) operate on a welded copy merging vertices within $10^{-5}$ of the longest bounding-box side and removing collapsed or duplicate triangles.

\paragraph{Category aggregation and calibration.}
Each raw quality metric $x$ is mapped to $z_j\in[0,1]$ via fixed, run-independent anchors and combined using the category weights $w_j$ in \cref{tab:metric-overview}:
\begin{equation}
  \mathrm{Score}=100\,\frac{\sum_j w_j z_j}{\sum_j w_j}.
  \label{eq:category-score}
\end{equation}
The \textbf{Overall} score is the unweighted mean of Fidelity, Mesh quality, and Code quality.
Within Fidelity, $\mathrm{CD}$, $F@0.01$, and $\mathrm{HD}$ share $20\%$ weight ($1/3$ each) while $\mathrm{VIOU}$, $\mathrm{SIOU}$, $\mathrm{NC}$, and $\mathrm{SigLIP}$ each receive $20\%$ (weight $1$).
Within Mesh quality, $\mathrm{TS}$, $\Delta\mathrm{CC}$, $\mathrm{Wiring}$, $\mathrm{Structure}$, and $\mathrm{Inward}$ receive weights $0.1$, $0.2$, $0.2$, $0.5$, and $0.2$ (summing to $1.2$).
Unbounded distances map via $h/(h+x)$ with pooled median anchors $h_{\mathrm{CD}}=0.013$ and $h_{\mathrm{HD}}=0.10$; $\mathrm{Inward}$ maps via $0.05/(0.05+x)$; bounded shares are clipped to $[0,1]$; ordinal grades ($\mathrm{Wiring}\in[1,4]$, $\mathrm{Structure}\in[1,3]$, $\mathrm{Judge}\in[1,10]$) scale linearly to $[0,1]$; and $\Delta\mathrm{CC}$ uses relative $\min/\max$ count agreement.
Raw $\mathrm{SigLIP}$ cosine similarity is calibrated via $\operatorname{clip}\big((x-b)/(1-b),0,1\big)$ using frozen negative baselines $b_{\mathrm{RGB}}=0.5450$ and $b_{\mathrm{clay}}=0.5654$, estimated once on $33$ held-out reference objects with equal weight on blank renders, same-category mismatched renders, and cross-category mismatched renders (identical-image cosine $=1$).

\paragraph{Efficiency metrics and cohort protocol.}
Trajectory efficiency is measured per reconstructed model from the first inference call to final asset export (excluding post-hoc evaluation): \emph{cost} sums all inference API charges (including retries) and compute charges; \emph{average tokens} counts total input plus output tokens (where applicable); and \emph{time} records elapsed wall-clock seconds including tool and Blender execution.


\section{\ourmethod-Harness}
\label{sec:method}
\label{sec:harness-details}

\begin{figure}[!htbp]
  \centering
  \includegraphics[width=\textwidth]{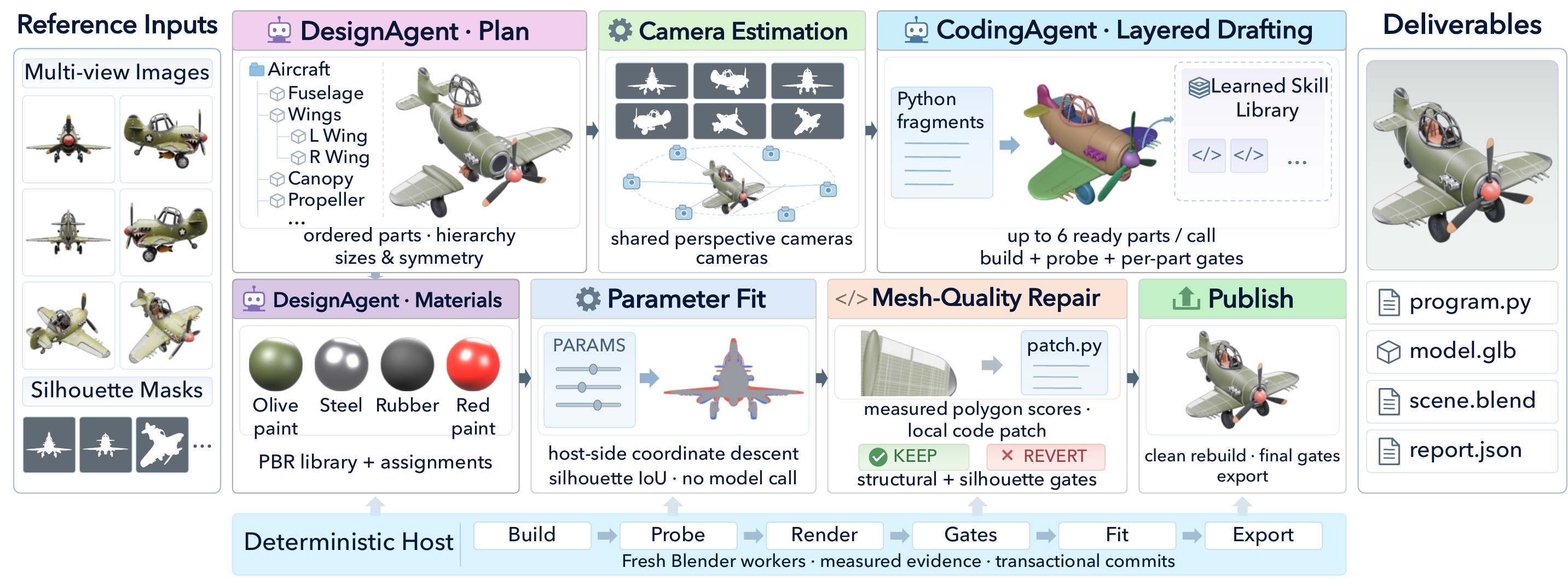}
  \caption{\textbf{Critic-free architecture of \ourmethod-Harness.}
    The \textbf{Design Agent} plans parts and assigns materials.
    The same model drafts and repairs builders as the \textbf{Coding Agent}, guided by an optional skill library.
    The host runs Blender, checks the geometry, and exports the program, mesh, scene, and report.}
  \label{fig:framework}
\end{figure}

Given six uncalibrated RGB views and a short brief, \textbf{\ourmethod-Harness} (\cref{fig:framework}) uses one multimodal model to write a standalone Blender Python program $f$.
Following prior work in agentic 3D coding~\cite{liu2026advances,wang2026adsl,lin2026procedura,zhou2026articraft}, the model decomposes the object into named parts with editable dimensions and separate builders, while a Python controller (the \emph{host}) handles camera calibration, numerical parameter fitting, polygon diagnosis, and transactional gating without a VLM critic.
Below we detail the program scaffold and each stage of the harness.

\paragraph{Program scaffold and execution.}
\label{sec:harness-scaffold}

One off-the-shelf VLM serves two stateless, tool-free roles: the \emph{Design Agent} outputs JSON part plans and PBR material assignments, and the \emph{Coding Agent} outputs Python fragments.
Building on modular program layouts with transactional rollbacks~\cite{lin2026procedura} and a named-part modeling SDK with physical 3D probes~\cite{zhou2026articraft}, the standalone program $f$ separates host-owned blocks (an inlined modeling runtime, materials, and entry point) from agent-owned blocks: scalar parameters $\theta$ (\texttt{PARAMS}), helpers, one builder per named part, and parent-relative placements (\texttt{MOUNT}).
Every build, probe, render, fit, and audit executes in an isolated headless Blender worker.
The final deliverables are the editable Blender program, exported mesh, scene, and report.

\paragraph{Silhouette-based camera calibration.}
\label{sec:method-interface}

The Design Agent identifies the front view and estimates the orientation of each image as part of its initial plan.
Using foreground masks extracted from the reference images' alpha channels, the host fits a camera rig $c$ with a shared field of view and distance and a separate azimuth and elevation for each view~\cite{hernandez2007silhouette}.
For each candidate rig, it carves a voxel visual hull from the six masks and reprojects the hull into each view. The fitted rig is
\begin{equation}
  c^* = \operatorname*{arg\,max}_{c}
    \big[C(c)-E(c)-\lambda R(c)\big].
  \label{eq:cam-fit}
\end{equation}
Here $C$ is mean mask coverage, $E$ is mean excess outside a tolerance band for voxel-hull inflation, and $\lambda R$ is a weak orientation penalty.
The Design Agent's front view sets azimuth $0^{\circ}$, and its rough orientations discourage mirror and rotation flips.
Calibration requires no additional model call.
We accept $c^*$ at $\ge 0.95$ silhouette consistency and hold it fixed during fitting and repair.
Let $S_v(f)$ be the silhouette IoU of program $f$ in input view $v$ under this rig, and $S(f)=\frac{1}{V}\sum_{v=1}^{V}S_v(f)$ its mean.
With the rig fixed, later changes in $S_v(f)$ reflect changes to the reconstructed shape; this supplies feedback without VLM calls and is distinct from the benchmark's four-view $\mathrm{SIOU}$ (\cref{sec:metric-fidelity}).

\paragraph{Layered drafting with per-part checks.}
\label{sec:method-plan-act}

The \emph{Design Agent} specifies a part hierarchy, approximate sizes, and \texttt{mirror\_of} and \texttt{repeat\_of} links between mirrored or repeated parts.
The host batches up to six parts whose parents and source geometry are already built, providing the \emph{Coding Agent} with the reference images, existing code, measured part bounds, and parent frames.
The host derives mirrored copies directly and requests only placements for repeated copies~\cite{lyu2026rfwa}.
The drafting prompt prioritizes the object's silhouette and continuous surfaces over decorative relief.
A single Blender build checks each new part separately for finite geometry, plausible scale, contact with its parent or a neighbor, and bounded interpenetration, while geometry fingerprints detect unintended changes to previously accepted parts.
Only failing parts are retried while accepted siblings are retained.
After three attempts, the host retains parts with only size, contact, or collision warnings and flags the run for review; it skips parts with other unresolved failures.
After drafting completes, one \emph{Design Agent} call assigns PBR materials to the assembled parts without changing geometry.

\paragraph{Bounded coordinate-descent parameter fitting.}
\label{sec:method-feedback}

Prompt rules declare continuous dimensions as editable parameters $\theta$ in \texttt{PARAMS}~\cite{kodnongbua2023reparamcad}.
With the cameras and part builders fixed, one Blender worker uses coordinate descent to tune one declared scalar at a time, trying increases and decreases of $20\%$, then $10\%$, then $5\%$.
Each trial keeps the program structure and cameras fixed and is retained only if it raises mean silhouette IoU across the six input views, $S(f)$.
At most one move is accepted per parameter per scale.
For positive dimensions, this bounds the final value to $[0.684,1.386]$ times its initial value (from $0.8\times0.9\times0.95$ and $1.2\times1.1\times1.05$, respectively), keeping dimensions close to the draft and reducing overfitting to the estimated viewpoints.
The search runs with no model calls under a budget of 400 evaluations or 60 minutes, whichever limit is reached first, and the host adopts the fitted program only if it rebuilds and passes the geometry checks.

\paragraph{Polygon-score-guided mesh repair.}
\label{sec:harness-repair}

A part with the right silhouette can still have irregular faces.
Following keep-or-revert patching~\cite{lin2026procedura}, an internal polygon validator replaces VLM critique; it is independent of \ourbench's \texttt{Wiring} and \texttt{Structure} graders, which do not guide repair.
For part $i$, the validator averages each object-level measure by face count. The resulting quad fraction, quad shape regularity, and vertex edge flow scores lie in $[0,1]$ and contribute equally to the part score,
\begin{equation}
  Q_i = \frac{\mathrm{quad}_i+\mathrm{shape}_i+\mathrm{flow}_i}{3}.
  \label{eq:poly-score}
\end{equation}
In each post-fit cycle, parts with face share $w_i\ge 2\%$ and $Q_i<0.75$ are ranked by their quality shortfall times face share, $(0.75-Q_i)w_i$.
The \emph{Coding Agent} receives these target parts with sub-object scores, quad-grid directives (preferring matched profile counts and quad bridges over fans, $n$-gons, or booleans), camera-matched renders paired with the corresponding reference views, and an AST dependency-sliced code view.

A candidate $f'$ replaces $f$ only when all three conditions hold:
\begin{equation}
  \text{accept}\ \Longleftrightarrow\
  \left\{\begin{aligned}
    &\text{structure check passes},\\
    &\text{silhouette check passes},\\
    &Q_i'-Q_i\ge 0.02.
  \end{aligned}\right.
  \label{eq:gate-accept}
\end{equation}
Here $Q_i'$ is the repaired part's score.
The structure check requires a valid build, changed geometry, no lost parts or stray objects, no newly floating parts, added islands, or collisions, and $\ge 80\%$ triangle retention.
The silhouette check permits an IoU drop of at most $0.01$ on average and $0.04$ in any view, measured under the fixed calibrated rig.
The quality check requires a polygon-score gain of at least $0.02$.
The host rolls back any candidate that fails a check. Repair ends when no part qualifies, after two consecutive cycles without an accepted patch, or after three cycles in total.
For example, in \cref{fig:harness-concert-repairs}(c), repairing the concert stage's front overhead truss raises its quad share from $33.33\%$ to $100\%$, while benchmark Fidelity for the asset changes from $57.33$ to $57.34$.

\paragraph{Experience-distilled skill memory.}
\label{sec:method-memory}

Unlike hand-curated skill prompts~\cite{gao20263dcodeverse}, an optional mode (\texttt{-{}-skills}) distills procedural construction rules from host measurements on prior runs without 3D ground truth.
We run the base harness on an evidence-collection subset before evaluating the memory-enabled system.
The evidence store pairs drafted constructors with part scores $Q_i$, face counts, and gate outcomes, and records before/after repair code, score changes, and silhouette changes.
Using only the generated code and these host measurements, one offline call to the same backend VLM synthesizes a compact eight-rule library (\texttt{S1}, about 1,700 tokens); examples include direct quad grids via \texttt{mesh\_from\_pydata} and building hollow walls by bridging matching inner and outer edge loops with quads instead of \texttt{boolean} cutouts.
The frozen library is appended to the \emph{Coding Agent}'s system prompt during drafting and repair, encouraging clean topology in the initial construction; raw evidence and whole prior programs are not retrieved into each coding call.

The reported GPT-6.1~Sol library was distilled from host signals on 49 benchmark assets outside the 12-asset ablation set.
Neither reference meshes nor benchmark scores enter distillation.
The full-set comparison (\cref{tab:harness-full}) includes these evidence assets, so it is not a wholly unseen-object test of skill transfer; the 12-asset ablation is disjoint from the evidence subset.
\texttt{S1} stays fixed during evaluation and is used only on Sol; the reported Opus harness uses the base harness without a learned library.
The proposed iterative rule-revision loop was not run, and learned parameter-fitting priors were discarded after preliminary tests.

\section{Benchmarking Frontier Models}
\label{sec:experiments}
\label{sec:exp-frontier}

We conduct a comprehensive empirical evaluation of 11 frontier MLLMs (seven proprietary, four open-source) across all three tasks in \ourbench, compare coding agents against native 3D generation models, and analyze decoupling trends, failure modes, modality sensitivity, and cost--quality trade-offs. Full per-metric, category-wise, and difficulty-wise breakdowns appear in \cref{sec:additional-visualization}.

\subsection{Experimental Setup and Agent Execution Protocol}
\label{sec:exp-setup}
\label{sec:agent-execution}

All 368 assets (1,104 task instances) are evaluated under the metrics and protocol in \cref{sec:evaluation-metrics}.
Each job instructs a coding agent to reconstruct a single object as a Blender Python program from its reference images using a shared prompt template instantiated per asset.
Running in an isolated Linux sandbox with Blender~5.2.2 LTS at its designated reasoning effort, the agent writes, executes, renders, and iteratively refines its script to produce a standalone modeling script, an exported 3D mesh, a Blender scene file, viewpoint renders matching the references, and a metadata summary.
Every object is reconstructed once per model, without best-of-$n$ sampling or reranking.

\paragraph{Inputs.}
Each benchmark object is provided as six RGB renders at
$1024\times1024$ pixels with transparent backgrounds, captured by a
perspective camera with a $39.6^\circ$ field of view at distance $1.86$
from the normalized object: four side views at $0^\circ$ elevation
(azimuths $0^\circ$, $90^\circ$, $180^\circ$, and $270^\circ$) and two
elevated views at $45^\circ$ (azimuths $45^\circ$ and $135^\circ$).
Camera parameters are withheld, requiring the agent to infer the
viewpoints directly from the reference images.
Textual context is limited to the first sentence of the dataset
description (\eg, ``a male mallard duck, featuring a distinctive
iridescent green head, \ldots''), while sample identifiers and category
labels are omitted.
Reference images are placed in the job workspace and inspected via the
agent's file-reading tool rather than attached to the initial prompt.

\paragraph{Agent harness and models.}
\cref{tab:agent-execution} summarizes the shared and model-specific agent
settings.
We run Claude Code headlessly and translate its Messages API requests to
the OpenAI Responses API so that evaluated GPT models operate through the
same default tool set.
Interactive prompts are automatically resolved with the first option and
plan-mode exits are auto-approved, ensuring fully unattended execution
across all jobs.

\begin{table}[!htbp]
  \centering
  \caption{\textbf{Agent configuration.}
    Settings shared by all jobs unless a model is named.}
  \label{tab:agent-execution}
  \begingroup
  \supptablesetup
  \setlength{\tabcolsep}{4pt}
  \setlength{\aboverulesep}{0pt}
  \setlength{\belowrulesep}{0pt}
  \setlength{\suppcontentwidth}{\dimexpr0.74\textwidth-2\tabcolsep\relax}
  \begin{tabular}{@{}>{\raggedright\arraybackslash}p{0.26\textwidth}>{\raggedright\arraybackslash}p{\suppcontentwidth}@{}}
    \toprule
    \rule[-0.8ex]{0pt}{2.9ex}\textbf{Setting}
      & \multicolumn{1}{p{\suppcontentwidth}@{}}{\textcolor{taskcode}{\textbf{Value}}} \\
    \midrule
    \supptablegroup{2}{bvbmint}{taskfidelity}{Shared configuration}
    Agent harness & Claude Code CLI 2.1.267, headless streaming JSON mode \\
    Tools & Default Claude Code tool set; web/tool search and web fetch disabled \\
    Permissions & All granted; questions answered with first option; plan exits approved \\
    Model API & Messages API translated to OpenAI Responses API (no server storage) \\
    Max output per request & 32,768 tokens \\
    Prompt caching & One cache key per job \\
    Request timeout / retries & 30\,min / up to 8 retries \\
    Shell command timeout & 20\,min by default, at most 60\,min per command \\
    Wall-clock budget & 4\,h per job; no limit on turns, tokens, or cost \\
    \midrule
    \supptablegroup{2}{tasktablemeshbg}{tasktablemeshtext}{Model-specific settings}
    GPT-6 Astra & Reasoning effort high, temperature 1.0 \\
    GPT-6.1 Sol & Reasoning effort xhigh, default sampling \\
    \bottomrule
  \end{tabular}
  \endgroup
\end{table}

\paragraph{Sandboxed execution.}
To ensure a reliable, reproducible, and leak-free evaluation, every
model--object job executes in a fresh, namespace-isolated Linux sandbox
with its own private workspace, process space, and agent session.
Strict isolation prevents agents from accessing ground-truth meshes,
withheld reference views, evaluation code, prior outputs, or concurrent
jobs; web tools are disabled, and network access is restricted to model
API calls.
Each sandbox provides an identical, read-only runtime---Blender~5.2.2 LTS
alongside a fixed Python~3.12 scientific environment (NumPy, Pillow,
SciPy, and headless OpenCV) with package installation disabled---while
hiding GPUs to enforce consistent CPU Cycles rendering and capping
Blender threads evenly across concurrent jobs.
Before each batch begins, an automated dry-run sandbox without model
calls verifies runtime integrity, isolation boundaries, and Blender
execution, ensuring that benchmark outcomes reflect model capability
rather than environment drift or cross-job interference.

\subsection{Main Benchmark Results}
\label{sec:exp-main-results}

\begin{table}[tbp]
  \centering
  \caption{\textbf{Results across the three reconstruction tasks on \ourbench (368 assets per task).}
    Evaluation uses full reference meshes. Overall averages Fidelity, Mesh quality,
    and Code quality. Native-generator results appear in
    \cref{sec:native-3d-generation}.
    Green badges show reasoning effort; bold marks the best quality scores
    and rank 1 within each task. ``\tasknotapplicable'' denotes unreported or
    inapplicable values. Fixed-cohort means count generation failures as zero;
    evaluator gaps require conditional means, making affected Overall scores
    and ranks~provisional.}
  \label{tab:task-results}
  \begingroup
  \fontsize{8}{9.5}\selectfont
  \setlength{\tabcolsep}{1.2pt}
  \setlength{\aboverulesep}{0pt}
  \setlength{\belowrulesep}{0pt}
  \renewcommand{\arraystretch}{1.05}
  \newcommand{\taskresultsrank}[2]{\def\taskrankcount{#1}\taskrankcell{#2}}
  \newcommand{\taskresultshead}[1]{%
    \multicolumn{1}{c}{\textcolor{taskranktext}{\textbf{\rotatebox{63}{\strut Rank$\!\downarrow$}}}}
    & \multicolumn{1}{c}{\textcolor{taskoverall}{\textbf{\rotatebox{63}{\strut Overall$\!\uparrow$}}}}
    & \multicolumn{1}{c}{\textcolor{taskfidelity}{\textbf{\rotatebox{63}{\strut Fidelity$\!\uparrow$}}}}
    & \multicolumn{1}{c}{\textcolor{tasktablemeshtext}{\textbf{\rotatebox{63}{\strut Mesh$\!\uparrow$}}}}
    & \multicolumn{1}{c#1}{\textcolor{taskcode}{\textbf{\rotatebox{63}{\strut Code$\!\uparrow$}}}}}
  \newcommand{\taskresultsgroup}[2]{%
    \rowcolor{#1}[0pt][0pt]\multicolumn{16}{@{}l@{}}{%
      \strut\textcolor{bvbgroupfg}{\textit{#2}}} \\}
  \resizebox{\linewidth}{!}{%
  \begin{tabular}{@{}l*{5}{c}*{5}{c}*{5}{c}@{}}
    \toprule
    \rule[-0.8ex]{0pt}{2.9ex}\textbf{Model \& reasoning effort}
      & \multicolumn{5}{c}{\textbf{(a) MV-to-3D}}
      & \multicolumn{5}{c}{\textbf{(b) SV-to-3D}}
      & \multicolumn{5}{c@{}}{\textbf{(c) Clay-to-3D}} \\
    \cmidrule(lr){2-6}\cmidrule(lr){7-11}\cmidrule(l){12-16}
    & \taskresultshead{} & \taskresultshead{} & \taskresultshead{@{}} \\
    \midrule
    \taskresultsgroup{taskproprietarybg}{Proprietary Models}
    \frontiermodel{fable}{Claude Fable 5.2}\frontierhigh
      & \textbf{\taskresultsrank{9}{1}} & \textbf{64.86} & \textbf{75.85} & \textbf{60.61} & 58.11
      & \textbf{\taskresultsrank{8}{1}} & \textbf{61.25} & \textbf{65.03} & 59.98 & \textbf{58.75}
      & \textbf{\taskresultsrank{8}{1}} & \textbf{65.58} & \textbf{75.07} & 61.07 & \textbf{60.60} \\
    \frontiermodel{claude}{Claude Opus 5.5}\frontierhigh
      & \taskresultsrank{9}{2} & 61.65 & 67.86 & 58.78 & \textbf{58.30}
      & \taskresultsrank{8}{2} & 58.51 & 58.71 & 58.64 & 58.18
      & \taskresultsrank{8}{2} & 62.04 & 68.21 & 59.41 & 58.49 \\
    \frontiermodel{gpt}{GPT-6 Astra}\frontierhigh
      & \taskresultsrank{9}{4} & 58.87 & 66.41 & 59.72 & 50.47
      & \taskresultsrank{8}{3} & 56.97 & 59.65 & \textbf{60.32} & 50.93
      & \taskresultsrank{8}{3} & 60.88 & 69.02 & \textbf{61.41} & 52.21 \\
    \frontiermodel{gpt}{GPT-6.1 Sol}\frontierxhigh
      & \taskresultsrank{9}{3} & 59.51 & 67.64 & 59.59 & 51.29
      & \taskresultsrank{8}{4} & 56.76 & 58.68 & 59.85 & 51.74
      & \taskresultsrank{8}{4} & 60.70 & 67.62 & 61.12 & 53.35 \\
    \frontiermodel{gpt}{GPT-6.1 Terra}\frontierxhigh
      & \taskresultsrank{9}{6} & 57.71 & 65.05 & 58.23 & 49.86
      & \taskresultsrank{8}{6} & 55.16 & 56.84 & 58.37 & 50.27
      & \taskresultsrank{8}{5} & 59.44 & 65.79 & 60.58 & 51.94 \\
    \frontiermodel{gemini}{Gemini 4 Argon}\frontiermedium
      & \taskresultsrank{9}{5} & 58.62 & 71.55 & 59.36 & 44.96
      & \taskresultsrank{8}{5} & 55.36 & 61.15 & 58.84 & 46.08
      & \taskresultsrank{8}{6} & 59.04 & 70.67 & 60.73 & 45.73 \\
    \midrule
    \taskresultsgroup{bvbseafoam}{Open-source Models}
    \frontiermodel{hunyuan}{hy4}\frontierhigh
      & \taskresultsrank{9}{9} & 51.92 & 53.00 & 52.36 & 50.39
      & \taskresultsrank{8}{8} & 51.15 & 50.02 & 53.84 & 49.60
      & \taskresultsrank{8}{8} & 52.68 & 54.03 & 53.33 & 50.67 \\
    \frontierkimimodel{Kimi K3.1 Pro}\frontierhigh
      & \taskresultsrank{9}{8} & 52.46 & 53.51 & 56.68 & 47.20
      & \tasknotapplicable & \tasknotapplicable & \tasknotapplicable & \tasknotapplicable & \tasknotapplicable
      & \tasknotapplicable & \tasknotapplicable & \tasknotapplicable & \tasknotapplicable & \tasknotapplicable \\
    \frontiermodel{deepseek}{DeepSeek-V4.1-Flash}\frontierhigh
      & \taskresultsrank{9}{7} & 54.14 & 55.59 & 58.07 & 48.76
      & \taskresultsrank{8}{7} & 52.99 & 52.31 & 58.15 & 48.50
      & \taskresultsrank{8}{7} & 54.50 & 55.64 & 58.56 & 49.29 \\
    \bottomrule
  \end{tabular}}
  \endgroup
\end{table}

\begin{figure}[tbp]
  \centering
  \includegraphics[width=\textwidth]{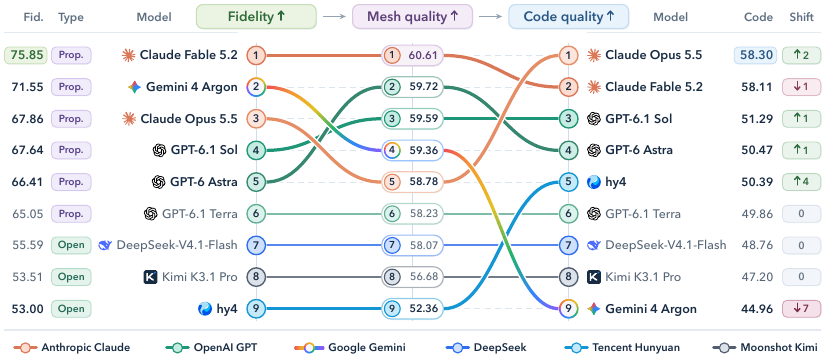}
  \caption{\textbf{Rank transitions across evaluation dimensions on MV-to-3D.}
    Rank shifts across all nine coding agents in \cref{tab:task-results}(a) as
    evaluation shifts from \emph{Fidelity} through \emph{Mesh quality} to
    \emph{Code quality} ($0$--$100$ scale; bold/tinted scores mark column
    leaders). Outer columns list access type (\emph{Prop.}\ vs.\ \emph{Open}),
    exact category scores, and net Fidelity-to-Code rank shifts
    ($\uparrow$/$\downarrow$); center capsules report Mesh ranks and scores.}
  \label{fig:rank-transition}
\end{figure}

\begin{figure}[tbp]
  \centering
  \includegraphics[width=\textwidth]{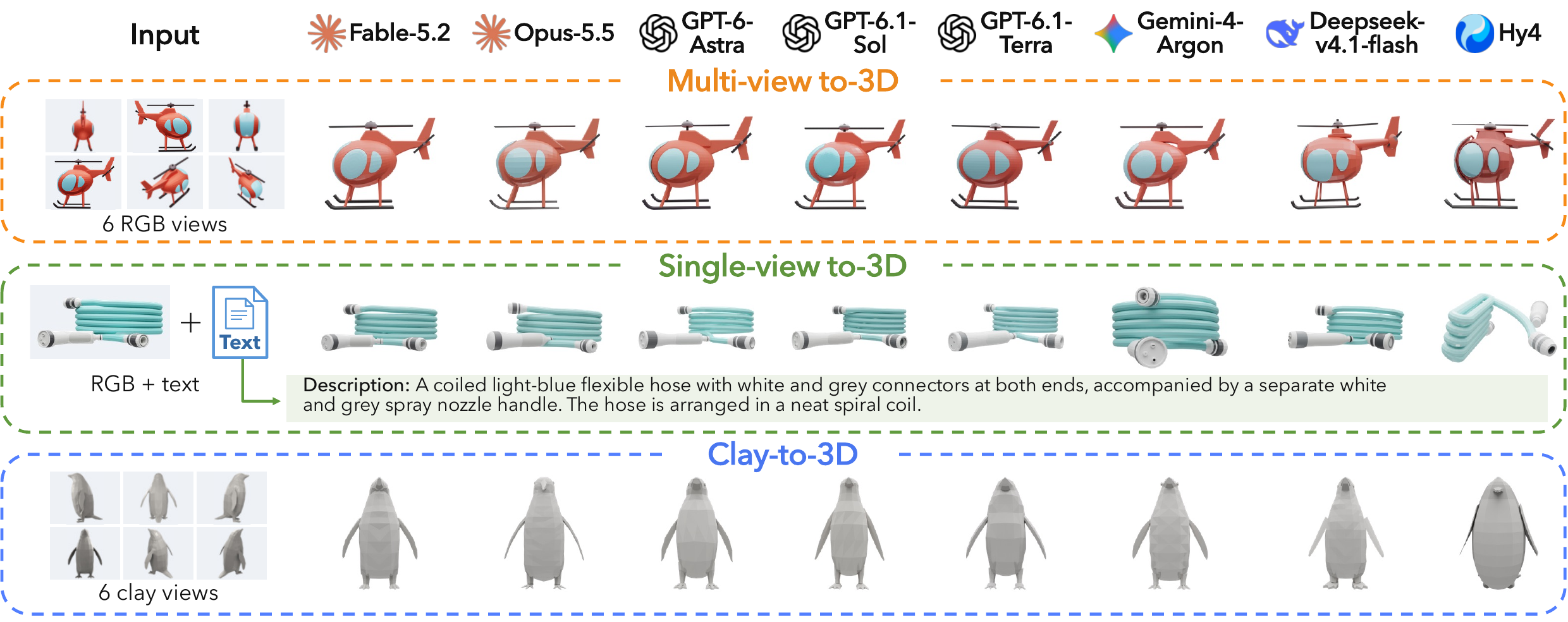}
  \caption{\textbf{Selected reconstructions across the three tasks.}
    Excerpts from \crefrange{sec:qualitative-multiview}{sec:qualitative-clay}
    show differences in repeated structures, part arrangement, and proportions.
    Inputs appear at left, followed by eight coding-agent reconstructions.}
  \label{fig:task-qualitative}
\end{figure}

\cref{tab:task-results}, \cref{fig:rank-transition}, and \cref{fig:task-qualitative} summarize quantitative results, MV-to-3D rank transitions, and qualitative reconstructions across the three tasks; \crefrange{tab:task-multiview-full}{tab:task-matcap-full} and \crefrange{sec:qualitative-multiview}{sec:qualitative-clay} provide full per-metric and qualitative comparisons.

\paragraph{Overall performance.}
Claude~Fable~5.2 leads Overall (64.86/61.25/65.58) and fidelity across all tasks, with Claude~Opus~5.5 consistently second Overall (61.65/58.51/62.04).
Fable leads multi-view mesh quality (60.61), whereas GPT-6~Astra leads single-view and clay mesh quality (60.32/61.41); Gemini~4~Argon drops to fourth in mesh quality (59.36/58.84/60.73) due to elevated inward-facing normals (2.66--3.64\%) and ranks last in code quality (44.96/46.08/45.73; \cref{fig:rank-transition}).
These results reveal a persistent open-source fidelity gap and show that accurate shape and regular meshes do not ensure sound, editable code.

\paragraph{MV-to-3D.}
Under this setting (\cref{fig:rank-transition}), Fable achieves 75.85 fidelity, ahead of Argon (71.55) and the strongest open-source model DeepSeek (55.59).
Opus narrowly leads code quality (58.30 vs.\ Fable's 58.11), rising from third in fidelity and fifth in mesh quality ($\uparrow\!2$), while GPT-6~Astra surges from fifth in fidelity to second in mesh quality (59.72) and hy4 climbs four places from ninth to fifth in code quality (50.39, $\uparrow\!4$).
However, high Build scores (0.95--0.99) coexist with low object-specific Tasks scores (0.10--0.29; \cref{tab:task-multiview-full}).
Thus, even broad visual coverage and well-organized builds do not guarantee semantic editability: agents must also encode part dependencies that preserve contacts when dimensions or joints change.

\paragraph{SV-to-3D.}
With one front RGB view and a brief description, Fable leads fidelity (65.03) and code quality (58.75).
Argon ranks second in fidelity (61.15), but Opus retains second Overall (58.51) with much stronger code quality (58.18 vs.\ 46.08).
Relative to six-view RGB, fidelity drops for every model by 2.98--10.82 points, whereas reported mesh and code quality change by at most 1.48 points (at most 0.63 among proprietary models) and 1.12 points, respectively.
Even Fable's volumetric IoU falls from 0.76 to 0.60.
This pattern is consistent with uncertainty in occluded geometry: descriptions and learned shape priors support plausible completions, but regular meshes and structured programs can still encode shapes that depart from the full 3D reference.
\cref{sec:native-3d-generation} compares coding agents with native generators and reports coverage gaps.

\paragraph{Clay-to-3D.}
With six shaded views and a brief description, Fable leads fidelity (75.07) and code quality (60.60).
All eight shared models improve Overall over multi-view RGB by 0.36--2.01 points, although fidelity changes are mixed ($-0.88$ to $+2.61$).
GPT-6~Astra gains the most fidelity and overtakes Sol in Overall (60.88 vs.\ 60.70).
Captions may retain color or texture cues, so differing text access prevents isolating the effect of shading.
The task probes a key distinction between appearance and shape: agents, especially Astra, sometimes represent details encoded only in the ground-truth texture as explicit geometry.
Clay views remove these appearance cues from the images and emphasize silhouettes, creases, and curvature; successful building therefore requires recovering the underlying geometry without inventing parts for texture-only details.

\subsection{Comparison with Native 3D Generation Models}
\label{sec:native-3d-generation}

\cref{tab:native-3d-results} compares proprietary and open-source coding
agents with TRELLIS.2~\cite{xiang2026native}, Hunyuan3D~2.1~\cite{hunyuan3d21},
and SAM~3D~\cite{sam3dteam2025sam3d3dfyimages} on single-view RGB inputs.
Coding-agent scores reproduce \cref{tab:task-results}(b);
\cref{tab:task-singleview-full} provides the per-metric breakdowns.

\begin{table}[tbp]
  \centering
  \caption{\textbf{Coding agents and native 3D generators on SV-to-3D.}
    Coding scores reproduce \cref{tab:task-results}(b): Overall averages
    Fidelity, Mesh quality, and Code quality; native Overall omits Code quality
    (``\tasknotapplicable'', inapplicable).
    Hunyuan3D~2.1 only reconstructs 3D models without texture.
    Generation failures enter
    fixed-cohort scores as zero. Conditional means make affected scores
    provisional and do not establish full-cohort rankings.}
  \label{tab:native-3d-results}
  \begingroup
  \footnotesize
  \setlength{\tabcolsep}{0pt}
  \setlength{\aboverulesep}{0pt}
  \setlength{\belowrulesep}{0pt}
  \renewcommand{\arraystretch}{1.0}
  \newcommand{\nativecomparisongroup}[2]{%
    \rowcolor{#1}[0pt][0pt]\multicolumn{5}{@{}l@{}}{%
      \strut\textcolor{bvbgroupfg}{\textit{#2}}} \\}
  \begin{tabular}{@{}>{\raggedright\arraybackslash}p{.40\linewidth}
                       *{4}{>{\centering\arraybackslash}p{.15\linewidth}}@{}}
    \toprule
    \centering\rule[-0.7ex]{0pt}{3ex}\textbf{Model \& reasoning effort}
      & \hloverall{Overall$\!\uparrow$}
      & \hlfid{Fidelity$\!\uparrow$}
      & \hlmesh{Mesh$\!\uparrow$}
      & \hlcode{Code$\!\uparrow$} \\
    \midrule
    \nativecomparisongroup{taskproprietarybg}{Proprietary Models}
    \frontiermodel{fable}{Claude Fable 5.2}\frontierhigh & 61.25 & 65.03 & 59.98 & 58.75 \\
    \frontiermodel{claude}{Claude Opus 5.5}\frontierhigh & 58.51 & 58.71 & 58.64 & 58.18 \\
    \frontiermodel{gpt}{GPT-6 Astra}\frontierhigh & 56.97 & 59.65 & 60.32 & 50.93 \\
    \frontiermodel{gpt}{GPT-6.1 Sol}\frontierxhigh & 56.76 & 58.68 & 59.85 & 51.74 \\
    \frontiermodel{gpt}{GPT-6.1 Terra}\frontierxhigh & 55.16 & 56.84 & 58.37 & 50.27 \\
    \frontiermodel{gemini}{Gemini 4 Argon}\frontiermedium & 55.36 & 61.15 & 58.84 & 46.08 \\
    \midrule
    \nativecomparisongroup{bvbseafoam}{Open-source Models}
    \frontiermodel{hunyuan}{hy4}\frontierhigh & 51.15 & 50.02 & 53.84 & 49.60 \\
    \frontiermodel{deepseek}{DeepSeek-V4.1-Flash}\frontierhigh & 52.99 & 52.31 & 58.15 & 48.50 \\
    \midrule
    \nativecomparisongroup{bvbsteel}{Native 3D Generation Models}
    \frontiermodel{microsoft}{TRELLIS.2} & 57.63 & 62.48 & 52.78 & \tasknotapplicable \\
    \frontiermodel{hunyuan}{Hunyuan3D 2.1} & 53.84 & 59.34 & 48.35 & \tasknotapplicable \\
    \frontiermodel{meta}{SAM 3D} & 52.17 & 54.68 & 49.67 & \tasknotapplicable \\
    \bottomrule
  \end{tabular}
  \endgroup
\end{table}

\paragraph{Geometric fidelity.}
Fable leads single-view fidelity (65.03), ahead of TRELLIS.2 (62.48), Hunyuan3D~2.1 (59.34), and SAM~3D (54.68).
TRELLIS.2 exceeds every other coding agent, showing that native generation remains competitive in surface reconstruction.

\paragraph{Mesh quality and evaluator coverage.}
Dense native meshes lack the authored quad loops and organized edge flow rewarded by Wiring.
Their Wiring grades (1.00--1.05 on a 1--4 scale) trail coding agents (2.86--3.00), despite higher Structure grades (2.09--2.18 vs.\ 1.78--1.91; \cref{tab:task-singleview-full}).
Thus, coding does not lead every mesh metric.
These conditional means do not establish full-cohort rankings; native Overall also omits code quality.

\paragraph{Procedural structure and editability.}
Native meshes lack part hierarchies, joint origins, and adjustable parameters.
Coding agents provide editable programs and, with multi-view or clay observations (\cref{tab:task-results}(a,c)), achieve 53.00--75.85 fidelity and 44.96--60.60 code quality while preserving quad-dominant topology.
These settings provide more visual evidence than the single-view native baselines.
\cref{fig:harness-native-3d-comparison} visualizes selected outputs of
\ourmethod-Harness with GPT-6.1~Sol alongside TRELLIS.2 and SAM~3D,
with the differing input settings stated in the caption.

\subsection{Insights and Discussions}
\label{sec:exp-insights}

\subsubsection{Decoupling of Fidelity, Mesh Topology, and Code Editability}
\label{sec:insight-decoupling}

\cref{fig:rank-transition} highlights sharp rank reversals across dimensions: Gemini~4~Argon ranks second in multi-view fidelity, fourth in mesh quality (pulled down by 3.64\% inward-facing normals despite leading topology and component-count agreement), and last in code quality ($\downarrow\!7$ overall), as hard-coded coordinates and coupled part logic break contacts under parameter perturbations.
Conversely, Claude~Opus~5.5 drops from third in fidelity to fifth in mesh quality before overtaking Claude~Fable~5.2 in code quality ($\uparrow\!2$), while hy4 climbs from last in fidelity and mesh quality to fifth in code quality ($\uparrow\!4$), approaching Astra and exceeding Argon (\cref{tab:task-results}).
Rendered similarity or Chamfer distance alone misses these~differences.

\subsubsection{Common Failure Mode Findings}
\label{sec:insight-failure-modes}

\begin{figure}[tbp]
  \centering
  \includegraphics[width=\textwidth]{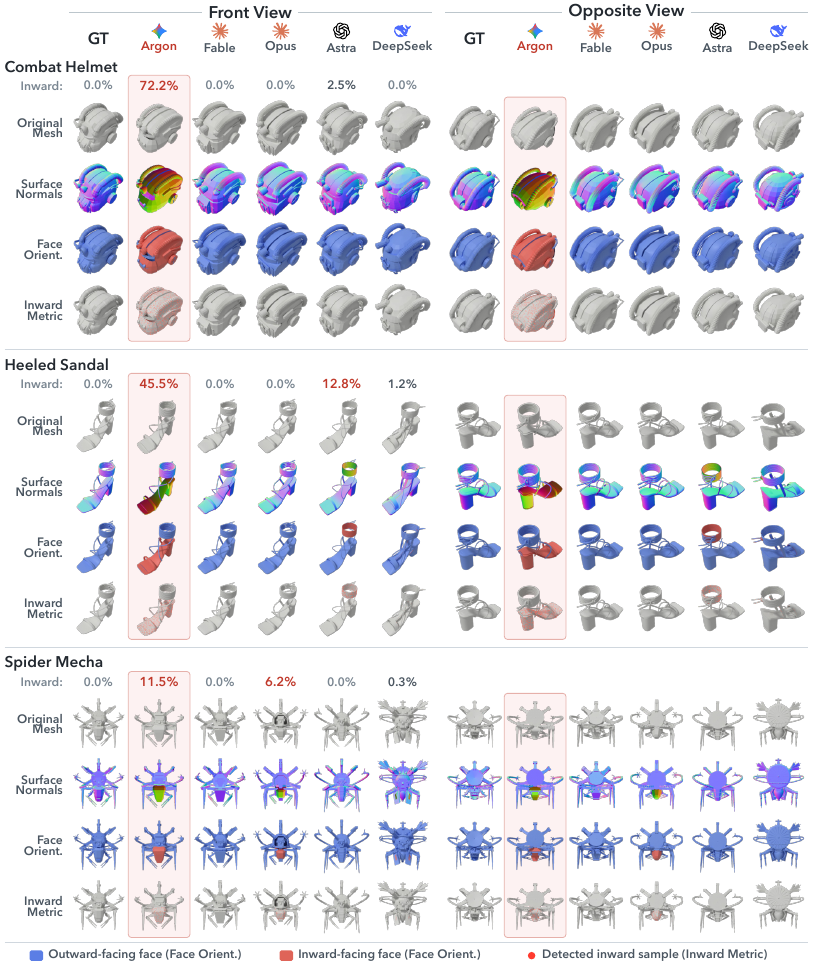}
  \caption{\textbf{Inverted face normals in Gemini~4~Argon on MV-to-3D.}
    Front and opposite views across GT and five coding agents (Argon in red), showing clay meshes, surface normals, face orientation (blue/red: outward/inward), and detected inward samples (red dots).}
  \label{fig:inward-normals}
\end{figure}

\begin{figure}[tbp]
  \centering
  \includegraphics[width=0.96\textwidth]{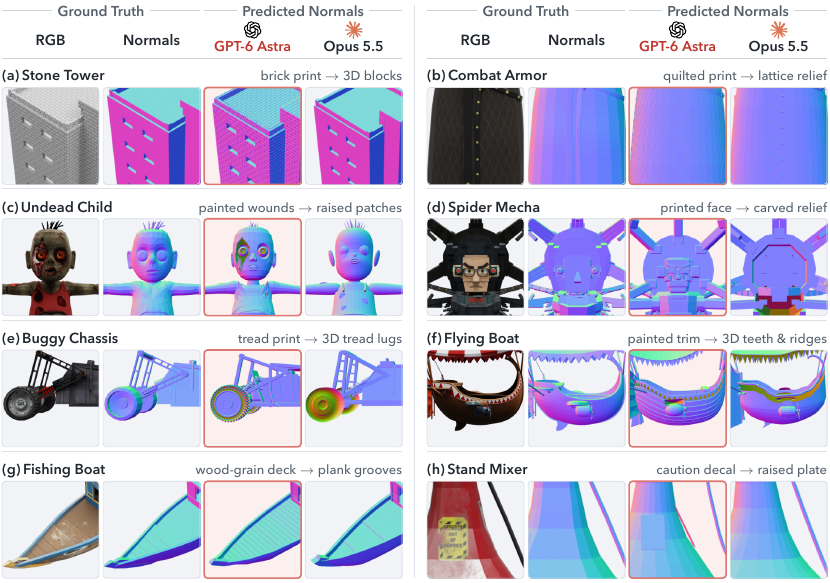}
  \caption{\textbf{Texture-as-geometry artifacts in GPT-6~Astra on MV-to-3D.}
    Zoomed crops (a--h) of GT RGB, GT normals, and predicted normals show \mbox{GPT-6}~Astra (red) turning 2D textures (\eg, bricks, fabric prints, decals, wood grain) into 3D relief, unlike Claude~Opus~5.5.}
  \label{fig:texture-as-geometry}
\end{figure}

\begin{figure}[tbp]
  \centering
  \includegraphics[width=0.96\textwidth]{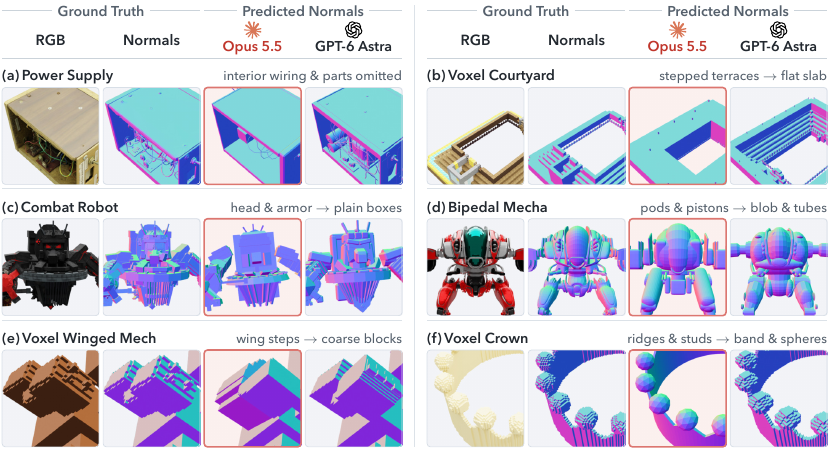}
  \caption{\textbf{Over-coarse geometric abstraction in Claude~Opus~5.5 on MV-to-3D.}
    Zoomed crops (a--f) of GT RGB, GT normals, and predicted normals show Claude~Opus~5.5 (red) omitting interior parts, mechanical linkages, and stepped detail that \mbox{GPT-6}~Astra retains.}
  \label{fig:over-coarse}
\end{figure}

Joint inspection of our geometric, topological, and orientation metrics exposes distinct failure modes across leading proprietary model families (\crefrange{fig:inward-normals}{fig:over-coarse}).

\paragraph{Inverted face normals in Gemini~4~Argon.}
Our Inward metric (\cref{sec:evaluation-metrics}) reveals that Gemini~4~Argon frequently emits meshes with inverted face winding, averaging 3.64\%, 3.33\%, and 2.66\% inward-facing normals on MV-, SV-, and Clay-to-3D---over $6\times$ Claude~Fable~5.2 (0.59\% on MV-to-3D) and $3\times$ \mbox{GPT-6}~Astra (1.15\%; \cref{tab:task-multiview-full}).
On MV-to-3D, 13.0\% of Argon's outputs exceed 5\% inward surface and 6.2\% exceed 20\% (vs.\ 2.2\% and 1.1\% for Fable), worsening from 2.47\% on Easy to 4.48\% on Hard assets.
Invisible to double-sided rendering and unsigned $\mathrm{NC}$, inverted winding breaks back-face culling, shading, and engine import: in \cref{fig:inward-normals}, Argon's plausible clay meshes invert 72.2\% of the combat helmet, 45.5\% of the heeled sandal, and 11.5\% of the spider mecha's central hull (vs.\ 0.0\% for Fable).

\paragraph{Reconstructing 2D textures as 3D geometry in GPT-6~Astra.}
\mbox{GPT-6}~Astra often conflates 2D albedo patterns with 3D relief, modeling painted or printed textures as explicit geometry.
On MV-to-3D, this inflates Astra's mean welded part count to 764.8 per asset---nearly double Fable (430.6) and Opus (431.2)---pushing $\Delta\mathrm{CC}$ to 566.8 vs.\ 480.6 and 448.8 (\cref{tab:task-multiview-full}).
While regular extruded arrays raise 2D similarity ($\mathrm{SigLIP}$ $0.94$ vs.\ $0.93$ for Opus) and $\mathrm{Structure}$ ($1.89$ vs.\ $1.82$), spurious reliefs degrade true 3D surfaces, lowering MV-to-3D Fidelity ($66.41$ vs.\ $67.86$) and $\mathrm{VIOU}$ ($0.62$ vs.\ $0.65$; \cref{tab:task-results}).
Removing RGB textures in Clay-to-3D cuts Astra's $\Delta\mathrm{CC}$ by 31.8\% (to $386.5$; \cref{tab:task-matcap-full}) and boosts Fidelity by $+2.61$ points to $69.02$---the largest gain of any model---surpassing Opus ($68.21$) and Sol ($67.62$).
\cref{fig:texture-as-geometry} shows Astra turning brick prints, quilted fabric, decals, tyre treads, and wood grain into 3D blocks ($\Delta\mathrm{CC}=5{,}614$ vs.\ $605$; a), lattice ridges ($\Delta\mathrm{CC}=1{,}845$ vs.\ $55$; b), patches, lugs, grooves, and plates (c--h).

\paragraph{Over-coarse geometric abstraction in Claude~Opus~5.5.}
Conversely, Claude~Opus~5.5 favors compact primitive abstractions with the fewest tokens across tasks (3.5M--5.2M/asset vs.\ 5.8M--7.8M for Astra and 4.4M--7.5M for Fable).
This parsimony yields leading $\mathrm{Wiring}$ ($3.03$/$3.00$ on MV/SV-to-3D) and MV-to-3D Code quality ($58.30$; \cref{tab:task-results,tab:task-multiview-full}), but frequently omits internal sub-assemblies, mechanical linkages, and stepped detail.
Opus thus records the lowest proprietary $\mathrm{Structure}$ grade across all tasks ($1.82$ vs.\ $1.88$--$1.91$ for Astra; \crefrange{tab:task-multiview-full}{tab:task-matcap-full}), trails Fable by 6.32--7.99 Fidelity points (\eg, MV-to-3D $F@0.01$ $0.76$ vs.\ $0.88$), and lags Astra on Mecha \& Robots Mesh quality ($59.18$ vs.\ $62.99$; \cref{tab:category-multiview}).
In \cref{fig:over-coarse}, Opus drops interior electronics (a), flattens a stepped courtyard into a slab (Fidelity $46.00$ vs.\ $68.39$; b), simplifies mecha armor and pistons into boxes and cylinders (c,d), and coarsens voxel steps and crown studs into blocks and spheres (e,f).

\subsubsection{Sensitivity to Visual Modalities and Viewpoints}
\label{sec:insight-modalities}

Six-view RGB gains 6.76--9.15 Fidelity points over one view for Astra, Sol, and Opus, consistent with reduced occlusion ambiguity.
Single-view runs retain comparable conditional mesh quality with fewer tokens (3.5M--6.2M vs.\ 4.2M--8.0M).
Clay improves Sol/Opus code quality, but text descriptions confound the shading effect.

\subsubsection{Generation Effort and Cost--Quality Trade-offs}
\label{sec:insight-cost}

\begin{figure}[tbp]
  \centering
  \includegraphics[width=\textwidth]{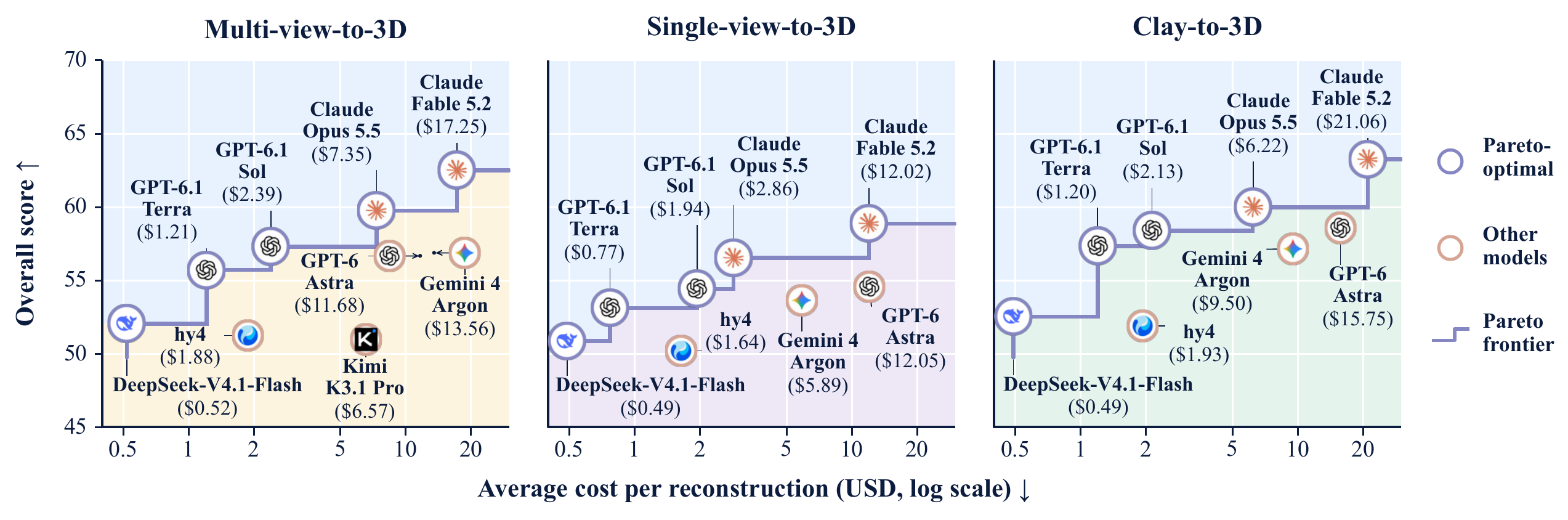}
  \caption{\textbf{Cost--quality trade-offs on \ourbench.}
    Overall (mean of Fidelity, Mesh quality, and Code quality) versus mean
    reconstruction cost (USD, log scale) for coding models in
    \cref{tab:task-results}.
    Purple steps show empirical Pareto frontiers; peach outlines mark dominated
    models. Dots locate points linked to offset badges.
    Only models with both metrics are shown; confidence intervals are unavailable.
    Evaluator gaps require conditional means, making affected scores and
    frontiers provisional.}
  \label{fig:cost-efficiency}
\end{figure}

Sol and Opus lie on every task's empirical Pareto frontier (\cref{fig:cost-efficiency}).
Sol uses more tokens than Astra (6.2M--8.0M vs.\ 5.8M--7.8M), yet achieves similar or higher Overall at 4.9$\times$--7.4$\times$ lower cost.
Opus uses the fewest tokens (3.5M--5.2M), ranks second Overall, and costs 24\%--63\% of Astra.
hy4 needs 24.5M tokens per multi-view asset for 51.92 Overall, motivating our harness's efficiency components.

\section{Evaluating \ourmethod-Harness}
\label{sec:exp-harness}
\label{sec:full-harness-results}
\suppressfloats[t]

We evaluate \ourmethod-Harness against competing agentic 3D-code harnesses and matched native agents on the six-view benchmark, followed by component ablations on a 12-asset validation subset. Additional qualitative galleries and step-by-step execution walkthroughs appear in \crefrange{sec:harness-gallery}{sec:harness-step-visualization}.

\subsection{Experimental Setup}
\label{sec:harness-eval-setup}

We compare \ourmethod-Harness against three competing agentic 3D-code harnesses---3DCodeVerse~\cite{gao20263dcodeverse}, Procedura~\cite{lin2026procedura}, and Articraft~\cite{zhou2026articraft}---and matched native agents (\eg, Claude Code and Codex).
All systems receive six uncalibrated RGB views; native agents use \emph{brief task instructions}, while harnesses supply their own workflows.
As reported in \cref{tab:harness}, the evaluation metrics match \cref{sec:exp-frontier} except code quality, which is not evaluated here.
\cref{tab:harness-full} expands \cref{tab:harness} into per-metric results alongside mean per-asset cost and tokens.
Ablations use a 12-asset validation subset to control API costs (\cref{tab:harness-ablation}).

\subsection{Main Comparison}
\label{sec:harness-main-comparison}

\ifdefined\harnessstandalone
\else
\begin{table}[tbp]
  \centering
  \caption{\textbf{Agentic harness comparisons on MV-to-3D.}
    Quality-score superscripts show paired point changes from the native agent,
    with gains in \textcolor{frontierhighfg}{green} and losses in \textcolor{tasktablemeshtext}{red}.
    Ranks order Overall (mean of Fidelity and Mesh) within each backend,
    highest first; bold marks the best quality scores and rank 1.
    See \cref{tab:harness-full} for protocol and full results.}
  \label{tab:harness}
\fi
  \begingroup
  \tasktablesetup
  \def\taskrankcount{5}
  \footnotesize
  \setlength{\tabcolsep}{2pt}
  \setlength{\aboverulesep}{0pt}
  \setlength{\belowrulesep}{0pt}
  \renewcommand{\arraystretch}{1.05}
  \newcommand{\harnessscore}[2]{%
    \begingroup
    \ifdim#2pt>0pt
      \def\harnesschangecolor{frontierhighfg}%
    \else\ifdim#2pt<0pt
      \def\harnesschangecolor{tasktablemeshtext}%
    \else
      \def\harnesschangecolor{gray}%
    \fi\fi
    \mbox{#1\textsuperscript{\textcolor{\harnesschangecolor}{\ensuremath{#2}}}}%
    \endgroup
  }
  \newcommand{\harnessgroup}[2]{%
    \rowcolor{#1}[0pt][0pt]%
    \multicolumn{7}{@{}l@{}}{\strut\textcolor{bvbgroupfg}{\textit{#2}}} \\
  }
  \resizebox{\linewidth}{!}{%
  \begin{tabular}{@{}lc*{5}{c}@{}}
    \toprule
    \rule[-0.8ex]{0pt}{2.9ex}\textbf{Agent / harness}
    & \taskheadcell{taskranktext}{Rank}
    & \taskheadcell{taskefficiency}{Cost (\$)$\!\downarrow$}
    & \taskheadcell{taskefficiency}{Avg.\ tokens$\!\downarrow$}
    & \taskheadcell{taskoverall}{Overall$\!\uparrow$}
    & \taskheadcell{taskfidelity}{Fidelity$\!\uparrow$}
    & \multicolumn{1}{c@{}}{%
        \textcolor{tasktablemeshtext}{\textbf{Mesh quality$\!\uparrow$}}} \\
    \midrule
    \harnessgroup{black!6}{\frontiermodel{gpt}{GPT-6.1 Sol}\frontierxhigh}
    Native (Codex)
      & \taskrankcell{2} & 0.59 & 0.86M & 57.44 & 56.88 & 58.00 \\
    3DCodeVerse~\cite{gao20263dcodeverse}
      & \taskrankcell{3} & 1.88 & 3.08M
      & \harnessscore{54.99}{-2.45} & \harnessscore{58.20}{+1.33} & \harnessscore{51.77}{-6.23} \\
    Procedura~\cite{lin2026procedura}
      & \taskrankcell{4} & 11.89 & 4.39M
      & \harnessscore{51.64}{-5.80} & \harnessscore{53.76}{-3.11} & \harnessscore{49.51}{-8.48} \\
    Articraft~\cite{zhou2026articraft}
      & \taskrankcell{5} & 1.96 & 0.65M
      & \harnessscore{50.99}{-6.44} & \harnessscore{56.16}{-0.71} & \harnessscore{45.82}{-12.17} \\
    \midrule
    \textbf{\ourmethod-Harness}
      & \textbf{\taskrankcell{1}} & 1.66 & 0.50M
      & \harnessscore{\textbf{60.94}}{+3.51} & \harnessscore{\textbf{59.74}}{+2.87} & \harnessscore{\textbf{62.14}}{+4.15} \\
    \midrule
    \harnessgroup{bvbpeach}{\frontiermodel{claude}{Claude Opus 5.5}\frontierhigh}
    Native (Claude Code)
      & \taskrankcell{2} & 0.92 & 0.75M & 60.53 & 59.79 & 61.26 \\
    3DCodeVerse~\cite{gao20263dcodeverse}
      & \taskrankcell{3} & 7.38 & 8.85M
      & \harnessscore{59.64}{-0.89} & \harnessscore{59.53}{-0.26} & \harnessscore{59.75}{-1.51} \\
    Procedura~\cite{lin2026procedura}
      & \taskrankcell{4} & 11.66 & 2.10M
      & \harnessscore{57.51}{-3.03} & \harnessscore{58.44}{-1.36} & \harnessscore{56.57}{-4.69} \\
    Articraft~\cite{zhou2026articraft}
      & \taskrankcell{5} & 1.65 & 0.28M
      & \harnessscore{53.20}{-7.33} & \harnessscore{56.99}{-2.80} & \harnessscore{49.40}{-11.86} \\
    \midrule
    \textbf{\ourmethod-Harness}
      & \textbf{\taskrankcell{1}} & 1.97 & 0.27M
      & \harnessscore{\textbf{61.97}}{+1.44} & \harnessscore{\textbf{61.12}}{+1.32} & \harnessscore{\textbf{62.82}}{+1.56} \\
    \bottomrule
  \end{tabular}}
  \endgroup
\ifdefined\harnessstandalone
\else
\end{table}
\fi

\begin{figure}[tbp]
  \centering
  \includegraphics[width=0.9\textwidth]{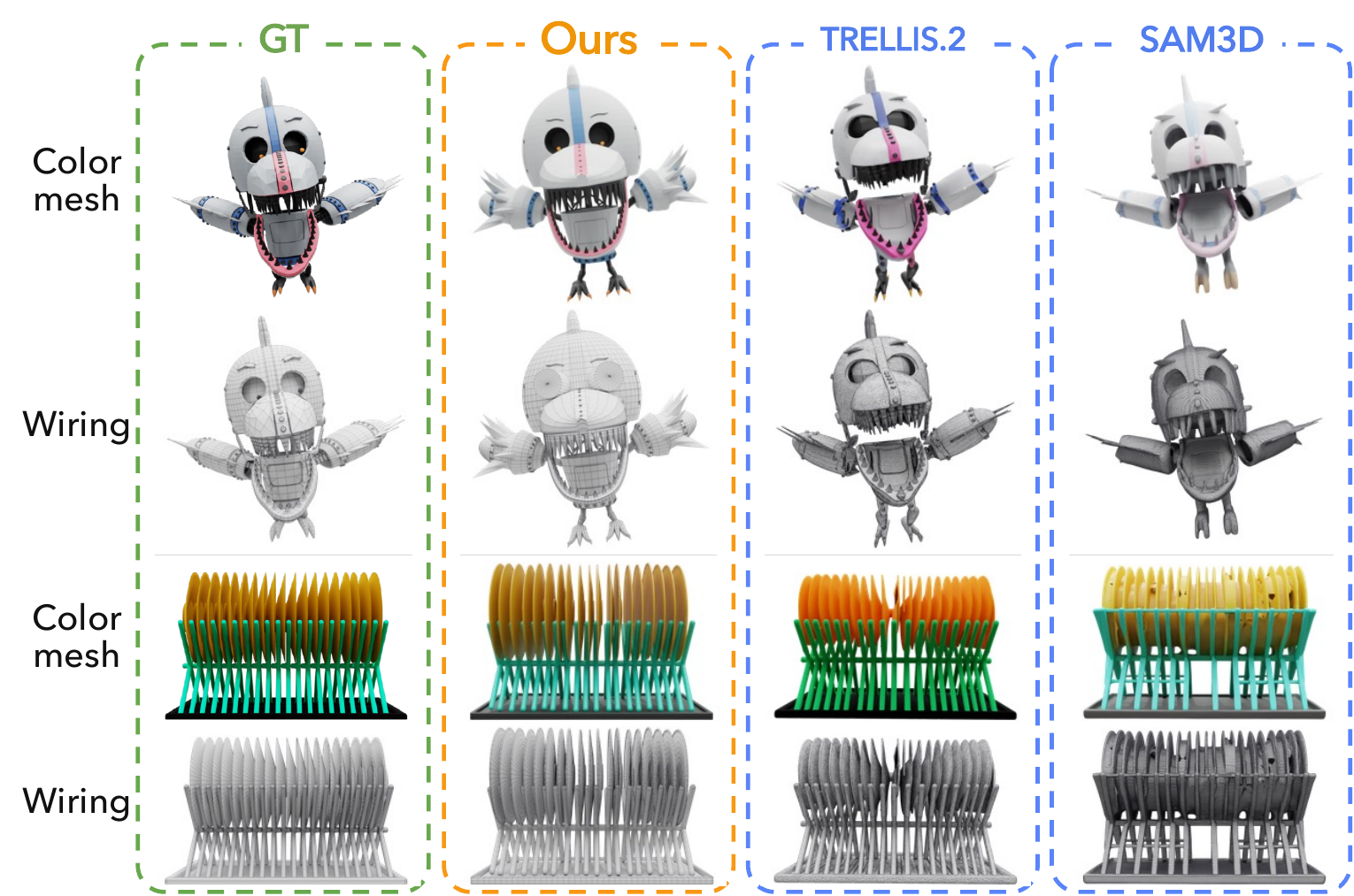}
  \caption{\textbf{Our harness versus native 3D generation.}
    Color meshes and wiring for the mecha and plate rack.
    Ours: GPT-6.1~Sol with six RGB views; native generators: one RGB view.
    See \cref{sec:native-3d-generation} for single-view benchmark results.}
  \label{fig:harness-native-3d-comparison}
\end{figure}

Native agents outperform baseline ports by 1.51--12.17 Mesh points; 3DCodeVerse on Sol gains 1.33 Fidelity but loses 6.23 Mesh points.
\ourmethod-Harness improves Fidelity/Mesh over native by 2.87/4.15 points on Sol and 1.32/1.56 on Opus; all four paired bootstrap 95\% intervals exclude zero, and Opus additionally cuts inward-facing normals from 2.54\% to 0.61\% ($-1.94$\,pp).
Tokens fall by 42\%/64\%, yet API cost rises to 2.8$\times$/2.1$\times$ native through more output and less cache reuse; fitting adds runtime.
\cref{fig:harness-native-3d-comparison} shows cleaner wiring and separate plates, with six views for ours versus one for native generators; \crefrange{sec:harness-gallery}{sec:harness-step-visualization} provide further comparisons and step-by-step trajectories.
The main gains are volumetric/silhouette agreement, Wiring, and normal orientation, with lower SigLIP and no clear Structure improvement (\cref{tab:harness-full}).
The harness thus improves geometry and polygon quality together, while appearance and structural health remain limitations.
Fewer tokens do not guarantee lower cost or runtime.

\begin{table}[!htbp]
  \centering
  \caption{\textbf{Per-metric harness results on MV-to-3D.}
    Per-asset cost and tokens include retries. Fidelity and Mesh scores count
    failed builds as zero. Component metrics average available measurements.}
  \label{tab:harness-full}
  \fullresultstable{17}{@{}l*{2}{c}*{8}{c}*{6}{c}@{}}{%
    & \multicolumn{2}{c}{\hleff{Efficiency}}
    & \multicolumn{8}{c}{\hlfid{Fidelity}}
    & \multicolumn{6}{c@{}}{\hlmesh{Mesh quality}} \\
    \cmidrule(lr){2-3}\cmidrule(lr){4-11}\cmidrule(l){12-17}
    \textbf{Agent / harness}
      & \taskfullmetric{Cost (\$)}{\downarrow} & \taskfullmetric{Tokens (M)}{\downarrow}
      & \taskfullmetric{\textbf{Score}}{\uparrow} & \taskfullfidelityheads
      & \taskfullmetric{\textbf{Score}}{\uparrow} & \taskfullmeshheads \\
    \midrule
    \taskfullgroup{black!6}{\frontiermodel{gpt}{GPT-6.1 Sol}\frontierxhigh}
    Native (Codex)
      & \textbf{0.59} & 0.86
      & 56.88 & 0.02 & 0.58 & 0.13 & 0.49 & 0.69 & 0.67 & \textbf{0.92}
      & 58.00 & 0.80 & 673.3 & 2.65 & 1.95 & 0.011 \\
    3DCodeVerse~\cite{gao20263dcodeverse}
      & 1.88 & 3.08
      & 58.20 & 0.02 & 0.60 & 0.13 & 0.51 & 0.71 & 0.68 & \textbf{0.92}
      & 51.77 & 0.70 & 575.8 & 1.69 & 1.96 & 0.005 \\
    Procedura~\cite{lin2026procedura}
      & 11.89 & 4.39
      & 53.76 & 0.02 & 0.64 & 0.12 & 0.54 & 0.72 & \textbf{0.69} & 0.91
      & 49.51 & 0.63 & 803.2 & 2.09 & 2.01 & 0.006 \\
    Articraft~\cite{zhou2026articraft}
      & 1.96 & 0.65
      & 56.16 & 0.02 & 0.59 & 0.13 & 0.49 & 0.70 & 0.67 & 0.91
      & 45.82 & 0.76 & 556.6 & 1.07 & 1.93 & 0.048 \\
    \midrule
    \textbf{\ourmethod-Harness}
      & 1.66 & 0.50
      & 59.74 & 0.02 & 0.63 & 0.12 & 0.54 & 0.73 & \textbf{0.69} & 0.91
      & 62.14 & \textbf{0.89} & 488.0 & 3.02 & 1.94 & 0.011 \\
    \midrule
    \taskfullgroup{bvbcream}{\frontiermodel{claude}{Claude Opus 5.5}\frontierhigh}
    Native (Claude Code)
      & 0.92 & 0.75
      & 59.79 & 0.02 & 0.63 & 0.12 & 0.54 & 0.72 & 0.68 & \textbf{0.92}
      & 61.26 & 0.84 & 532.8 & 2.96 & 1.93 & 0.025 \\
    3DCodeVerse~\cite{gao20263dcodeverse}
      & 7.38 & 8.85
      & 59.53 & 0.02 & 0.62 & 0.12 & 0.54 & 0.73 & 0.68 & \textbf{0.92}
      & 59.75 & 0.83 & 524.6 & 2.54 & 1.96 & \textbf{0.002} \\
    Procedura~\cite{lin2026procedura}
      & 11.66 & 2.10
      & 58.44 & 0.02 & 0.62 & 0.12 & 0.53 & 0.71 & 0.67 & 0.91
      & 56.57 & 0.69 & 854.4 & 2.30 & \textbf{2.04} & 0.003 \\
    Articraft~\cite{zhou2026articraft}
      & 1.65 & 0.28
      & 56.99 & 0.02 & 0.60 & 0.13 & 0.52 & 0.70 & 0.67 & 0.90
      & 49.40 & 0.79 & 530.3 & 1.55 & 1.88 & 0.051 \\
    \midrule
    \textbf{\ourmethod-Harness}
      & 1.97 & \textbf{0.27}
      & \textbf{61.12} & \textbf{0.01} & \textbf{0.65} & \textbf{0.11} & \textbf{0.57} & \textbf{0.75} & \textbf{0.69} & 0.91
      & \textbf{62.82} & 0.87 & \textbf{446.8} & \textbf{3.04} & 1.93 & 0.006 \\
  }
\end{table}

\subsection{Ablation Studies}
\label{sec:harness-ablations}

\begin{table}[htbp]
  \centering
  \captionsetup{position=top}
  \caption{\textbf{Ablations of the five harness components.}
    Paired Fidelity (Fid.) and Mesh changes (with minus without)
    on 12 validation assets.
    Component~5 (skill memory, S1) is optional and was not enabled for Opus~5.5 (denoted by~--).
    \textcolor{frontierhighfg}{Green} indicates score gains;
    \textcolor{tasktablemeshtext}{red} indicates score decreases.}
  \label{tab:harness-ablation}
  \begingroup
  \tasktablesetup
  \renewcommand{\arraystretch}{1.12}
  \newcommand{\ablheading}[1]{\begin{tabular}{@{}c@{}}#1\end{tabular}}
  \newcommand{\ablvalue}[1]{%
    \begingroup
    \ifdim#1pt>0pt
      \def\ablvaluecolor{frontierhighfg}%
    \else\ifdim#1pt<0pt
      \def\ablvaluecolor{tasktablemeshtext}%
    \else
      \def\ablvaluecolor{gray}%
    \fi\fi
    \textcolor{\ablvaluecolor}{\ensuremath{#1}}%
    \endgroup
  }
  \begin{tabular*}{\linewidth}{@{}l@{\extracolsep{\fill}}l*{5}{c}@{}}
    \toprule
    \textbf{Model} & \textbf{Metric}
      & \ablheading{1. Silhouette\\camera\\calibration}
      & \ablheading{2. Layered\\part-tree\\drafting}
      & \ablheading{3. Coordinate-\\descent\\parameter fitting}
      & \ablheading{4. Polygon-\\score-guided\\mesh repair}
      & \ablheading{5. Experience-\\distilled skill\\memory (S1)} \\
    \midrule
    \multirow{2}{*}{\frontiermodel{claude}{Opus 5.5}}
      & \textcolor{taskcode}{\textbf{$\Delta$Fid.}}
      & \ablvalue{+0.19} & \ablvalue{-0.43} & \ablvalue{+0.91} & \ablvalue{+0.05} & -- \\
      & \textcolor{taskmesh}{\textbf{$\Delta$Mesh}}
      & \ablvalue{+0.96} & \ablvalue{+0.05} & \ablvalue{-0.07} & \ablvalue{+1.37} & -- \\
    \midrule
    \multirow{2}{*}{\frontiermodel{gpt}{GPT-6.1 Sol}}
      & \textcolor{taskcode}{\textbf{$\Delta$Fid.}}
      & \ablvalue{+1.22} & \ablvalue{+0.12} & \ablvalue{+0.41} & \ablvalue{-0.06} & \ablvalue{+0.58} \\
      & \textcolor{taskmesh}{\textbf{$\Delta$Mesh}}
      & \ablvalue{+0.96} & \ablvalue{-0.41} & \ablvalue{-0.74} & \ablvalue{+0.51} & \ablvalue{-1.40} \\
    \bottomrule
  \end{tabular*}
  \endgroup
\end{table}

In \cref{tab:harness-ablation}, calibration gains on Opus are small and uncertain; layered drafting cuts cost by 23\% (\$2.00 to \$1.54) with little score change across fresh runs.
Fitting adds 0.91/0.41 Fidelity points (Opus/Sol) without model calls, though on Sol it lowers Mesh by $-0.74$ (95\% CI $[-1.4, -0.2]$) via a $+0.25$\,pp increase in inward normals; repair adds 1.37/0.51 Mesh points with nearly unchanged Fidelity.
On Sol, \texttt{S1} adds 0.58 Fidelity points and lowers Mesh by $-1.40$ (95\% CI $[-4.6, +1.7]$, crossing zero, driven by $+1.24$\,pp inward normals), while reducing repairs from 0.9 to 0.2 per asset, lowering cost from \$2.02 to \$1.42, and cutting runtime by 21\%.
Among positive score gains, only the Opus repair gain (95\% CI $[+0.3, +3.0]$) excludes zero.
The results suggest complementary roles: fitting refines shape, repair improves polygon quality, and layered drafting and skill memory chiefly improve efficiency.

\section{Additional Results and Visualization}
\label{sec:additional-visualization}

This section provides full per-metric, category-wise, and difficulty-wise benchmark breakdowns (\crefrange{sec:full-results}{sec:difficulty-results}), followed by qualitative comparisons across frontier models, native 3D generators, and agentic harnesses, as well as step-by-step \ourmethod-Harness execution walkthroughs (\crefrange{sec:reconstruction-comparisons}{sec:harness-step-visualization}).

\subsection{Full Per-Metric Reconstruction Results}
\label{sec:full-results}
\label{sec:additional-experimental-results}

\crefrange{tab:task-multiview-full}{tab:task-matcap-full} expand
\cref{tab:task-results} into per-metric results for MV-to-3D,
SV-to-3D, and Clay-to-3D, respectively, using the metrics in
\cref{sec:evaluation-metrics}.
\cref{tab:task-singleview-full} also includes the native 3D generators
discussed in \cref{sec:native-3d-generation}. Scores by object category
and subject difficulty appear in \cref{sec:category-results,sec:difficulty-results}.

\begin{table}[!htbp]
  \centering
  \caption{\textbf{Full MV-to-3D results on \ourbench.}
    Full results for \cref{tab:task-results}(a): each column is one
    metric of the fidelity, mesh-quality, or code-quality group
    (\cref{sec:evaluation-metrics}), and arrows indicate preferred
    directions. Bold marks the best value in each column, including ties at the
    precision shown. CD, HD, and Inward use three decimal places (CD and HD in
    normalized reference units; Inward as the inward-facing fraction),
    $\Delta$CC uses one decimal place, and other metrics use two; Wiring,
    Structure, and Judge are grades on the scales 1--4, 1--3, and 1--10.
    Green badges show reasoning levels.
    Each metric is averaged over assets with measurements for all compared methods.}
  \label{tab:task-multiview-full}
  \taskfullresults{%
    \taskfullgroup{taskproprietarybg}{Proprietary Models}
    \frontiermodel{fable}{Claude Fable 5.2}\frontierhigh
      & \textbf{0.007} & \textbf{0.88} & \textbf{0.070} & \textbf{0.76} & \textbf{0.89} & \textbf{0.77} & \textbf{0.95}
      & 0.83 & 448.8 & 2.97 & 1.83 & \textbf{0.006}
      & \textbf{0.73} & \textbf{0.99} & \textbf{0.85} & 0.24 & \textbf{5.27} \\
    \frontiermodel{claude}{Claude Opus 5.5}\frontierhigh
      & 0.011 & 0.76 & 0.087 & 0.65 & 0.81 & 0.73 & 0.93
      & 0.83 & 480.6 & \textbf{3.03} & 1.82 & 0.029
      & 0.68 & 0.98 & \textbf{0.85} & \textbf{0.29} & 5.18 \\
    \frontiermodel{gpt}{GPT-6 Astra}\frontierhigh
      & 0.012 & 0.73 & 0.095 & 0.62 & 0.79 & 0.72 & 0.94
      & 0.81 & 566.8 & 2.93 & \textbf{1.89} & 0.012
      & 0.61 & \textbf{0.99} & 0.79 & 0.15 & 4.66 \\
    \frontiermodel{gpt}{GPT-6.1 Sol}\frontierxhigh
      & 0.011 & 0.75 & 0.091 & 0.63 & 0.80 & 0.73 & 0.94
      & 0.81 & 589.4 & 2.91 & \textbf{1.89} & 0.013
      & 0.63 & 0.98 & 0.81 & 0.15 & 4.69 \\
    \frontiermodel{gpt}{GPT-6.1 Terra}\frontierxhigh
      & 0.013 & 0.70 & 0.096 & 0.60 & 0.78 & 0.71 & 0.94
      & 0.81 & 599.8 & 2.95 & 1.85 & 0.018
      & 0.62 & 0.98 & 0.79 & 0.13 & 4.59 \\
    \frontiermodel{gemini}{Gemini 4 Argon}\frontiermedium
      & 0.009 & 0.83 & 0.078 & 0.71 & 0.86 & 0.75 & 0.92
      & \textbf{0.84} & \textbf{389.6} & 3.00 & 1.84 & 0.036
      & 0.50 & 0.96 & 0.77 & 0.10 & 4.23 \\
    \midrule
    \taskfullgroup{bvbseafoam}{Open-source Models}
    \frontiermodel{hunyuan}{hy4}\frontierhigh
      & 0.021 & 0.54 & 0.151 & 0.46 & 0.68 & 0.65 & 0.88
      & 0.82 & 535.8 & 3.01 & 1.77 & 0.108
      & 0.62 & 0.95 & 0.77 & 0.17 & 4.64 \\
    \frontierkimimodel{Kimi K3.1 Pro}\frontierhigh
      & 0.020 & 0.54 & 0.147 & 0.46 & 0.68 & 0.65 & 0.89
      & 0.81 & 559.2 & 2.95 & 1.87 & 0.042
      & 0.56 & 0.95 & 0.74 & 0.11 & 4.67 \\
    \frontiermodel{deepseek}{DeepSeek-V4.1-Flash}\frontierhigh
      & 0.019 & 0.58 & 0.140 & 0.50 & 0.70 & 0.66 & 0.89
      & 0.82 & 531.1 & 2.87 & 1.87 & 0.022
      & 0.53 & 0.96 & 0.78 & 0.17 & 4.54 \\
  }
\end{table}

\begin{table}[!htbp]
  \centering
  \caption{\textbf{Full SV-to-3D results on \ourbench.}
    Full results for \cref{tab:task-results}(b) and \cref{tab:native-3d-results}.
    Native 3D generation models output meshes directly; ``\tasknotapplicable'' marks metrics that
    do not apply. Hunyuan3D~2.1 only reconstructs 3D models without texture.
    Columns and notation follow
    \cref{tab:task-multiview-full}.}
  \label{tab:task-singleview-full}
  \taskfullresults{%
    \taskfullgroup{taskproprietarybg}{Proprietary Models}
    \frontiermodel{fable}{Claude Fable 5.2}\frontierhigh
      & \textbf{0.014} & \textbf{0.69} & \textbf{0.113} & \textbf{0.60} & \textbf{0.77} & 0.71 & \textbf{0.95}
      & 0.83 & \textbf{412.7} & 2.95 & 1.84 & 0.007
      & \textbf{0.73} & \textbf{0.99} & \textbf{0.86} & 0.26 & \textbf{5.26} \\
    \frontiermodel{claude}{Claude Opus 5.5}\frontierhigh
      & 0.018 & 0.60 & 0.136 & 0.52 & 0.71 & 0.67 & 0.93
      & 0.84 & 475.9 & \textbf{3.00} & 1.82 & 0.027
      & 0.69 & 0.98 & 0.85 & \textbf{0.28} & 5.25 \\
    \frontiermodel{gpt}{GPT-6 Astra}\frontierhigh
      & 0.018 & 0.61 & 0.135 & 0.52 & 0.71 & 0.67 & \textbf{0.95}
      & 0.81 & 543.3 & 2.91 & 1.91 & 0.003
      & 0.62 & \textbf{0.99} & 0.80 & 0.15 & 4.70 \\
    \frontiermodel{gpt}{GPT-6.1 Sol}\frontierxhigh
      & 0.018 & 0.59 & 0.138 & 0.50 & 0.70 & 0.67 & 0.94
      & 0.81 & 501.1 & 2.90 & 1.89 & 0.008
      & 0.63 & \textbf{0.99} & 0.81 & 0.16 & 4.67 \\
    \frontiermodel{gpt}{GPT-6.1 Terra}\frontierxhigh
      & 0.020 & 0.56 & 0.144 & 0.49 & 0.68 & 0.66 & 0.94
      & 0.82 & 520.3 & 2.95 & 1.84 & 0.020
      & 0.61 & \textbf{0.99} & 0.79 & 0.14 & 4.63 \\
    \frontiermodel{gemini}{Gemini 4 Argon}\frontiermedium
      & 0.016 & 0.65 & 0.128 & 0.56 & 0.74 & 0.69 & 0.93
      & 0.84 & 423.1 & 2.95 & 1.84 & 0.033
      & 0.50 & 0.97 & 0.79 & 0.12 & 4.26 \\
    \midrule
    \taskfullgroup{bvbseafoam}{Open-source Models}
    \frontiermodel{hunyuan}{hy4}\frontierhigh
      & 0.024 & 0.49 & 0.171 & 0.42 & 0.64 & 0.62 & 0.89
      & 0.82 & 477.3 & 2.95 & 1.78 & 0.089
      & 0.60 & 0.94 & 0.76 & 0.16 & 4.62 \\
    \frontiermodel{deepseek}{DeepSeek-V4.1-Flash}\frontierhigh
      & 0.023 & 0.51 & 0.164 & 0.44 & 0.65 & 0.64 & 0.90
      & 0.82 & 561.7 & 2.86 & 1.85 & 0.018
      & 0.53 & 0.96 & 0.78 & 0.17 & 4.49 \\
    \midrule
    \taskfullgroup{bvbsteel}{Native 3D Generation Models}
    \frontiermodel{microsoft}{TRELLIS.2}~\cite{xiang2026native}
      & \textbf{0.014} & \textbf{0.69} & 0.117 & 0.53 & 0.75 & 0.70 & \textbf{0.95}
      & 0.85 & 535.1 & 1.02 & \textbf{2.18} & \textbf{0.000}
      & \tasknotapplicable & \tasknotapplicable & \tasknotapplicable & \tasknotapplicable & \tasknotapplicable \\
    \frontiermodel{hunyuan}{Hunyuan3D 2.1}~\cite{hunyuan3d21}
      & 0.015 & 0.66 & \textbf{0.113} & 0.59 & 0.76 & \textbf{0.72} & 0.82
      & 0.74 & 601.5 & 1.00 & 2.16 & \textbf{0.000}
      & \tasknotapplicable & \tasknotapplicable & \tasknotapplicable & \tasknotapplicable & \tasknotapplicable \\
    \frontiermodel{meta}{SAM 3D}~\cite{sam3dteam2025sam3d3dfyimages}
      & 0.019 & 0.57 & 0.141 & 0.44 & 0.69 & 0.67 & 0.89
      & \textbf{0.91} & 600.7 & 1.05 & 2.09 & \textbf{0.000}
      & \tasknotapplicable & \tasknotapplicable & \tasknotapplicable & \tasknotapplicable & \tasknotapplicable \\
  }
\end{table}

\begin{table}[!htbp]
  \centering
  \caption{\textbf{Full Clay-to-3D results on \ourbench.}
    Full results for \cref{tab:task-results}(c). Columns and notation follow
    \cref{tab:task-multiview-full}.}
  \label{tab:task-matcap-full}
  \taskfullresults{%
    \taskfullgroup{taskproprietarybg}{Proprietary Models}
    \frontiermodel{fable}{Claude Fable 5.2}\frontierhigh
      & \textbf{0.008} & \textbf{0.86} & \textbf{0.072} & \textbf{0.75} & \textbf{0.87} & \textbf{0.77} & \textbf{0.96}
      & 0.83 & \textbf{345.0} & 3.01 & 1.83 & 0.005
      & \textbf{0.75} & \textbf{0.99} & \textbf{0.87} & 0.27 & \textbf{5.68} \\
    \frontiermodel{claude}{Claude Opus 5.5}\frontierhigh
      & 0.011 & 0.76 & 0.090 & 0.65 & 0.81 & 0.73 & 0.94
      & 0.83 & 466.5 & 3.01 & 1.82 & 0.025
      & 0.69 & 0.98 & 0.86 & \textbf{0.28} & 5.23 \\
    \frontiermodel{gpt}{GPT-6 Astra}\frontierhigh
      & 0.011 & 0.77 & 0.086 & 0.65 & 0.81 & 0.73 & 0.95
      & 0.80 & 386.5 & 2.97 & \textbf{1.88} & \textbf{0.004}
      & 0.64 & 0.98 & 0.82 & 0.16 & 4.74 \\
    \frontiermodel{gpt}{GPT-6.1 Sol}\frontierxhigh
      & 0.011 & 0.75 & 0.091 & 0.63 & 0.80 & 0.73 & 0.95
      & 0.80 & 385.9 & 2.99 & 1.87 & 0.007
      & 0.65 & 0.98 & 0.83 & 0.18 & 4.81 \\
    \frontiermodel{gpt}{GPT-6.1 Terra}\frontierxhigh
      & 0.013 & 0.71 & 0.095 & 0.61 & 0.78 & 0.72 & 0.94
      & 0.82 & 348.2 & \textbf{3.08} & 1.84 & 0.014
      & 0.64 & \textbf{0.99} & 0.81 & 0.16 & 4.79 \\
    \frontiermodel{gemini}{Gemini 4 Argon}\frontiermedium
      & 0.009 & 0.80 & 0.080 & 0.69 & 0.84 & 0.73 & 0.95
      & \textbf{0.84} & 350.8 & 3.03 & 1.84 & 0.027
      & 0.51 & 0.96 & 0.76 & 0.11 & 4.38 \\
    \midrule
    \taskfullgroup{bvbseafoam}{Open-source Models}
    \frontiermodel{hunyuan}{hy4}\frontierhigh
      & 0.020 & 0.55 & 0.147 & 0.47 & 0.68 & 0.65 & 0.90
      & 0.82 & 478.3 & 3.03 & 1.77 & 0.105
      & 0.62 & 0.94 & 0.77 & 0.17 & 4.72 \\
    \frontiermodel{deepseek}{DeepSeek-V4.1-Flash}\frontierhigh
      & 0.019 & 0.57 & 0.139 & 0.49 & 0.70 & 0.66 & 0.91
      & 0.82 & 429.7 & 2.93 & 1.86 & 0.028
      & 0.53 & 0.97 & 0.79 & 0.17 & 4.55 \\
  }
\end{table}

\subsection{Category-wise Reconstruction Results}
\label{sec:category-results}

\Cref{tab:category-multiview,tab:category-singleview,tab:category-clay} report reconstruction scores for the 11 object
categories in \cref{fig:taxonomy}. Each cell averages the assets
with a score, and the All column pools those assets across categories.
Generation failures and missing evaluations reduce coverage.
In \cref{tab:task-results}, generation failures count as zero whenever a
fixed-cohort mean is available. The category breakdown uses scoring
revision~4, which combines TS (weight $0.1$), component-count agreement ($0.2$),
Wiring ($0.2$), Structure ($0.5$), and Inward ($0.2$), normalized by their
weight sum ($1.2$).

Claude Fable~5.2 leads the coding agents in fidelity in all 33 combinations
of task and object category. Nature \& Flora yields the lowest fidelity for
every coding agent in each task. Fable scores 64.15 on this category with
six RGB views, 52.50 with one RGB view, and 62.23 with six clay views.

Every coding agent scores higher on mesh quality for buildings than for
characters in each task. For Fable, the multi-view scores are 66.16 and
56.12, respectively. Claude Opus~5.5 produces the highest-scoring code for
buildings in all three settings (64.61, 64.03, and 63.29, respectively).

\begingroup
\newcommand{\categorypartial}{\rlap{\textsuperscript{\(\dagger\)}}}
\newcommand{\categoryhead}[3]{%
  \textcolor[HTML]{#1}{\shortstack{%
    \rotatebox{90}{\strut\textbf{#3}\hspace{2pt}}\\[2pt]
    \faIcon{#2}}}}
\newcommand{\categorylegend}{%
  Scores range from 0 to 100. Within each panel, bold marks the highest
  mean in each column. A dagger (\(\dagger\)) marks a mean
  based on fewer assets than the column count.}
\newcommand{\categorypanel}[3]{%
  \rowcolor{#1}[0pt][0pt]%
  \multicolumn{13}{@{}l@{}}{\hspace{3pt}\rule[-2pt]{0pt}{10.5pt}%
    \textcolor{#2}{\bfseries #3\,\(\uparrow\)}} \\[1pt]}
\newcommand{\categorymodelgroup}[1]{%
  \rowcolor{black!3}[0pt][0pt]%
  \multicolumn{13}{@{}l@{}}{%
    \strut\textcolor{bvbgroupfg}{\textit{#1}}} \\}
\newcommand{\categorytable}[2][1.07]{%
  \fontsize{8}{9.5}\selectfont
  \setlength{\tabcolsep}{2.6pt}%
  \setlength{\aboverulesep}{0pt}%
  \setlength{\belowrulesep}{0pt}%
  \renewcommand{\arraystretch}{#1}%
  \resizebox{0.92\linewidth}{!}{%
  \begin{tabular}{@{}lc*{11}{c}@{\hspace{4pt}}}
    \toprule
    \textcolor{bvbgroupfg}{\textbf{Model \& reasoning effort}} & \hloverall{All}
    & \categoryhead{7142A5}{user}{Characters}
    & \categoryhead{497429}{paw}{Animals}
    & \categoryhead{4C58A8}{robot}{Mecha \& Robots}
    & \categoryhead{244C79}{car-side}{Vehicles}
    & \categoryhead{AD385B}{shield-alt}{Weapons \& Gear}
    & \categoryhead{933F90}{tshirt}{Wearables}
    & \categoryhead{1877A6}{building}{Buildings \& Infra.}
    & \categoryhead{236979}{cubes}{3D Scenes}
    & \categoryhead{207754}{leaf}{Nature \& Flora}
    & \categoryhead{AD5627}{microscope}{Medical \& Science}
    & \categoryhead{88650F}{chair}{Props \& Objects} \\
    \textit{Assets per column} & 368 & 29 & 37 & 32 & 35 & 35 & 28 & 34 & 29 & 30 & 34 & 45 \\
    \midrule
    #2
    \bottomrule
  \end{tabular}}}

\begin{table}[tbp]
  \centering
  \caption[MV-to-3D results by object category]{\textbf{MV-to-3D results by object category on \ourbench.}
    \categorylegend}
  \label{tab:category-multiview}
  \categorytable[0.86]{%
    \categorypanel{bvbmint}{taskfidelity}{(a) Fidelity}
    \categorymodelgroup{Proprietary Models}
    \frontiermodel{fable}{Claude Fable 5.2}\frontierhigh
      & \textbf{76.05}\categorypartial & \textbf{74.12} & \textbf{77.17} & \textbf{72.64} & \textbf{78.22} & \textbf{77.12}\categorypartial & \textbf{75.25} & \textbf{76.61} & \textbf{77.53} & \textbf{64.15} & \textbf{80.98} & \textbf{79.65} \\
    \frontiermodel{claude}{Claude Opus 5.5}\frontierhigh
      & 67.86 & 68.24 & 67.82 & 64.40 & 70.89 & 68.82 & 67.83 & 67.52 & 70.19 & 55.24 & 71.62 & 71.32 \\
    \frontiermodel{gpt}{GPT-6 Astra}\frontierhigh
      & 66.41 & 64.60 & 67.34 & 63.23 & 68.09 & 67.32 & 66.29 & 66.42 & 66.48 & 55.29 & 68.86 & 72.62 \\
    \frontiermodel{gpt}{GPT-6.1 Sol}\frontierxhigh
      & 67.64 & 66.65 & 67.71 & 64.31 & 69.33 & 69.65 & 67.25 & 67.02 & 67.01 & 55.95 & 71.52 & 73.69 \\
    \frontiermodel{gpt}{GPT-6.1 Terra}\frontierxhigh
      & 65.05 & 64.09 & 65.55 & 63.05 & 67.26 & 66.24 & 63.82 & 64.08 & 65.95 & 53.13 & 67.77 & 70.82 \\
    \frontiermodel{gemini}{Gemini 4 Argon}\frontiermedium
      & 71.55 & 69.97 & 73.45 & 67.64 & 73.55 & 70.97 & 70.88 & 71.13 & 71.92 & 59.65 & 77.32 & 76.71 \\
    \midrule
    \categorymodelgroup{Open-source Models}
    \frontiermodel{hunyuan}{hy4}\frontierhigh
      & 53.00 & 54.31 & 54.23 & 51.00 & 56.08 & 54.19 & 51.67 & 51.79 & 53.97 & 47.96 & 49.72 & 56.22 \\
    \frontierkimimodel{Kimi K3.1 Pro}\frontierhigh
      & 53.51 & 56.20 & 54.28 & 52.35 & 56.64 & 56.69 & 50.51 & 53.49 & 53.24 & 44.77 & 49.56 & 57.88 \\
    \frontiermodel{deepseek}{DeepSeek-V4.1-Flash}\frontierhigh
      & 55.59 & 56.98 & 56.63 & 54.27 & 59.87 & 59.60 & 55.91 & 52.33 & 54.78 & 47.04 & 52.35 & 59.26 \\
    \midrule
    \categorypanel{bvbrose}{tasktablemeshtext}{(b) Mesh quality}
    \categorymodelgroup{Proprietary Models}
    \frontiermodel{fable}{Claude Fable 5.2}\frontierhigh
      & \textbf{60.77}\categorypartial & 56.12 & \textbf{58.30} & 60.85 & \textbf{62.51} & \textbf{60.79}\categorypartial & \textbf{59.21} & 66.16 & 62.20 & 60.57 & \textbf{60.63} & 60.63 \\
    \frontiermodel{claude}{Claude Opus 5.5}\frontierhigh
      & 58.78\categorypartial & 55.14 & 56.97 & 59.18 & 58.42 & 56.71 & 56.73 & 65.02 & 59.24 & 60.17 & 59.35\categorypartial & 59.16 \\
    \frontiermodel{gpt}{GPT-6 Astra}\frontierhigh
      & 59.72 & 55.05 & 54.40 & \textbf{62.99} & 62.34 & 58.95 & 53.49 & 64.76 & \textbf{63.23} & 60.42 & 60.05 & 60.42 \\
    \frontiermodel{gpt}{GPT-6.1 Sol}\frontierxhigh
      & 59.59\categorypartial & 53.60 & 56.47 & 60.06 & 61.82 & 60.34 & 55.59 & 65.66 & 62.40 & \textbf{60.89} & 57.39\categorypartial & 60.11 \\
    \frontiermodel{gpt}{GPT-6.1 Terra}\frontierxhigh
      & 58.23\categorypartial & 51.66 & 55.09 & 58.88 & 58.37 & 57.08 & 53.58 & 65.81 & 61.56 & 58.65 & 59.49\categorypartial & 59.18 \\
    \frontiermodel{gemini}{Gemini 4 Argon}\frontiermedium
      & 59.36 & \textbf{56.58} & 56.08 & 58.16 & 59.08 & 57.26 & 58.70 & \textbf{67.00} & 59.83 & \textbf{60.89} & 58.02 & \textbf{60.84} \\
    \midrule
    \categorymodelgroup{Open-source Models}
    \frontiermodel{hunyuan}{hy4}\frontierhigh
      & 52.36\categorypartial & 46.64 & 48.40 & 53.56 & 53.70 & 50.78 & 48.26\categorypartial & 61.03 & 57.00\categorypartial & 51.59 & 53.22 & 51.49 \\
    \frontierkimimodel{Kimi K3.1 Pro}\frontierhigh
      & 56.68\categorypartial & 48.99 & 54.12 & 57.56 & 57.92 & 54.94 & 54.29 & 64.20 & 59.88 & 56.51 & 56.16\categorypartial & 57.72 \\
    \frontiermodel{deepseek}{DeepSeek-V4.1-Flash}\frontierhigh
      & 58.07\categorypartial & 53.24 & 54.07 & 59.66 & 58.57 & 58.61 & 55.80 & 63.61 & 61.16 & 56.55 & 58.60\categorypartial & 58.43 \\
    \midrule
    \categorypanel{bvbblue}{taskcode}{(c) Code quality}
    \categorymodelgroup{Proprietary Models}
    \frontiermodel{fable}{Claude Fable 5.2}\frontierhigh
      & 58.27\categorypartial & \textbf{55.78} & \textbf{60.00} & \textbf{58.28} & 55.59 & 57.02\categorypartial & \textbf{59.99} & 62.21 & 53.78 & 55.36 & \textbf{60.99} & 60.19 \\
    \frontiermodel{claude}{Claude Opus 5.5}\frontierhigh
      & \textbf{58.30} & 55.08 & 58.49 & 55.94 & \textbf{55.69} & \textbf{57.09} & 58.93 & \textbf{64.61} & \textbf{54.25} & \textbf{57.07} & 59.39 & \textbf{62.32} \\
    \frontiermodel{gpt}{GPT-6 Astra}\frontierhigh
      & 50.47 & 47.34 & 51.46 & 47.63 & 46.60 & 50.10 & 50.54 & 53.57 & 48.06 & 47.92 & 56.18 & 53.52 \\
    \frontiermodel{gpt}{GPT-6.1 Sol}\frontierxhigh
      & 51.29 & 48.51 & 51.71 & 49.34 & 47.32 & 49.47 & 52.03 & 53.24 & 48.62 & 49.95 & 56.84 & 55.15 \\
    \frontiermodel{gpt}{GPT-6.1 Terra}\frontierxhigh
      & 49.86\categorypartial & 45.34\categorypartial & 50.59 & 45.56 & 46.00 & 47.79\categorypartial & 53.62 & 53.49 & 47.83\categorypartial & 48.17 & 55.75\categorypartial & 52.72\categorypartial \\
    \frontiermodel{gemini}{Gemini 4 Argon}\frontiermedium
      & 44.96 & 43.25 & 44.67 & 42.79 & 43.58 & 43.20 & 44.40 & 46.63 & 43.07 & 45.48 & 48.02 & 47.96 \\
    \midrule
    \categorymodelgroup{Open-source Models}
    \frontiermodel{hunyuan}{hy4}\frontierhigh
      & 50.39 & 46.34 & 47.83 & 46.28 & 45.69 & 47.67 & 50.93 & 56.09 & 49.27 & 49.88 & 57.13 & 55.10 \\
    \frontierkimimodel{Kimi K3.1 Pro}\frontierhigh
      & 47.20\categorypartial & 42.31\categorypartial & 48.54\categorypartial & 44.56\categorypartial & 43.87\categorypartial & 44.63\categorypartial & 50.22\categorypartial & 51.82 & 44.06 & 46.07 & 51.33 & 49.69\categorypartial \\
    \frontiermodel{deepseek}{DeepSeek-V4.1-Flash}\frontierhigh
      & 48.76 & 40.79 & 50.47 & 43.96 & 44.78 & 45.84 & 50.20 & 52.15 & 49.84 & 46.51 & 53.04 & 55.38 \\
  }
\end{table}

\begin{table}[tbp]
  \centering
  \caption[SV-to-3D results by object category]{\textbf{SV-to-3D results by object category on \ourbench.}
    \categorylegend}
  \label{tab:category-singleview}
  \categorytable[0.86]{%
    \categorypanel{bvbmint}{taskfidelity}{(a) Fidelity}
    \categorymodelgroup{Proprietary Models}
    \frontiermodel{fable}{Claude Fable 5.2}\frontierhigh
      & \textbf{65.21}\categorypartial & \textbf{63.93} & \textbf{64.78} & \textbf{60.93} & \textbf{68.23} & \textbf{64.30}\categorypartial & \textbf{63.98} & \textbf{68.72} & \textbf{69.12} & \textbf{52.50} & \textbf{66.75} & \textbf{70.64} \\
    \frontiermodel{claude}{Claude Opus 5.5}\frontierhigh
      & 58.71 & 59.77 & 58.22 & 54.41 & 62.06 & 59.05 & 57.79 & 59.49 & 60.31 & 49.59 & 58.64 & 63.73 \\
    \frontiermodel{gpt}{GPT-6 Astra}\frontierhigh
      & 59.65 & 58.60 & 58.11 & 55.70 & 61.58 & 62.25 & 60.63 & 61.14 & 61.76 & 49.53 & 58.81 & 65.17 \\
    \frontiermodel{gpt}{GPT-6.1 Sol}\frontierxhigh
      & 58.68 & 58.65 & 57.32 & 55.49 & 59.23 & 61.04 & 59.32 & 60.40 & 61.67 & 48.08 & 58.21 & 63.61 \\
    \frontiermodel{gpt}{GPT-6.1 Terra}\frontierxhigh
      & 56.84 & 57.14 & 57.00 & 53.15 & 59.02 & 57.66 & 56.21 & 58.42 & 57.25 & 49.71 & 54.69 & 62.12 \\
    \frontiermodel{gemini}{Gemini 4 Argon}\frontiermedium
      & 61.31\categorypartial & 61.66 & 57.69 & 56.11 & 64.16 & 60.42 & 60.28 & 62.71 & 65.65\categorypartial & 49.57 & 65.77 & 67.59 \\
    \midrule
    \categorymodelgroup{Open-source Models}
    \frontiermodel{hunyuan}{hy4}\frontierhigh
      & 50.02 & 52.75 & 50.39 & 47.90 & 53.44 & 48.87 & 50.29 & 49.84 & 50.37 & 44.49 & 46.76 & 53.58 \\
    \frontiermodel{deepseek}{DeepSeek-V4.1-Flash}\frontierhigh
      & 52.31 & 55.44 & 53.18 & 49.13 & 54.60 & 51.50 & 50.85 & 51.71 & 53.18 & 46.45 & 51.57 & 55.93 \\
    \midrule
    \categorypanel{bvbrose}{tasktablemeshtext}{(b) Mesh quality}
    \categorymodelgroup{Proprietary Models}
    \frontiermodel{fable}{Claude Fable 5.2}\frontierhigh
      & 60.14\categorypartial & \textbf{55.37} & \textbf{58.28} & 60.53 & 61.52 & \textbf{60.71}\categorypartial & \textbf{57.40} & 65.54 & 60.60 & 60.88 & \textbf{60.48} & 59.55 \\
    \frontiermodel{claude}{Claude Opus 5.5}\frontierhigh
      & 58.64 & 54.23 & 56.79 & 59.09 & 59.14 & 58.50 & 57.34 & 63.87 & 59.91 & 61.25 & 57.34 & 57.67 \\
    \frontiermodel{gpt}{GPT-6 Astra}\frontierhigh
      & \textbf{60.32}\categorypartial & 54.58 & 56.01 & \textbf{62.01} & \textbf{62.58} & 59.45 & 56.11 & \textbf{65.89} & 62.87 & \textbf{62.90} & 59.88\categorypartial & 60.64 \\
    \frontiermodel{gpt}{GPT-6.1 Sol}\frontierxhigh
      & 59.85\categorypartial & 54.15 & 56.00 & 60.59 & 62.19 & 59.59 & 54.87 & 65.62 & \textbf{63.33} & 60.90 & 59.33\categorypartial & \textbf{60.75}\categorypartial \\
    \frontiermodel{gpt}{GPT-6.1 Terra}\frontierxhigh
      & 58.37\categorypartial & 51.06 & 53.72 & 60.37 & 60.37 & 58.26 & 54.72 & 63.93 & 61.16 & 59.53 & 59.89\categorypartial & 58.41 \\
    \frontiermodel{gemini}{Gemini 4 Argon}\frontiermedium
      & 58.84\categorypartial & 54.78\categorypartial & 57.55 & 60.76 & 59.80 & 56.25 & 55.55 & 64.67 & 58.28\categorypartial & 59.34 & 59.86 & 59.26 \\
    \midrule
    \categorymodelgroup{Open-source Models}
    \frontiermodel{hunyuan}{hy4}\frontierhigh
      & 53.84\categorypartial & 49.40 & 50.91 & 52.65 & 53.22 & 51.52 & 50.37 & 61.88 & 58.88\categorypartial & 58.20 & 53.38 & 52.61 \\
    \frontiermodel{deepseek}{DeepSeek-V4.1-Flash}\frontierhigh
      & 58.15\categorypartial & 53.57 & 54.41 & 58.95 & 61.85 & 58.58 & 53.23 & 63.27 & 59.22 & 58.11 & 59.78\categorypartial & 57.75 \\
    \midrule
    \categorypanel{bvbblue}{taskcode}{(c) Code quality}
    \categorymodelgroup{Proprietary Models}
    \frontiermodel{fable}{Claude Fable 5.2}\frontierhigh
      & \textbf{58.75}\categorypartial & \textbf{54.47}\categorypartial & \textbf{61.45} & \textbf{57.48}\categorypartial & \textbf{56.38} & 58.79\categorypartial & 61.09 & 60.58 & 55.23\categorypartial & 55.15\categorypartial & \textbf{59.02} & \textbf{63.08}\categorypartial \\
    \frontiermodel{claude}{Claude Opus 5.5}\frontierhigh
      & 58.18 & 53.10 & 57.94 & 54.35 & 54.15 & \textbf{59.02} & \textbf{62.31} & \textbf{64.03} & \textbf{56.24} & \textbf{56.85} & 58.34 & 61.89 \\
    \frontiermodel{gpt}{GPT-6 Astra}\frontierhigh
      & 50.93 & 46.60 & 49.74 & 48.42 & 48.00 & 49.20 & 53.04 & 54.22 & 47.90 & 48.78 & 55.40 & 56.36 \\
    \frontiermodel{gpt}{GPT-6.1 Sol}\frontierxhigh
      & 51.74 & 47.32 & 50.14 & 48.23 & 50.54 & 50.98 & 53.09 & 55.71 & 49.43 & 48.97 & 56.12 & 56.11 \\
    \frontiermodel{gpt}{GPT-6.1 Terra}\frontierxhigh
      & 50.27\categorypartial & 43.66\categorypartial & 50.31 & 44.85 & 47.60\categorypartial & 48.42 & 53.23 & 54.12\categorypartial & 50.19 & 48.52 & 54.04 & 55.34 \\
    \frontiermodel{gemini}{Gemini 4 Argon}\frontiermedium
      & 46.08\categorypartial & 42.67\categorypartial & 42.66\categorypartial & 44.73 & 42.70\categorypartial & 45.51\categorypartial & 47.47\categorypartial & 50.54 & 44.85\categorypartial & 47.36 & 49.70 & 47.43\categorypartial \\
    \midrule
    \categorymodelgroup{Open-source Models}
    \frontiermodel{hunyuan}{hy4}\frontierhigh
      & 49.60\categorypartial & 44.64 & 47.35 & 45.49 & 46.74 & 48.91 & 49.49 & 56.65 & 46.25\categorypartial & 47.77 & 53.49 & 55.47 \\
    \frontiermodel{deepseek}{DeepSeek-V4.1-Flash}\frontierhigh
      & 48.50\categorypartial & 43.39 & 47.99 & 42.34 & 44.60 & 47.18\categorypartial & 48.83 & 54.99 & 48.45 & 47.10\categorypartial & 53.51 & 52.66 \\
  }
\end{table}

\begin{table}[tbp]
  \centering
  \caption[Clay-to-3D results by object category]{\textbf{Clay-to-3D results by object category on \ourbench.}
    Scores use the same 368 assets as the RGB tasks. \categorylegend}
  \label{tab:category-clay}
  \categorytable[0.86]{%
    \categorypanel{bvbmint}{taskfidelity}{(a) Fidelity}
    \categorymodelgroup{Proprietary Models}
    \frontiermodel{fable}{Claude Fable 5.2}\frontierhigh
      & \textbf{75.28}\categorypartial & \textbf{74.03} & \textbf{76.10} & \textbf{72.82} & \textbf{78.41} & \textbf{77.25}\categorypartial & \textbf{73.76} & \textbf{75.62} & \textbf{77.88} & \textbf{62.23} & \textbf{78.22} & \textbf{78.70} \\
    \frontiermodel{claude}{Claude Opus 5.5}\frontierhigh
      & 68.21 & 67.74 & 68.18 & 65.70 & 71.68 & 70.08 & 67.91 & 68.31 & 71.54 & 53.54 & 70.57 & 72.09 \\
    \frontiermodel{gpt}{GPT-6 Astra}\frontierhigh
      & 69.02 & 67.44 & 69.21 & 67.53 & 70.91 & 70.26 & 67.63 & 69.04 & 71.17 & 55.92 & 71.77 & 74.63 \\
    \frontiermodel{gpt}{GPT-6.1 Sol}\frontierxhigh
      & 67.62 & 67.48 & 66.84 & 64.99 & 70.42 & 68.49 & 66.37 & 67.90 & 68.78 & 54.80 & 71.26 & 72.98 \\
    \frontiermodel{gpt}{GPT-6.1 Terra}\frontierxhigh
      & 65.79 & 65.81 & 66.23 & 64.13 & 70.12 & 67.62 & 64.59 & 65.33 & 67.59 & 53.43 & 65.23 & 70.42 \\
    \frontiermodel{gemini}{Gemini 4 Argon}\frontiermedium
      & 70.87\categorypartial & 70.48 & 73.00 & 67.18 & 72.50 & 71.57 & 69.87 & 71.90 & 72.26\categorypartial & 59.33 & 74.16 & 74.33 \\
    \midrule
    \categorymodelgroup{Open-source Models}
    \frontiermodel{hunyuan}{hy4}\frontierhigh
      & 54.03 & 54.45 & 54.82 & 53.66 & 57.34 & 56.50 & 52.33 & 52.52 & 53.32 & 47.66 & 51.65 & 57.55 \\
    \frontiermodel{deepseek}{DeepSeek-V4.1-Flash}\frontierhigh
      & 55.64 & 57.91 & 55.78 & 53.42 & 59.27 & 58.03 & 54.69 & 56.09 & 54.76 & 47.52 & 53.00 & 59.18 \\
    \midrule
    \categorypanel{bvbrose}{tasktablemeshtext}{(b) Mesh quality}
    \categorymodelgroup{Proprietary Models}
    \frontiermodel{fable}{Claude Fable 5.2}\frontierhigh
      & 61.23\categorypartial & \textbf{57.81} & \textbf{58.97} & 60.45 & 62.77 & 61.17\categorypartial & \textbf{60.59} & 64.99 & 62.24 & \textbf{61.96} & 62.13 & 60.46 \\
    \frontiermodel{claude}{Claude Opus 5.5}\frontierhigh
      & 59.41 & 57.32 & 56.98 & 58.91 & 61.53 & 58.38 & 58.16 & 63.55 & 60.77 & 60.00 & 58.98 & 58.93 \\
    \frontiermodel{gpt}{GPT-6 Astra}\frontierhigh
      & \textbf{61.41}\categorypartial & 57.49 & 58.27 & 60.93 & \textbf{63.95} & 60.70\categorypartial & 58.37 & \textbf{65.69} & \textbf{65.58} & 60.28 & 62.32\categorypartial & 61.49 \\
    \frontiermodel{gpt}{GPT-6.1 Sol}\frontierxhigh
      & 61.12\categorypartial & 56.49 & 57.25 & \textbf{61.43} & 63.94 & \textbf{61.87} & 57.75 & 64.54 & 64.19 & 61.04 & 61.54\categorypartial & \textbf{61.55} \\
    \frontiermodel{gpt}{GPT-6.1 Terra}\frontierxhigh
      & 60.58\categorypartial & 57.73 & 56.73 & 59.26 & 63.02 & 58.51 & 59.06 & 65.68 & 61.85 & 60.75 & \textbf{62.74}\categorypartial & 60.83 \\
    \frontiermodel{gemini}{Gemini 4 Argon}\frontiermedium
      & 60.90\categorypartial & \textbf{57.81} & 57.61 & 59.63 & 63.43 & 59.22 & 58.99 & 65.58 & 63.77\categorypartial & 60.45 & 61.68 & 61.38 \\
    \midrule
    \categorymodelgroup{Open-source Models}
    \frontiermodel{hunyuan}{hy4}\frontierhigh
      & 53.33 & 47.60 & 48.92 & 52.88 & 53.33 & 51.67 & 47.91 & 62.83 & 58.15 & 58.02 & 53.47 & 52.14 \\
    \frontiermodel{deepseek}{DeepSeek-V4.1-Flash}\frontierhigh
      & 58.56\categorypartial & 54.96 & 53.99 & 60.03 & 61.43 & 57.91 & 55.94 & 65.52 & 58.84 & 57.49 & 59.65\categorypartial & 57.99 \\
    \midrule
    \categorypanel{bvbblue}{taskcode}{(c) Code quality}
    \categorymodelgroup{Proprietary Models}
    \frontiermodel{fable}{Claude Fable 5.2}\frontierhigh
      & \textbf{60.60}\categorypartial & \textbf{57.13}\categorypartial & \textbf{62.27}\categorypartial & \textbf{61.63} & \textbf{57.88} & \textbf{59.72}\categorypartial & \textbf{63.40} & 62.69 & \textbf{59.57}\categorypartial & \textbf{58.22}\categorypartial & 60.28\categorypartial & \textbf{62.59} \\
    \frontiermodel{claude}{Claude Opus 5.5}\frontierhigh
      & 58.49 & 55.54 & 60.40 & 55.46 & 55.37 & 55.36 & 61.11 & \textbf{63.29} & 57.45 & 56.15 & \textbf{61.08} & 60.90 \\
    \frontiermodel{gpt}{GPT-6 Astra}\frontierhigh
      & 52.21 & 51.53 & 53.22 & 48.26 & 47.25 & 49.14 & 53.40 & 56.13 & 49.71 & 51.12 & 56.56 & 56.18 \\
    \frontiermodel{gpt}{GPT-6.1 Sol}\frontierxhigh
      & 53.35 & 51.00 & 54.44 & 49.83 & 49.51 & 53.07 & 53.83 & 55.72 & 51.06 & 50.26 & 57.05 & 58.34 \\
    \frontiermodel{gpt}{GPT-6.1 Terra}\frontierxhigh
      & 51.94\categorypartial & 44.92\categorypartial & 52.41\categorypartial & 46.48\categorypartial & 48.16\categorypartial & 50.08\categorypartial & 54.42\categorypartial & 55.26 & 52.24\categorypartial & 51.29 & 56.59 & 56.23 \\
    \frontiermodel{gemini}{Gemini 4 Argon}\frontiermedium
      & 45.73\categorypartial & 42.75\categorypartial & 43.47 & 42.78\categorypartial & 42.56 & 43.29\categorypartial & 42.88 & 49.68 & 47.86\categorypartial & 49.63\categorypartial & 48.02 & 49.00 \\
    \midrule
    \categorymodelgroup{Open-source Models}
    \frontiermodel{hunyuan}{hy4}\frontierhigh
      & 50.67\categorypartial & 45.99 & 52.14 & 47.53 & 47.39\categorypartial & 48.82 & 50.50 & 53.53 & 49.69 & 49.96 & 55.56 & 53.97 \\
    \frontiermodel{deepseek}{DeepSeek-V4.1-Flash}\frontierhigh
      & 49.29 & 45.18 & 47.85 & 45.25 & 44.99 & 46.61 & 50.21 & 55.04 & 49.21 & 46.47 & 55.83 & 53.47 \\
  }
\end{table}

\endgroup

\subsection{Difficulty-wise Reconstruction Results}
\label{sec:difficulty-results}

\cref{tab:difficulty-multiview} breaks down MV-to-3D scores across the three difficulty tiers in \cref{fig:benchmark-metadata}: Easy (118 assets), Medium (162), and Hard (88).
As in \cref{sec:category-results}, cells report conditional means over evaluated assets under scoring revision~4 (\cref{tab:task-results}(a) counts generation failures as zero where fixed-cohort headlines are defined), and $\Delta$ gives the unrounded Hard-minus-Easy difference.
Difficulty and object category are not independent: Easy concentrates standalone categories such as Animals (17 of 37 assets), Props \& Objects (15 of 45), Characters (13 of 29), Weapons \& Gear (13 of 35), and Medical \& Science (13 of 34), whereas Hard emphasizes multi-part hard-surface and scene categories, including Mecha \& Robots (12 of 32), 3D Scenes (12 of 29), Buildings \& Infrastructure (10 of 34), Nature \& Flora (10 of 30), and Wearables (9 of 28). Each tier thus reflects both geometric complexity and category composition.

\begin{table}[!htbp]
  \centering
  \caption[MV-to-3D results by subject difficulty]{\textbf{MV-to-3D results by subject difficulty on \ourbench (118 Easy, 162 Medium, 88 Hard; 368 total).}
    Scores range from 0 to 100 and average evaluated assets in each tier under summary revision~4 with Inward (\cref{sec:evaluation-metrics}); $\Delta$ reports the Hard-minus-Easy score change (rounded independently), with gains in \textcolor{frontierhighfg}{green} and drops in \textcolor{tasktablemeshtext}{red}.
    Green badges show reasoning effort; bold marks the best score in each column, and a dagger (\(\dagger\)) marks partial coverage from generation failures or evaluator gaps.}
  \label{tab:difficulty-multiview}
  \begingroup
  \fontsize{8}{9.5}\selectfont
  \setlength{\tabcolsep}{2.8pt}
  \setlength{\aboverulesep}{0pt}
  \setlength{\belowrulesep}{0pt}
  \renewcommand{\arraystretch}{0.90}
  \newcommand{\diffpartial}{\rlap{\kern0.35pt\raisebox{0.55ex}{\fontsize{5}{6}\selectfont$\dagger$}}}
  \newcommand{\diffdelta}[1]{%
    \begingroup
    \ifdim#1pt>0pt
      \def\diffdeltacolor{frontierhighfg}%
    \else\ifdim#1pt<0pt
      \def\diffdeltacolor{tasktablemeshtext}%
    \else
      \def\diffdeltacolor{gray}%
    \fi\fi
    \textcolor{\diffdeltacolor}{\ensuremath{#1}}%
    \endgroup
  }
  \newcommand{\diffsubheads}[1]{%
    \multicolumn{1}{c}{\hloverall{All}}
    & \multicolumn{1}{c}{\textbf{Easy}}
    & \multicolumn{1}{c}{\textbf{Med.}}
    & \multicolumn{1}{c@{\hspace{6.2pt}}}{\textbf{Hard}}
    & \multicolumn{1}{c#1}{\textbf{$\Delta$}}}
  \newcommand{\diffmodelgroup}[2]{%
    \rowcolor{#1}[0pt][0pt]\multicolumn{16}{@{}l@{}}{%
      \strut\textcolor{bvbgroupfg}{\textit{#2}}} \\}
  \resizebox{\linewidth}{!}{%
  \begin{tabular}{@{}l*{3}{c}c@{\hspace{6.2pt}}c@{\hspace{5.4pt}}*{3}{c}c@{\hspace{6.2pt}}c@{\hspace{5.4pt}}*{3}{c}c@{\hspace{6.2pt}}c@{\hspace{4.8pt}}}
    \toprule
    \rule[-0.8ex]{0pt}{2.9ex}\textbf{Model \& reasoning effort}
      & \multicolumn{5}{c}{\hlfid{(a) Fidelity$\,\uparrow$}}
      & \multicolumn{5}{c}{\hlmesh{(b) Mesh quality$\,\uparrow$}}
      & \multicolumn{5}{c@{\hspace{4.8pt}}}{\hlcode{(c) Code quality$\,\uparrow$}} \\
    \cmidrule(lr){2-6}\cmidrule(lr){7-11}\cmidrule(l){12-16}
    \rule[-0.7ex]{0pt}{2.6ex}
      & \diffsubheads{@{\hspace{5.4pt}}}
      & \diffsubheads{@{\hspace{5.4pt}}}
      & \diffsubheads{@{\hspace{4.8pt}}} \\
    \midrule
    \diffmodelgroup{taskproprietarybg}{Proprietary Models}
    \frontiermodel{fable}{Claude Fable 5.2}\frontierhigh
      & \textbf{76.05}\diffpartial & \textbf{78.73}\diffpartial & \textbf{77.03} & \textbf{70.69} & \diffdelta{-8.04}\diffpartial
      & \textbf{60.77}\diffpartial & \textbf{60.20}\diffpartial & \textbf{60.35} & \textbf{62.32} & \diffdelta{+2.12}\diffpartial
      & 58.27\diffpartial & 61.55\diffpartial & \textbf{57.26} & \textbf{55.75} & \diffdelta{-5.79}\diffpartial \\
    \frontiermodel{claude}{Claude Opus 5.5}\frontierhigh
      & 67.86 & 71.40 & 68.38 & 62.14 & \diffdelta{-9.26}
      & 58.78\diffpartial & 59.01\diffpartial & 57.95 & 60.01 & \diffdelta{+1.00}\diffpartial
      & \textbf{58.30} & \textbf{62.28} & 56.84 & 55.66 & \diffdelta{-6.62} \\
    \frontiermodel{gpt}{GPT-6 Astra}\frontierhigh
      & 66.41 & 70.65 & 66.36 & 60.81 & \diffdelta{-9.85}
      & 59.72 & 59.90 & 59.12 & 60.59 & \diffdelta{+0.69}
      & 50.47 & 55.68 & 49.29 & 45.66 & \diffdelta{-10.02} \\
    \frontiermodel{gpt}{GPT-6.1 Sol}\frontierxhigh
      & 67.64 & 71.60 & 68.06 & 61.56 & \diffdelta{-10.04}
      & 59.59\diffpartial & 59.18\diffpartial & 59.53 & 60.23\diffpartial & \diffdelta{+1.05}\diffpartial
      & 51.29 & 54.63 & 50.72 & 47.87 & \diffdelta{-6.76} \\
    \frontiermodel{gpt}{GPT-6.1 Terra}\frontierxhigh
      & 65.05 & 68.58 & 65.24 & 59.96 & \diffdelta{-8.62}
      & 58.23\diffpartial & 58.01 & 57.51\diffpartial & 59.83\diffpartial & \diffdelta{+1.81}\diffpartial
      & 49.86\diffpartial & 52.58\diffpartial & 49.45\diffpartial & 47.05\diffpartial & \diffdelta{-5.53}\diffpartial \\
    \frontiermodel{gemini}{Gemini 4 Argon}\frontiermedium
      & 71.55 & 75.36 & 72.19 & 65.25 & \diffdelta{-10.11}
      & 59.36 & 59.73 & 59.04 & 59.44 & \diffdelta{-0.29}
      & 44.96 & 47.13 & 44.55 & 42.81 & \diffdelta{-4.31} \\
    \midrule
    \diffmodelgroup{bvbseafoam}{Open-source Models}
    \frontiermodel{hunyuan}{hy4}\frontierhigh
      & 53.00 & 55.75 & 53.28 & 48.81 & \diffdelta{-6.94}
      & 52.36\diffpartial & 52.32 & 52.08\diffpartial & 52.91\diffpartial & \diffdelta{+0.59}\diffpartial
      & 50.39 & 52.90 & 50.17 & 47.41 & \diffdelta{-5.49} \\
    \frontierkimimodel{Kimi K3.1 Pro}\frontierhigh
      & 53.51 & 55.83 & 53.68 & 50.07 & \diffdelta{-5.76}
      & 56.68\diffpartial & 56.62 & 56.29\diffpartial & 57.49\diffpartial & \diffdelta{+0.87}\diffpartial
      & 47.20\diffpartial & 49.56\diffpartial & 47.15\diffpartial & 44.07\diffpartial & \diffdelta{-5.49}\diffpartial \\
    \frontiermodel{deepseek}{DeepSeek-V4.1-Flash}\frontierhigh
      & 55.59 & 58.11 & 56.35 & 50.81 & \diffdelta{-7.30}
      & 58.07\diffpartial & 57.49 & 57.52\diffpartial & 59.87 & \diffdelta{+2.38}
      & 48.76 & 52.53 & 48.24 & 44.66 & \diffdelta{-7.86} \\
    \bottomrule
  \end{tabular}}
  \endgroup
\end{table}

\paragraph{Geometric fidelity.}
Fidelity drops monotonically from Easy to Hard for every model ($\Delta$ from $-5.76$ to $-10.11$).
Claude Fable~5.2 leads all three tiers ($78.73$, $77.03$, and $70.69$) and every underlying fidelity metric within each tier, followed by Gemini~4~Argon ($75.36$, $72.19$, and $65.25$).
Proprietary models show larger point drops ($-8.04$ to $-10.11$) than open-source models ($-5.76$ to $-7.30$), partly because open-source models start from lower Easy baselines ($55.75$--$58.11$ vs.\ $68.58$--$78.73$).
At the metric level, losses are driven by 3D volumetric and normal agreement---for Fable, $\mathrm{VIOU}$ falls from $0.827$ to $0.669$ and $\mathrm{NC}$ from $0.783$ to $0.729$---whereas $\mathrm{SigLIP}$ stays nearly flat ($0.952$, $0.948$, and $0.942$ for Fable; spread $\le 0.026$ across all models), showing that 2D perceptual embeddings understate multi-part 3D errors.

\paragraph{Mesh quality.}
Mesh quality is higher on Hard than on Easy for eight of nine models ($\Delta$ from $+0.59$ on hy4 to $+2.38$ on DeepSeek-V4.1-Flash), whereas Gemini~4~Argon shows a slight drop ($\Delta = -0.29$, from $59.73$ to $59.04$ and $59.44$) because its inward-facing normal rate rises from $2.47\%$ on Easy to $4.48\%$ on Hard.
Claude Fable~5.2 leads all three tiers ($60.20$, $60.35$, and $62.32$; $\Delta = +2.12$).
\textbf{Two factors explain the upward trend for most models: Hard concentrates architectural and mechanical categories where primitive builders produce cleaner quad layouts than on organic Animals and Characters (\cref{sec:category-results}), and $\mathrm{Structure}$ increases monotonically from Easy to Hard for every model (\eg, $1.830$ to $1.962$ for Astra; $1.783$ to $1.898$ for Fable) as valid assemblies earn complexity credit.}
Raw $\Delta\mathrm{CC}$ jumps from Easy ($196.0$--$288.7$) to Hard ($952.6$--$1370.9$) on many-part scenes and foliage, which Mesh quality normalizes via relative count agreement.

\paragraph{Code quality.}
Code quality decreases monotonically from Easy to Hard for all nine models ($\Delta$ from $-4.31$ on Argon to $-10.02$ on Astra).
Claude Opus~5.5 leads Easy ($62.28$ vs.\ Fable's $61.55$), whereas Claude Fable~5.2 degrades less ($-5.79$ vs.\ $-6.62$) and leads Medium ($57.26$) and Hard ($55.75$).
While structural hierarchy and determinism remain high across tiers ($\mathrm{Build}$ in $0.946$--$0.989$), functional editability drops sharply on complex assemblies: $\mathrm{Tasks}$ falls from Easy to Hard for every model (\eg, $0.356$ to $0.255$ for Opus, $0.287$ to $0.218$ for Fable, and $0.256$ to $0.050$ for Astra), alongside lower $\mathrm{Edits}$ (\eg, $0.866$ to $0.834$ for Fable), as maintaining inter-part contacts under perturbations grows harder with coupled parts.

\FloatBarrier
\subsection{Reconstruction Comparisons by Object}
\label{sec:reconstruction-comparisons}

\begin{figure}[!htbp]
  \centering
  \includegraphics[width=\linewidth,height=.775\textheight,keepaspectratio]{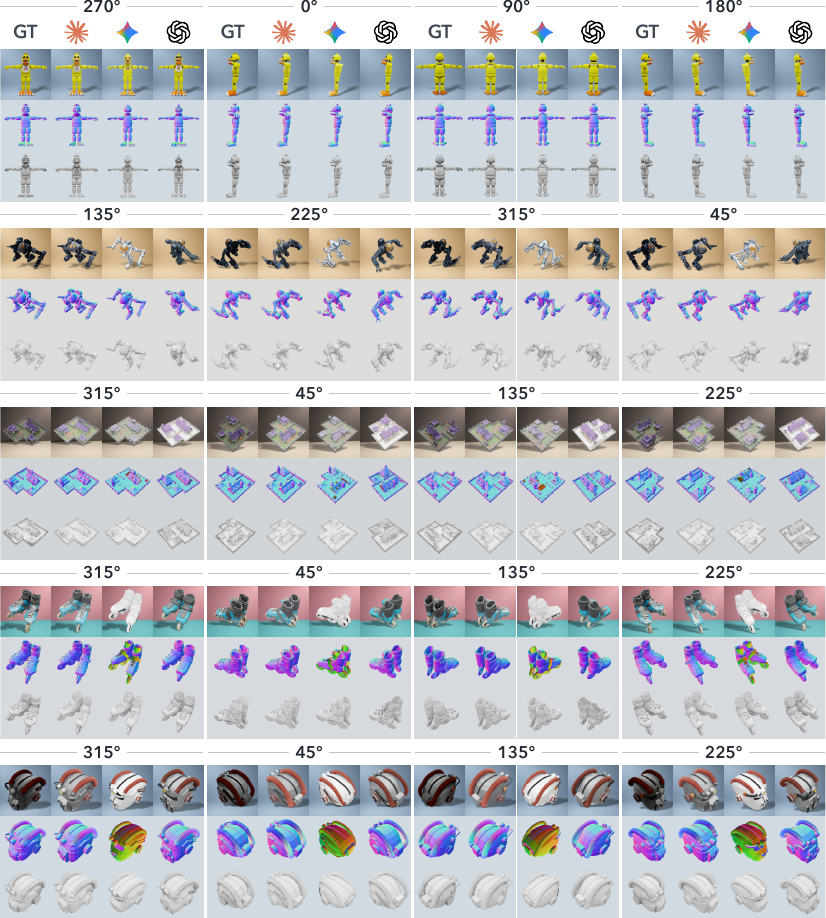}
  \caption{\textbf{Reconstruction comparisons by object.} From top to bottom,
    the groups show an animatronic chicken, a clawed mech,
    a walled courtyard with purple-roofed buildings, a pair of inline skates,
    and a science-fiction helmet.}
  \label{fig:gallery-objects-1}
\end{figure}

\Cref{fig:gallery-objects-1} shows four views of each object.
The headings give the camera azimuth in the benchmark coordinate frame.
Within each view, the columns show ground truth (GT) followed by reconstructions from
\mbox{\frontiermodel{fable}{Claude Fable~5.2}}, \mbox{\frontiermodel{gemini}{Gemini~4~Argon}},
and \mbox{\frontiermodel{gpt}{GPT-6~Astra}}. For each object, the three rows show
RGB renderings, surface normals, and wireframes from top to bottom.

\FloatBarrier

\begingroup
\newcommand{\taskcomparisongrid}[2][0.82\textheight]{%
  \includegraphics[width=\linewidth,height=#1,keepaspectratio]{figures/model_comparisons/#2.pdf}}

\subsection{MV-to-3D Comparisons}
\label{sec:qualitative-multiview}
\label{sec:proprietary-models-comparison}

\cref{fig:proprietary-models-comparison,fig:proprietary-models-comparison-set5}
compare proprietary and open-source coding models given six RGB views,
without an object description. The first column displays all six input
views of the ground-truth (GT) asset, followed directly by the nine model
reconstructions.
These examples expose differences in proportions, thin structures, repeated
parts, and spatial arrangements across diverse assets. The GT mesh is
withheld from the agents and used only for evaluation. Across
\crefrange{fig:proprietary-models-comparison}{fig:clay-models-comparison-set5},
all reconstructions of an object share the same studio backdrop.

\begin{figure}[!htbp]
  \centering
  \taskcomparisongrid[0.76\textheight]{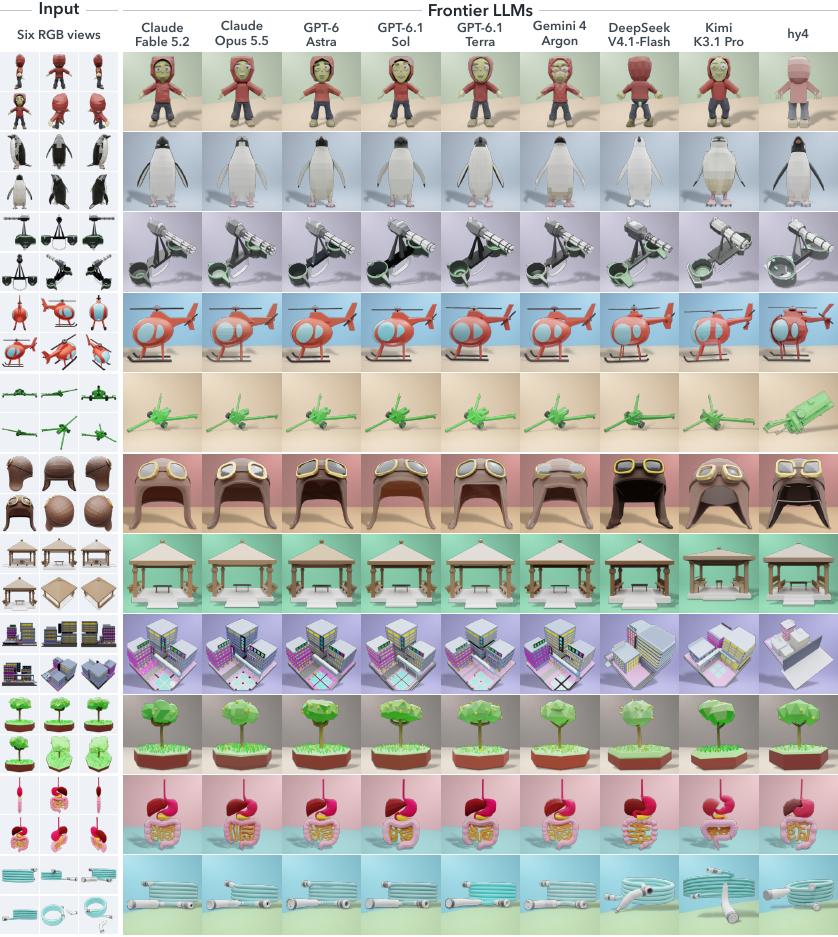}
  \caption{\textbf{MV-to-3D: qualitative model comparison.}
    Each row shows one asset: six input RGB views of the ground truth
    in the first column and model reconstructions in the remaining columns.
    The renderings compare overall shape,
    proportions, part arrangement, and geometric detail.}
  \label{fig:proprietary-models-comparison}
\end{figure}

\begin{figure}[!t]
  \centering
  \taskcomparisongrid{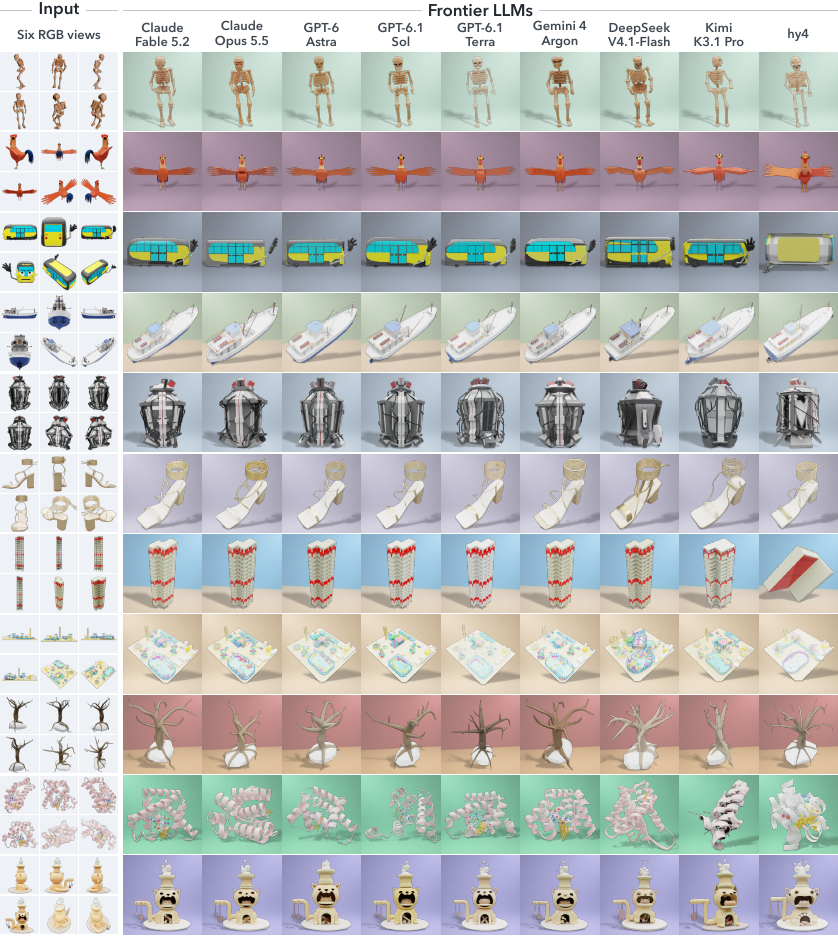}
  \caption{\textbf{MV-to-3D: additional qualitative comparisons.}
    Each row shows six input RGB views of the ground-truth asset in the
    first column, followed by model reconstructions. The model order
    matches \cref{fig:proprietary-models-comparison}.}
  \label{fig:proprietary-models-comparison-set5}
\end{figure}

\subsection{SV-to-3D Comparisons}
\label{sec:qualitative-singleview}

\cref{fig:singleview-models-comparison,fig:singleview-models-comparison-set5}
show reconstructions from one canonical RGB view; coding agents additionally
receive a brief first-sentence description. The first column is the input
image rendered from the GT asset, followed by coding-agent outputs and
three native 3D generators. These examples illustrate visible-shape and
part-layout agreement under limited observations; reconstruction of occluded
geometry is assessed against the full GT mesh in
\cref{tab:task-singleview-full}.

\begin{figure}[!htbp]
  \centering
  \taskcomparisongrid[0.77\textheight]{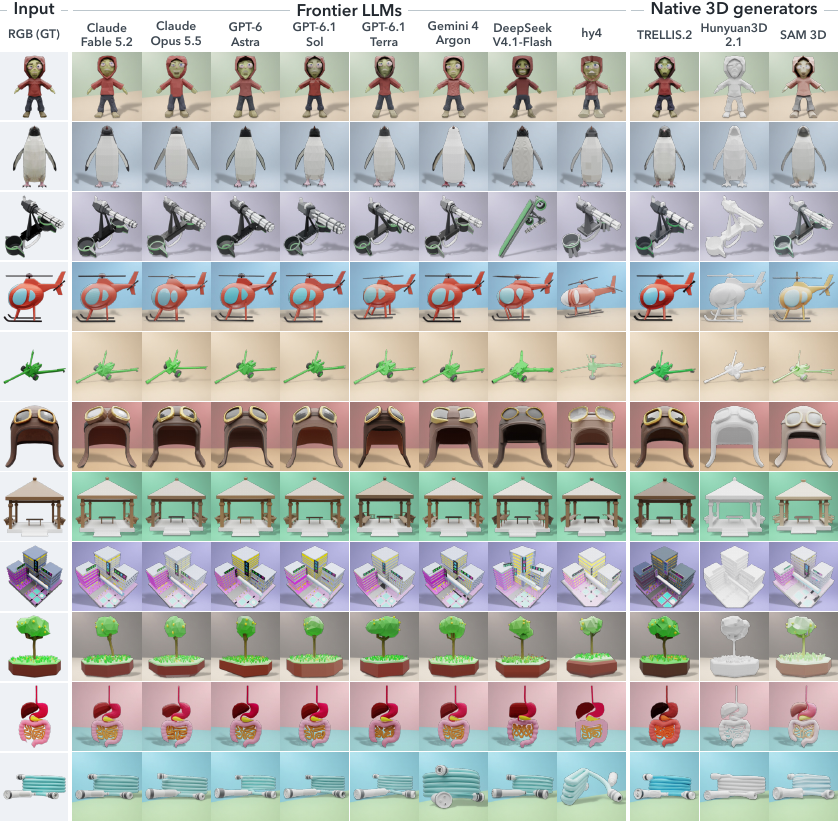}
  \caption{\textbf{SV-to-3D: qualitative comparison of coding agents and native 3D generators.}
    Each row shows the input RGB image (also the GT reference rendering),
    followed by eight coding-agent reconstructions. The final three columns
    show TRELLIS.2, Hunyuan3D~2.1, and SAM~3D.}
  \label{fig:singleview-models-comparison}
\end{figure}

\begin{figure}[!t]
  \centering
  \taskcomparisongrid{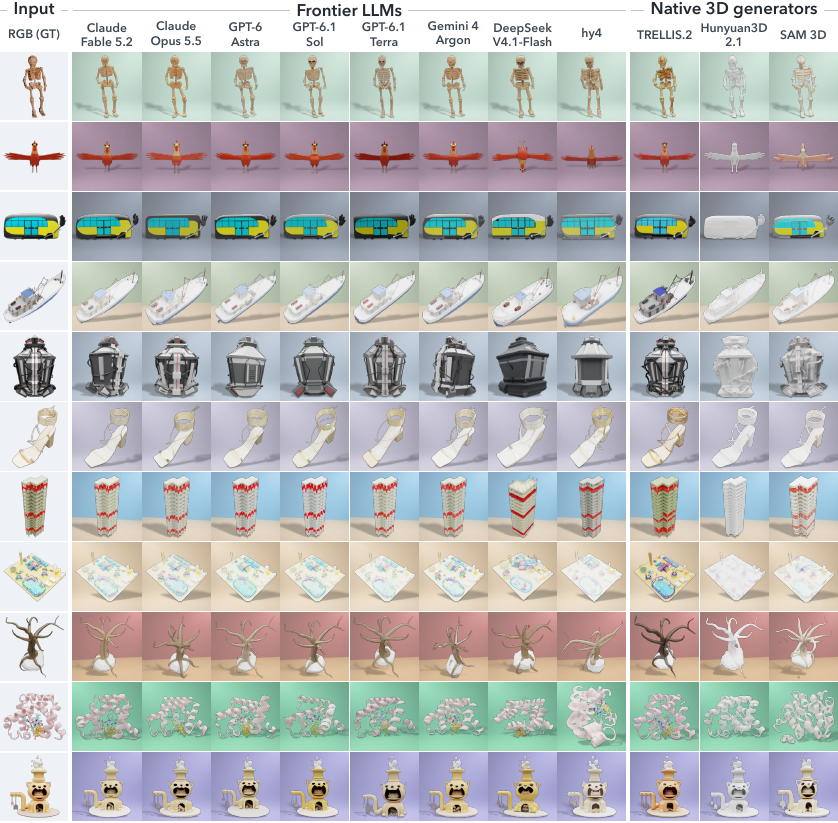}
  \caption{\textbf{SV-to-3D: additional qualitative comparisons.}
    Each row shows the input RGB image (GT reference), eight coding-agent
    reconstructions, and three native-generator outputs. The model order
    matches \cref{fig:singleview-models-comparison}.}
  \label{fig:singleview-models-comparison-set5}
\end{figure}

\subsection{Clay-to-3D Comparisons}
\label{sec:qualitative-clay}

\cref{fig:clay-models-comparison,fig:clay-models-comparison-set5}
compare coding models given six uniformly shaded clay views and a brief
first-sentence description. The input prompt may retain descriptions of
texture and color, so some reconstructions are colored despite the
texture-free input images. Thus, this task removes appearance cues from
the images but does not necessarily remove them from the text.
The colored GT rendering is shown only as a reference; comparisons focus
on silhouettes, proportions, curvature, and part structure.

\begin{figure}[!t]
  \centering
  \taskcomparisongrid[0.76\textheight]{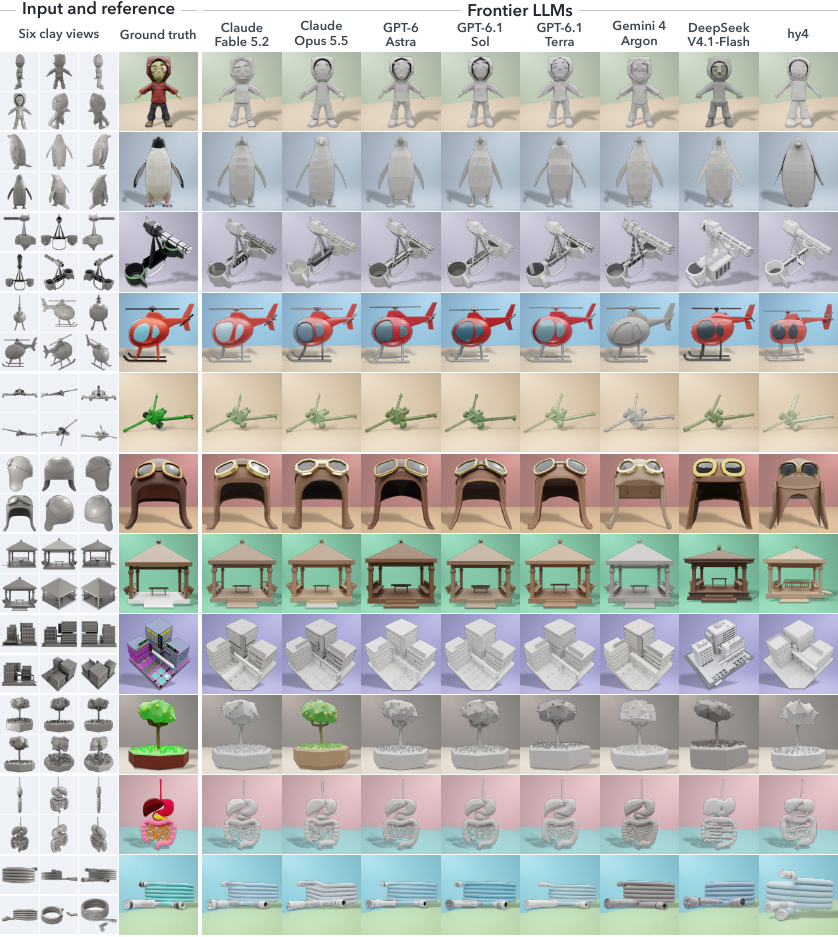}
  \caption{\textbf{Clay-to-3D: qualitative model comparison.}
    Each row shows six input clay views, the GT asset, and eight coding-agent
    reconstructions. Prompt descriptions may contain texture and color
    information, explaining why some outputs are colored. The colored GT
    rendering is for comparison and is not an input image.}
  \label{fig:clay-models-comparison}
\end{figure}

\begin{figure}[!t]
  \centering
  \taskcomparisongrid{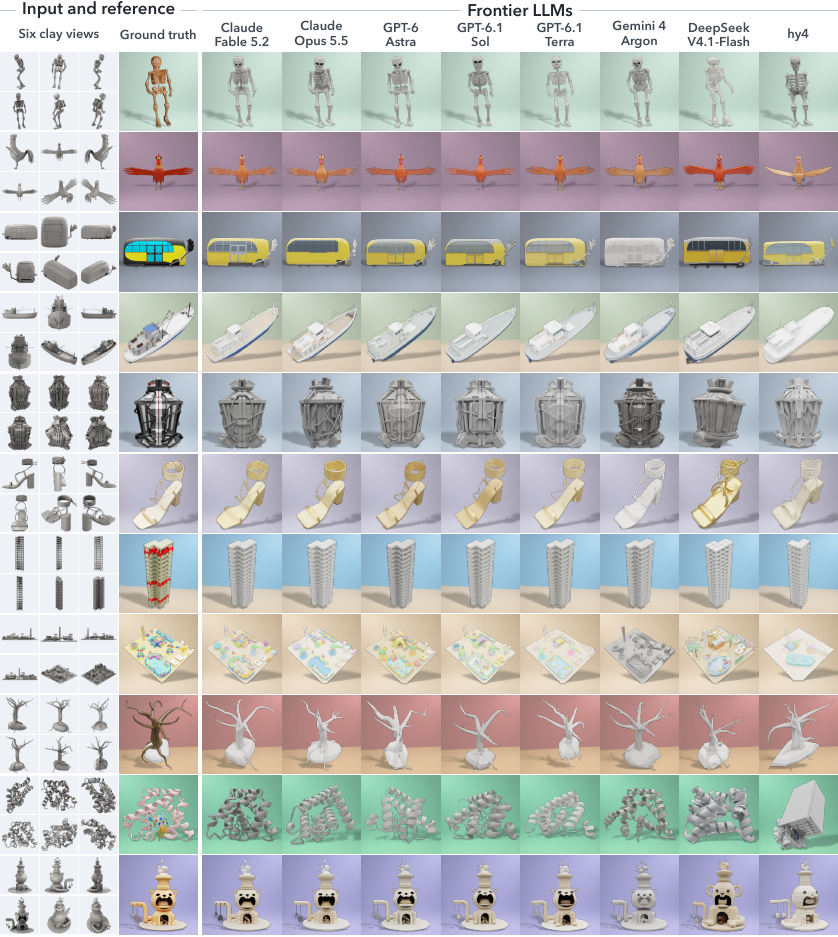}
  \caption{\textbf{Clay-to-3D: additional qualitative comparisons.}
    Each row shows six input clay views, the GT asset, and reconstructions
    in the order of \cref{fig:clay-models-comparison}.
    Colored outputs can reflect texture and color descriptions in the prompt.}
  \label{fig:clay-models-comparison-set5}
\end{figure}
\endgroup

\FloatBarrier
\subsection{Harness Reconstruction Gallery and Comparisons}
\label{sec:harness-gallery}
\label{sec:harness-qualitative-comparison}

\begin{figure}[!htbp]
  \centering
  \includegraphics[width=\textwidth,height=0.75\textheight,keepaspectratio]{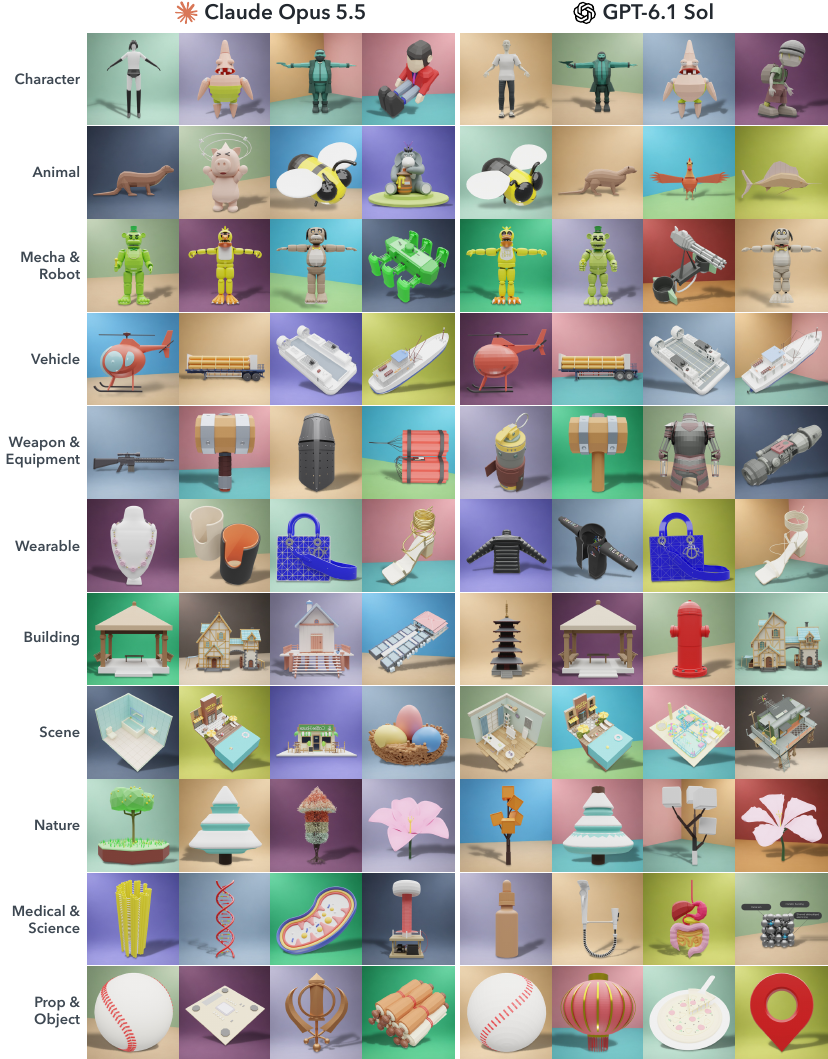}
  \caption{\textbf{\ourmethod-Harness reconstructions by object category.}
    Each row shows four Claude Opus~5.5 outputs on the left and four
    GPT-6.1~Sol outputs with S1 skill memory on the right. Meshes are shown
    from their benchmark front views; studio backgrounds and shadows were
    added for display.}
  \label{fig:harness-gallery}
\end{figure}

\begin{figure}[!t]
  \centering
  \includegraphics[width=\textwidth]{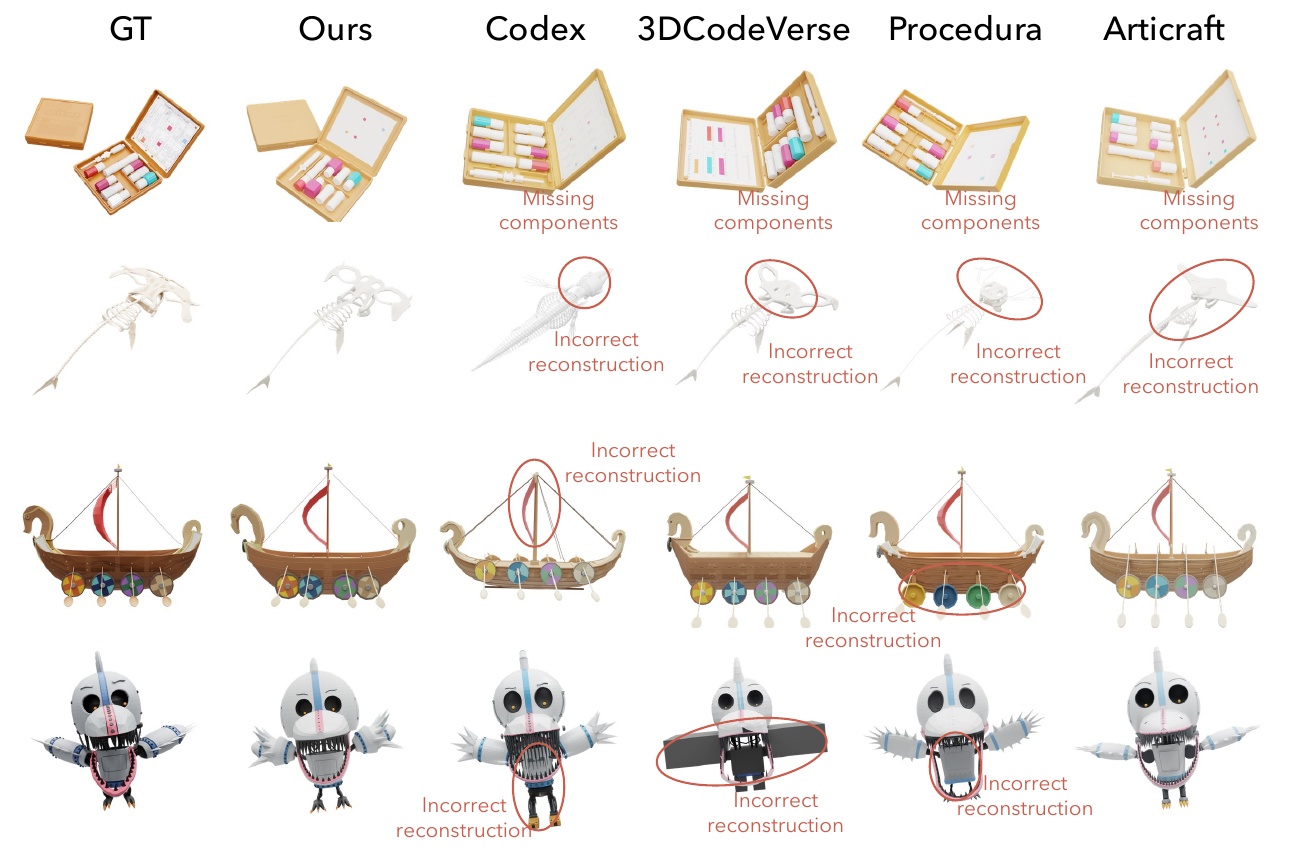}
  \caption{\textbf{Visualization of harness comparison with GPT-6.1~Sol.}
    Each row shows the same asset across six columns: GT, Ours, Codex,
    3DCodeVerse, Procedura, and Articraft, from left to right.
    GT is the ground-truth asset, Ours is \ourmethod-Harness, and Codex is
    the native Codex agent. The renderings compare overall shape,
    proportions, part arrangement, and geometric detail.}
  \label{fig:harness-qualitative-comparison}
\end{figure}

\Cref{fig:harness-gallery} shows examples from the six-view runs in
\cref{tab:harness-full}. We selected examples independently for each backbone
and category, ranking candidates by the mean of Fidelity and Mesh quality
and giving priority to distinct subcategories.
\cref{fig:harness-qualitative-comparison} further compares representative
reconstructions from \ourmethod-Harness, the native agent, and three
3D-code harnesses using GPT-6.1~Sol.

\subsection{Step-by-Step Harness Walkthroughs}
\label{sec:harness-step-visualization}

\begin{figure}[tbp]
  \centering
  \includegraphics[width=\textwidth]{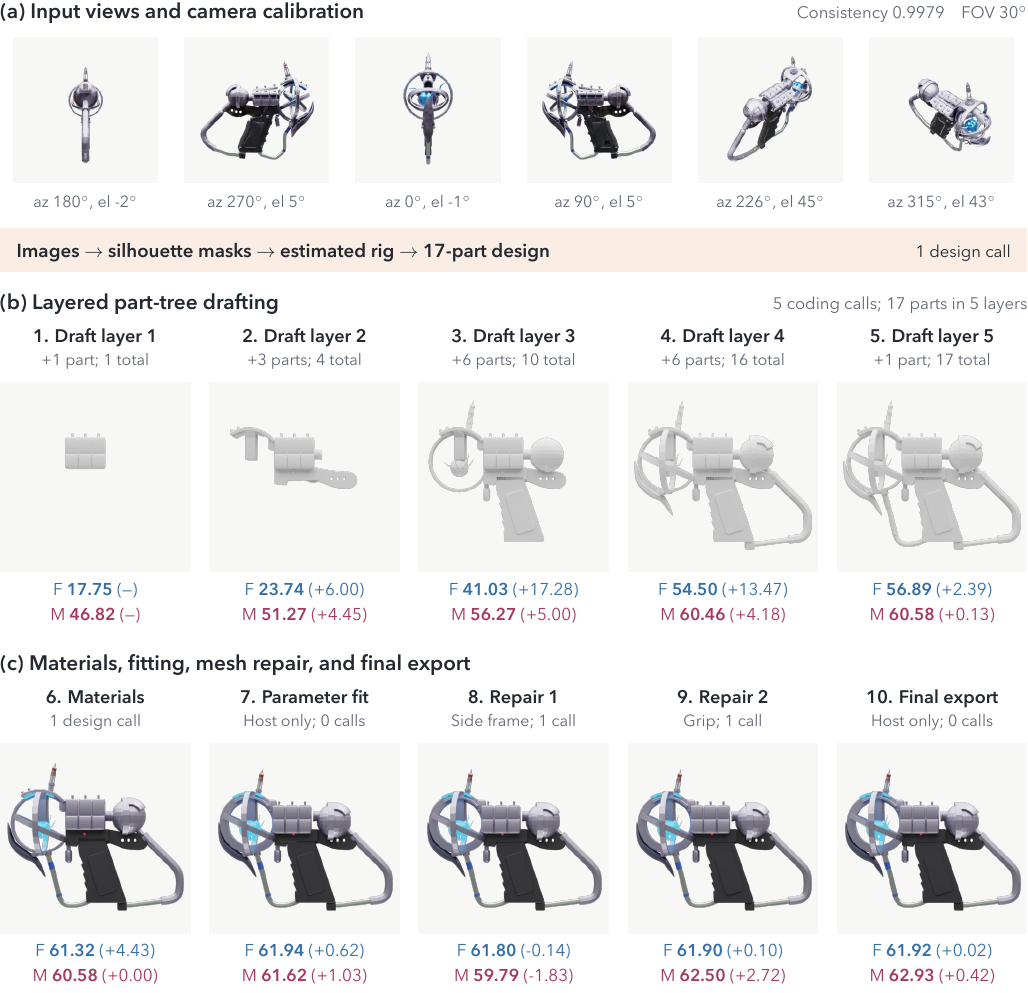}
  \caption{\textbf{Step-by-step reconstruction with Claude Opus~5.5.}
    Top: the six input views and estimated azimuths (az) and elevations (el).
    The ten committed states read left to right across the next two rows.
    All state renderings share the final model's evaluation alignment and
    the same reference front-view camera; this common pose is used only
    for visualization, not supplied to the harness.
    F and M are the post-hoc benchmark Fidelity and Mesh quality scores
    on a $0$--$100$ scale; parentheses give the logged changes from the
    preceding state. Scores and deltas are rounded independently.
    Only the last state includes the export finish.}
  \label{fig:harness-steps}
\end{figure}

\begin{figure}[tbp]
  \centering
  \includegraphics[width=\textwidth]{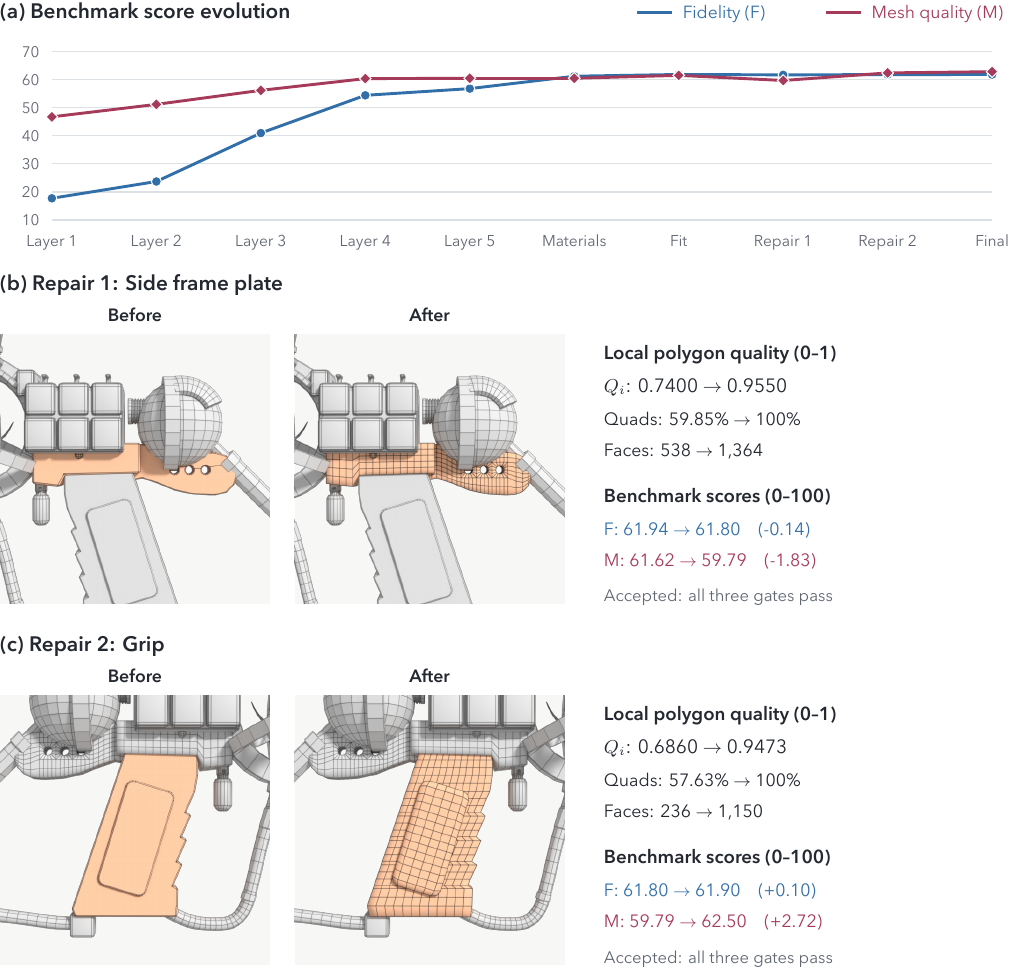}
  \caption{\textbf{Score changes and mesh-quality repair with Claude Opus~5.5.}
    (a) Benchmark scores for all ten states in \cref{fig:harness-steps}.
    (b,c) Before/after close-ups with every authored polygon edge drawn
    and the repaired part tinted orange.
    $Q_i$ is the internal part-level polygon score in \cref{eq:poly-score};
    quad percentages and face counts also refer to the repaired part.
    Both patches pass the structure, silhouette, and polygon-quality gates.
    Local $Q_i$ gains do not imply monotonic whole-object benchmark gains:
    repair~1 changes M by $-1.83$, whereas repair~2 changes M by $+2.72$.}
  \label{fig:harness-step-repairs}
\end{figure}

\paragraph{Ray gun (Claude Opus~5.5).}
\cref{fig:harness-steps,fig:harness-step-repairs} trace
\ourmethod-Harness with Claude Opus~5.5 on a ray-gun asset.
This selected successful case illustrates the execution trajectory;
it is not a representative sample or a component ablation.
From six uncalibrated RGB views, the host estimates a camera rig with
silhouette consistency $0.9979$, and the Design Agent plans 17 parts.
Five drafting layers add $1$, $3$, $6$, $6$, and $1$ parts, respectively,
before material assignment, numerical fitting, local repair, and final export.

\paragraph{Score evolution and local mesh repair.}
Material assignment raises Fidelity from $56.89$ to $61.32$ without
changing geometry. With no model calls, fitting accepts 14 parameter moves
over 220 evaluations of 37 parameters, increasing the internal six-view
silhouette IoU from $0.6832$ to $0.7442$; this is distinct from the benchmark
SIOU. The two accepted repairs in \cref{fig:harness-step-repairs}
increase local polygon quality, but the first lowers benchmark Mesh quality,
illustrating the distinction between the repair validator and the independent
benchmark graders (\cref{sec:harness-repair}). The export finish snaps
seven floating groups into contact and reparents 63 objects, yielding final
Fidelity $61.92$ and Mesh quality $62.93$.

\begin{figure}[tbp]
  \centering
  \includegraphics[width=\textwidth]{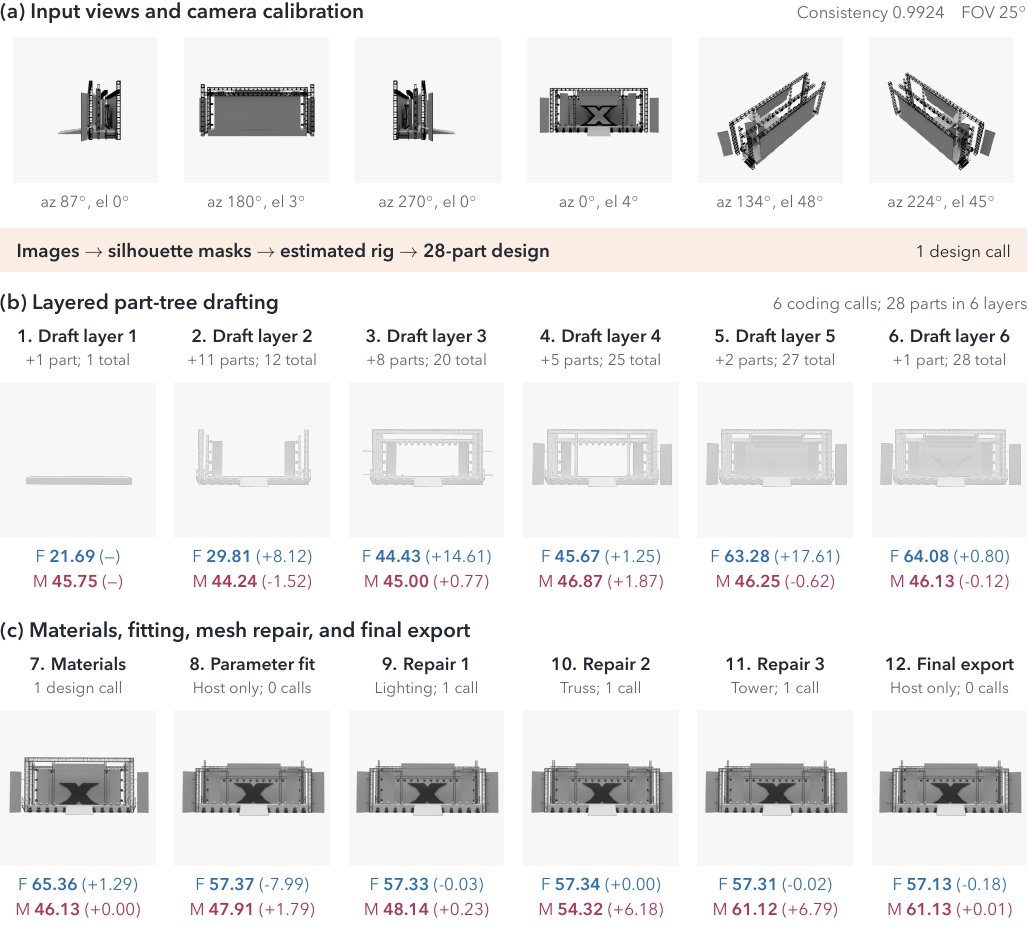}
  \caption{\textbf{Step-by-step reconstruction with GPT-6.1~Sol and S1 skill memory.}
    The layout follows \cref{fig:harness-steps}: six input views and their
    estimated cameras precede all twelve committed states, read left to right
    across the two rows.
    The state renderings share the final model's evaluation alignment and
    the same reference front-view camera, used only for visualization.
    F and M denote post-hoc benchmark Fidelity and Mesh quality ($0$--$100$);
    parentheses report logged changes from the preceding state, with scores
    and deltas rounded independently. Only final export includes the finish.}
  \label{fig:harness-concert-steps}
\end{figure}

\begin{figure}[tbp]
  \centering
  \includegraphics[width=0.92\textwidth]{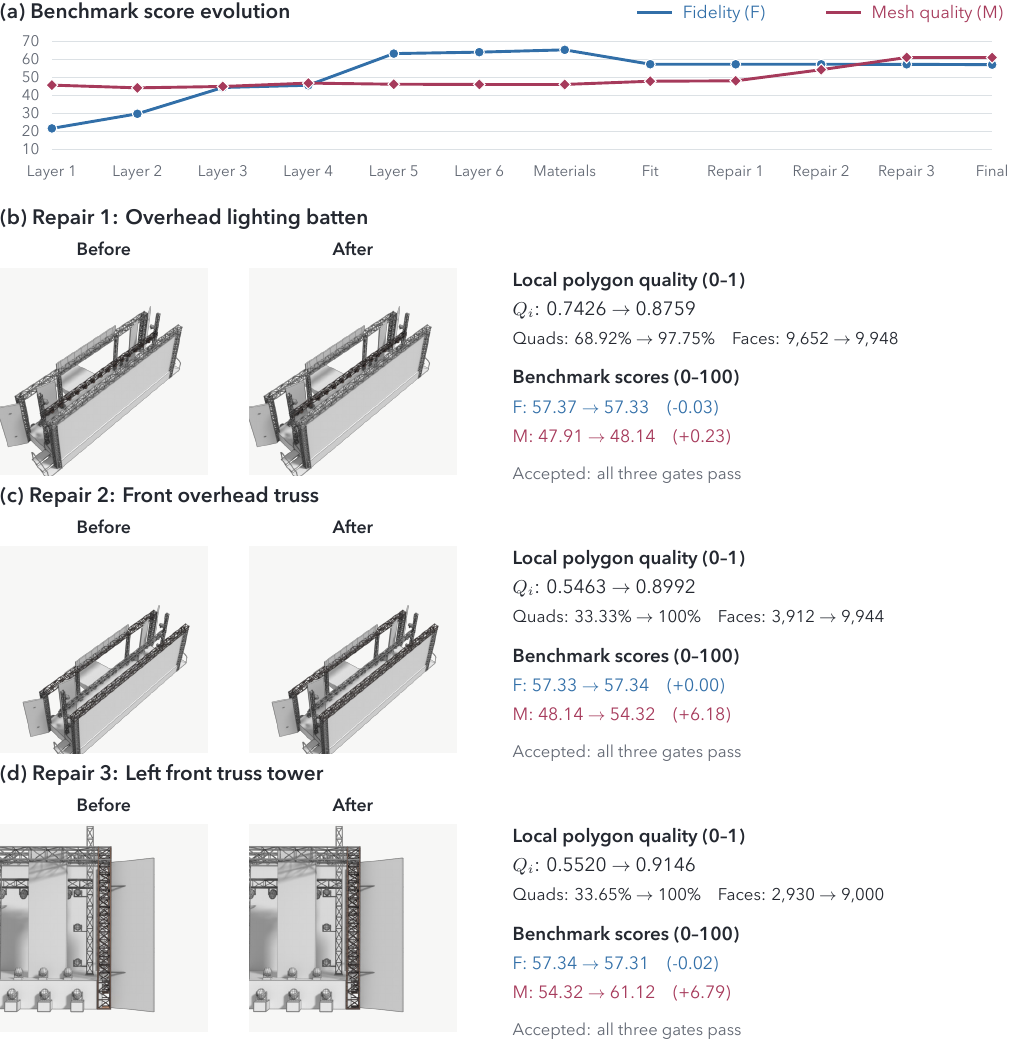}
  \caption{\textbf{Score changes and mesh-quality repair with GPT-6.1~Sol.}
    (a) Benchmark scores for all twelve states in \cref{fig:harness-concert-steps}.
    (b--d) Before/after wireframe views for the three accepted repairs.
    Orange tint marks the repaired part and its affected mirrored or reused
    copies; the local $Q_i$, quad share, and face count refer to the named part.
    All three patches pass the structure, silhouette, and polygon-quality gates,
    with logged Mesh quality gains of $+0.23$, $+6.18$, and $+6.79$.
    Scores and deltas are rounded independently.}
  \label{fig:harness-concert-repairs}
\end{figure}

\paragraph{Concert stage (GPT-6.1~Sol).}
\cref{fig:harness-concert-steps,fig:harness-concert-repairs}
show a second selected case using \ourmethod-Harness with GPT-6.1~Sol
and S1 skill memory (\cref{sec:method-memory}).
The host estimates the six input cameras with silhouette consistency
$0.9924$, and the Design Agent plans 28 parts.
Six drafting layers add $1$, $11$, $8$, $5$, $2$, and $1$ parts,
including ten deterministically mirrored parts across layers 2--4.
The remaining stages assign materials, fit parameters, perform three local
mesh repairs, and apply the export finish.
As with the ray-gun example, this trace illustrates the pipeline rather
than establishing representative performance or a controlled model comparison.

\paragraph{Score evolution and local mesh repair (GPT-6.1~Sol).}
Fitting accepts 11 moves over 222 evaluations of 47 parameters before
reaching its cap. Internal silhouette IoU rises from $0.6440$ to $0.7209$,
while benchmark Fidelity falls from $65.36$ to $57.37$.
Three accepted repairs subsequently raise Mesh quality from $47.91$ to
$61.12$. Final export snaps ten floating groups into contact and reparents
215 objects, ending at Fidelity $57.13$ and Mesh quality $61.13$.

\section{Limitations and Future Work}
\label{sec:limitations}

\paragraph{Limitations.}
\ourbench evaluates 368 static-pose assets from clean studio renders (\cref{fig:taxonomy}) rather than cluttered, occluded real photographs; reference meshes $M_{\mathrm{gt}}$ omit kinematics and physical properties, \emph{Scene} items remain bounded dioramas, and public sourcing (\cref{fig:benchmark-metadata}) leaves residual pretraining uncertainty despite stripped IDs and leak audits (\cref{sec:agent-execution}).
On the evaluation side, $\mathrm{Structure}$ exhibits weak absolute calibration ($\kappa=0.2$) and is out-of-distribution on dense native soups (\cref{sec:metric-mesh}), $\mathrm{TS}$ can hit its $600\,\mathrm{s}$ timeout on dense meshes (\cref{sec:native-3d-generation}), and code checks ($\mathrm{Edits}$, $\mathrm{Tasks}$) test only local single-parameter perturbations ($0.9{\times}/1.1{\times}$, $\pm10^{\circ}$; \cref{sec:metric-code}) alongside a single rubric judge (Claude Haiku~5.5).
Finally, frontier and harness protocols differ in briefs, retries, and reasoning effort, with full-set harness runs omitting code-quality scoring and \texttt{S1} distilled on 49 evaluated assets (\cref{sec:method-memory,sec:exp-harness}).
\ourmethod-Harness relies on silhouette-only calibration and fitting (\cref{sec:method}), missing interior concavities and slightly lowering $\mathrm{SigLIP}$ without raising $\mathrm{Structure}$ (\cref{tab:harness-full}), while stateless multi-call execution costs $2.1$--$2.8\times$ native agents despite $42$--$64\%$ fewer tokens and keeps \texttt{S1}, prompts, and constructors static across runs.

\paragraph{Scene-level expansion.}
A top priority is scaling \ourbench to room-, building-, and outdoor-scale procedural scenes~\cite{lin2026frontier3dbench,liu2026simworlds,lu2026worldcoderbench,yang2026codeasroom,zhang20263dscenebench}.
\emph{Samples:} Curate multi-object indoor/outdoor scenes paired with 3D scene graphs, per-instance meshes and 6-DoF poses, support hierarchies, and real RGB-D/scan captures under clutter and occlusion.
\emph{Tasks:} Panoramic and ego-video-to-scene synthesis, single-image amodal layout completion, and compositional scene editing (\eg, inserting, rearranging, or rescaling objects via code).
\emph{Metrics:} Add 3D bounding-box and scene-graph accuracy, physical plausibility (collision volume, gravity/contact support, navigable clearance), modular instancing reuse, and layout-constraint preservation.

\paragraph{Articulation expansion.}
Equally central is extending transcription from static geometry to articulated, functional 3D assets~\cite{lyu2026rfwa,xie2026physcodebench,zhou2026articraft}.
\emph{Samples:} Collect part-segmented mechanisms, appliances, furniture, tools, and robots with ground-truth kinematic trees, joint types/axes/pivots, motion limits, and multi-state or video views.
\emph{Tasks:} Multi-state/video-to-articulated-code reconstruction, static-view functional joint synthesis, and trajectory-conditioned execution.
\emph{Metrics:} Measure mobility segmentation, kinematic-tree edit distance, joint axis/pivot/limit errors, trajectory-swept posed fidelity ($\mathrm{CD}$, $\mathrm{VIOU}$), collision-free motion range, and simulation validity (\eg, URDF/USD/MuJoCo).

\paragraph{Self-improving harnesses via recursive self-improvement (RSI).}
Beyond hand-crafted workflows and frozen skill distillation (\texttt{S1}), we plan to explore harness-level \emph{recursive self-improvement} (RSI)~\cite{lee2026rhi,shah2026selfimproving,wu2026modularrsi,xu2026harness2} so \ourmethod-Harness diagnoses recurring bottlenecks from execution traces and evolves without 3D ground truth.
Via a modular propose--probe--gate--commit loop on benchmark-disjoint assets, contrastive trajectory analysis can co-evolve: (i) reusable quad-clean Blender macro constructors and skills; (ii) shading/normal-aware fitting, adaptive \texttt{PARAMS} re-parameterization, and pre-export editability gates; and (iii) persistent prompt caching and adaptive compute budgets to cut cost and latency, validated via trajectory replay and zero-GT non-regression checks across backends and domains.

\section{Conclusion}
\label{sec:conclusion}

We presented \ourmethod across three core pillars: \ourbench (368 wild artist-authored GT-3D assets across 1,104 tasks); a 20-metric evaluation suite cutting 3D coding into \emph{geometric fidelity}, \emph{mesh quality}, and \emph{execution-grounded code quality} (plus efficiency) to provide richer supervision and evaluation signals than VLM judges or surface distances; and \ourmethod-Harness, improving fidelity and mesh quality over native agents with fewer tokens at higher API cost and runtime.
While leading coding agents match or surpass single-view native generators in fidelity with cleaner edge flow and part hierarchies, high fidelity still coexists with inverted normals or brittle code, underscoring that advancing 3D coding demands supervision across shape, topology, and editability.

\FloatBarrier
{\small
  \setlength{\bibsep}{2.8pt plus 0.6pt minus 0.6pt}
  \bibliographystyle{plain}
  \bibliography{main}
}
\end{document}